\pdfoutput=1
\documentclass[10pt,twocolumn,letterpaper]{article}

\usepackage{arxiv}

\usepackage{pgfplots}
\pgfplotsset{compat=1.18}
\usepgfplotslibrary{groupplots}

\newcommand{\NAME}{TRACE}
\newcommand{\TTNAME}{GATER}

\definecolor{linkblue}{rgb}{0.21,0.49,0.74}
\usepackage[pagebackref,breaklinks,colorlinks,allcolors=linkblue]{hyperref}

\title{Calibration-Preserving Source-Free Detector Adaptation\\ for Detection and Tracking in Low-SNR Video}

\author{%
Suzanne~Stathatos\thanks{Corresponding author: {\tt sstathat@caltech.edu}} \qquad Markus~Marks \qquad Michael~Hobley \qquad Pietro~Perona \\
Caltech
}

\begin{document}
\maketitle
\begin{abstract}
In imagery and video with low signal-to-noise ratios (SNR), including cell microscopy, sonar surveys, and wildlife video, 
self-training approaches for domain adaptation result in higher detector performance at the 
cost of detector miscalibration. 
We show how existing self-training methods boost detections' confidence scores, which boosts detector performance, but makes source-defined tracking thresholds ineffective.
We demonstrate this phenomenon across three datasets and two detectors.
We propose a modified self-training approach that uses temporal persistence to keep the confidence distribution closer to that of the source model.
We also add a weak count label to existing unsupervised source-free adaptation methods, and show when this additional weak signal
 improves detection and tracking performance.
Our framework allows for fair comparison across adaptation methods, and our method increases
both mAP$_{50}$ and HOTA target performance on low-SNR datasets.
 Project webpage is \href{https://suzanne-stathatos.github.io/TrajectoryOD/}{here}. Code is \href{https://github.com/suzanne-stathatos/TrajectoryOD}{here}.
\end{abstract}    
\section{Introduction}
\label{sec:intro}

Real-world scientific video can be very noisy, and annotations may be difficult or too expensive to collect.
Pretrained detectors could in principle help.
In practice, they perform poorly in spatially low-SNR domains \cite{upadhyay2026timeblindness}.
Further, we may not have access to the data they were trained on.
This leaves a practical gap.
Practitioners have strong pretrained models and abundant unlabeled video.
Source-free unsupervised domain adaptation lets us use these two things together.
We focus on this type of object detector adaptation.

In video, detection is rarely the final task.
Practitioners analyzing video often want to know how things move.
They want tracks.
Moreover, the temporal dimension adds an extra, potentially stronger, signal to otherwise low-SNR frames.
In two-stage detect-then-track pipelines, detections whose confidence scores are above a threshold are fed to a tracker.
A detector on video should be judged by the tracks it gets right. We therefore report tracking metrics as well as detection metrics.
\begin{figure}[t]
\centering
\input{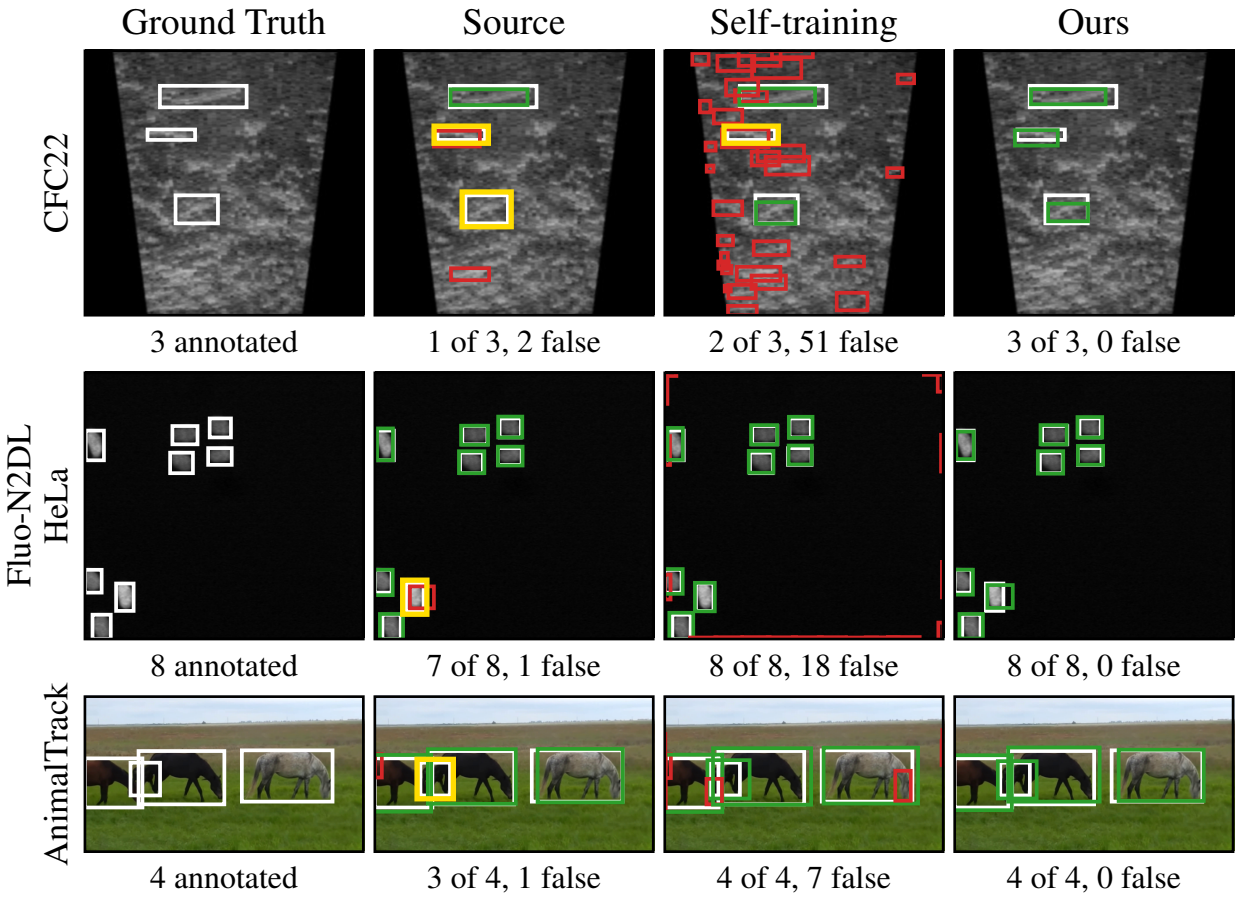}
\caption{\textbf{Self-training inflates detections' confidence scores (\cref{sec:diagnosis}).
Temporal persistence+counts repair it without track or box labels, both at adaptation 
time (\cref{sec:trace})
and at test time (\cref{sec:calibration}).}
We show one frame per domain with boxes above the tracker threshold. 
All methods use the same source backbone (\cref{sec:detectors}).
{\setlength{\fboxsep}{1pt}\colorbox{black!70}{\textcolor{white}{\textbf{White}}}} objects are ground-truth annotations.
True positives are in \textcolor{TzTP}{\textbf{green}}, false positives in \textcolor{TzFP}{\textbf{red}}, false negatives in \textcolor{TzFN}{\textbf{yellow}}.
}
\label{fig:teaser}
\end{figure}

Detection and tracking metrics may read the same scores differently.
mAP, a detection metric, is threshold-free.
It sweeps thresholds over every detection, so it depends only on how a detector ranks its boxes, never on the scores themselves.
A ``two-stage'' tracker is nothing but thresholds. For a detection to be considered by a tracker, it needs to pass a threshold.
A detector can gain mAP and lose tracking performance simultaneously.
\cref{fig:epochs} (bottom) shows this.

A tracker's thresholds (gates) are set once on the source detector's validation data.
Source-free adaptation changes the detector, and the threshold-setting data is not accessible.
Target labels could reset them, but unsupervised adaptation has no target labels.
The tracker must therefore read the adapted detector through the frozen source gates, and the adapted scores must still mean what they say.
When the detector is properly calibrated to the source, they do.
When adaptation breaks source calibration, false alarms pass the gates and real objects are dropped.

Calibration is well studied for classifiers and detectors \cite{guo2017calibration,kuppers2020multivariate,kuzucu2024calibration}, including under domain shift \cite{munir2022towards} and, on still images, under test-time 
self-training \cite{sinha2023test,que2026inscal}.
To our knowledge, no work reports a calibration error for a detector adapted without source data and evaluated on video.

Source-free methods often adapt a detector by self-training on confident 
predictions \cite{chen2018domain,saito2019strong,xu2020cross,kim2019diversify,liu2021unbiased,umt2021,li2022cross,he2022cross,simplesfod2024,ddt2025}.
\looseness=-1
Work in test-time adaptation for tracking finds results highly sensitive to pseudo-label confidence thresholds \cite{segu2023darth}.
It only notes that a unique multi-class threshold is suboptimal.
This paper first asks what self-training does to an adapted single-class detector's calibration, and how that (mis-)calibration affects downstream trackers.
We repair this miscalibration to use frozen source-tracker thresholds.

We introduce TRAjectory- and Count-constrained sElf-training (\NAME{}), which learns from \textit{tracked} pseudo-labels rather than confident ones (\cref{sec:trace}).
We also introduce Gate-Aligned Test-time Re-scoring (\TTNAME{}), which re-scores and remaps an adapted detector's boxes by their temporal persistence (\cref{sec:calibration}).
These methods together re-calibrate the adapted detector's score density to mimic that of the source detector, so that frozen tracker thresholds defined by the source detector can be used after adaptation.
We evaluate what each step (training and test-time) does to detection, calibration, and track quality on two detector families across three datasets.
We compare each step to a self-training baseline and to existing unsupervised and weakly-supervised source-free methods, all on one shared backbone.
We also add \NAME{}'s count supervision signal to each existing method, and see it raise detection and tracking across most methods
on low-SNR video (\cref{fig:ports-stages}).

\noindent Our contributions are:
\begin{enumerate}
    \item A diagnosis showing that source-free self-training gains mAP and loses tracks (\cref{sec:diagnosis}).
    It improves how a detector ranks boxes and breaks what its scores mean, so frozen tracker thresholds fail.
    \item Two uses of temporal persistence that repair this, one during adaptation and one after it (\cref{sec:trace,sec:calibration}).
    \NAME{} self-trains only on detections that persist in time, and \TTNAME{} re-scores and remaps an adapted detector onto its source's score density.
    \item An optional ground-truth-free variant and a weak count signal added to unsupervised methods (\cref{sec:trace}).
    \NAME{}-U reads the count from its own trajectories and needs no target annotation, and a count label added to existing methods raises their detection on low-SNR video.
\end{enumerate}

\section{Related Work}
\label{sec:related}

\looseness=-1
\noindent\textbf{Source-free adaptation of object detectors} transfers a detector trained 
on one domain to a new domain without the data the detector was trained on.
It is traditionally evaluated by mAP.
Many methods \cite{umt2021,pt2022,irg2023,lpld2024,sfyolo2024,simplesfod2024,dru2024,ddt2025,wsco2024,titan2025,cgsa2026}
self-train on confident pseudo-labels, typically with a mean teacher and agreement between augmented views of a single frame. 
Video variants \cite{atcon2022,stpl2023,sthc2023,dallv2023,tang2024difo,tavit2025,cleanadapt2025,costar2026,zhang2024starmt} add temporal smoothing or sample selection, mostly for action recognition and tracking. 
In video, tracking matters as much as detection. 
Tracking-by-detection methods \cite{bewley2016sort,wojke2017deepsort,zhang2022bytetrack,cao2023ocsort} gate detections by confidence.
We consider what adaptation does to the confidence scores, and how a shift in confidences affects frozen track gates.

\noindent\textbf{Calibration of object detectors.}
A detector is calibrated when its confidence matches how often its detections are correct.
Deep networks tend to be over-confident \cite{guo2017calibration,minderer2021revisiting,mukhoti2020calibrating}.
Neural-network-based detectors inherit this.
Detector calibration is usually measured by the detection expected calibration error (D-ECE), which compares confidence with precision \cite{kuppers2020multivariate,popordanoska2024beyond}.
D-ECE can be reduced during training time or at test time.
During training time, losses penalize confident false alarms and unconfident true detections \cite{munir2023bridging,pathiraja2023multiclass},
tie box certainty to IoU-with-ground-truth \cite{pathiraja2023multiclass},
or scale logits by box-estimated uncertainty \cite{neumann2018relaxed,munir2023caldetr}.
During test time, previous work typically remaps the scores of a trained detector on a labeled held-out set \cite{guo2017calibration,platt1999probabilistic,zadrozny2002transforming,kuppers2020multivariate}.
Each of these methods requires target labels to lower D-ECE.

\noindent\textbf{Label-free calibrators} need neither target labels nor source data, and they differ in what stands in for the label.
Some take the model's own predictions on test images \cite{mozafari2019uts}.
Others blend pairs of test images, so the label comes from the blend rather than from the model, and fit a temperature on the blends \cite{hu2024pseudocal}.
Others drop the label and regularize the entropy that test-time prompt tuning minimizes in a vision--language model \cite{yoon2024ctpt,que2026inscal}.
All three are post-hoc, on still images, and calibrate a model against itself.
A post-hoc step inherits whatever training did to the scores. In self-training, confident wrong pseudo-labels compound \cite{zou2019confidence,rizve2021defense}.
We calibrate during \textit{and} after adaptation.

\noindent\textbf{Tracks in scoring.}
Linking detections across frames is a common way to re-score them.
Seq-NMS \cite{han2016seqnms}, tubelet models \cite{kang2016tubelets,kang2018tcnn}, D\&T \cite{feichtenhofer2017detect} and REPP \cite{sabater2020repp} boost the confidence of tubelet-persistent detections.
Feature aggregation \cite{zhu2017fgfa,wu2019selsa,chen2020mega} pools evidence across frames inside a network.
Re-scoring changes the scores' absolute values. It affects downstream trackers that depend on gates.
We reuse Seq-NMS's re-scoring and add a remap to the source scale.

\noindent\textbf{Tracks to adapt.}
Tracking has been used in adaptation to fill in missing labels \cite{tang2012shifting,misra2015watch,singh2016track,roychowdhury2019automatic,osep2019mining}
and to drop flickers (confident detections with no match in neighboring frames) from the label set \cite{jin2018hardmining}.
There, confidence picks the labels and persistence turns flickers into hard negatives.
For us, persistence picks the labels.
A box is a positive only if it lies on a long trajectory, and a box on a short one is a weak negative. We show this regulates calibration, not detection.

\section{Methods}
\label{sec:method}

We adapt a detector to a new domain without dense labels while maintaining the confidence thresholds of the downstream tracker.

\begin{figure}[t]
  \centering
  \includegraphics[width=\linewidth]{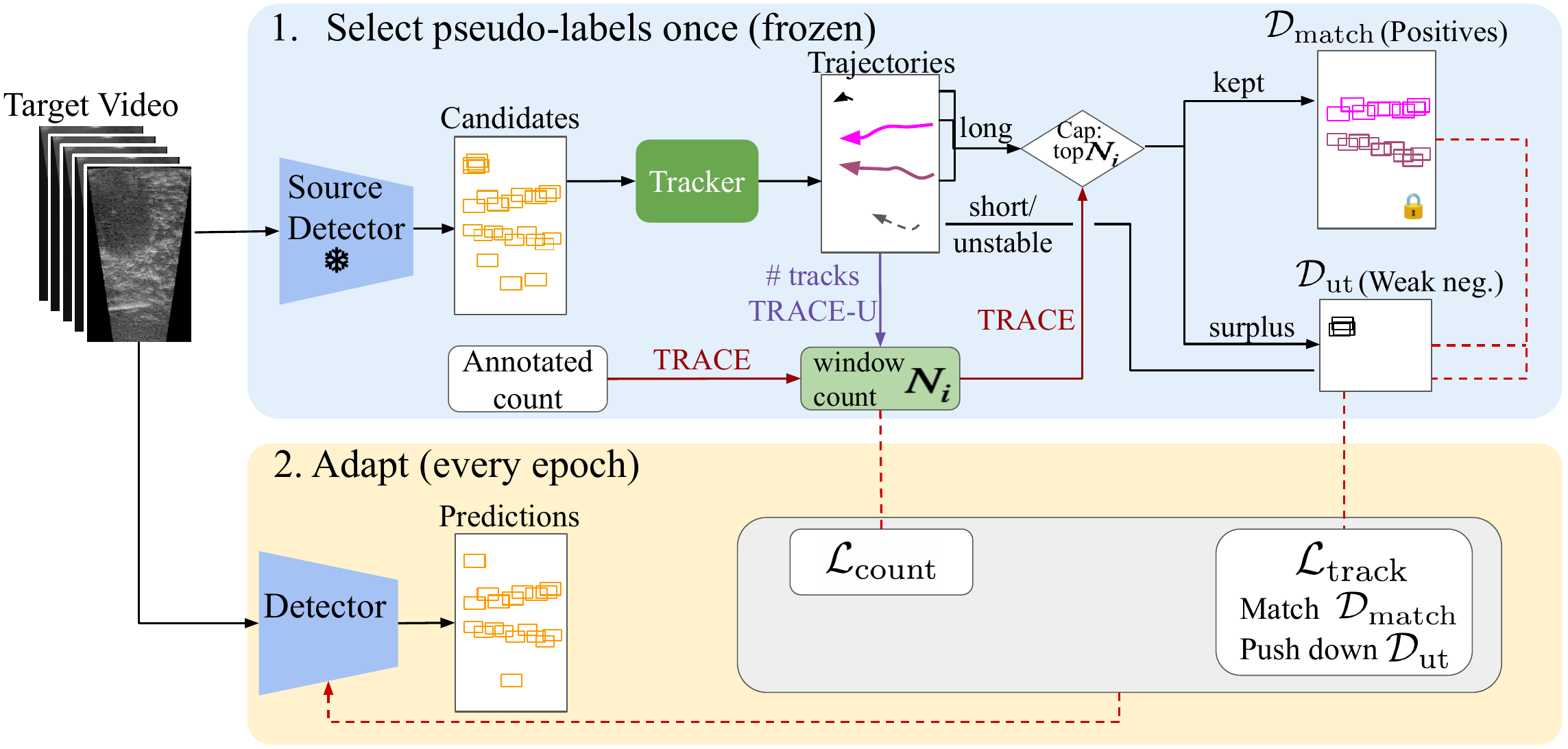}
  \caption{\textbf{\NAME{} selects temporally persistent, count-capped pseudo-labels, then self-trains on them.}
  (\cref{sec:trace}) The frozen source detector runs on every target frame and a tracker links its boxes into trajectories.
  Boxes on long trajectories become positives and boxes on short or unstable ones become weak negatives.
  A per-window count, $N_i$, caps how many trajectories become positives and sets the target of the count loss.
  \NAME{} reads $N_i$ from an annotation.
  \NAME{}-U reads it from the trajectories themselves.}
  \label{fig:fig1}
\end{figure}

\subsection{Assumptions on the source detector}
\label{sec:setting}

A source detector, $f_{\theta_0}$, is trained on labeled source data that we do not have access to at adaptation time.
We are given $f_{\theta_0}$ and unlabeled (or weakly labeled) target videos $\mathcal{V}=\{V_1,\dots,V_M\}$, each a sequence of frames $V_i=\{I_t\}_{t=1}^{T_i}$, and no bounding boxes from either domain.
The weak labels are counts of unique trajectories in the videos.
We assume the source model provides weights, tracker thresholds (gates), hyperparameters, and the mean number of annotated boxes per frame in the source validation set ($\rho_{\mathrm{val}}$). 

\subsection{\NAME{}: adaptation from trajectories}
\label{sec:trace}

\noindent\textbf{A tracker, not a confidence threshold, selects the pseudo-labels} (\cref{fig:fig1}).
Self-training often keeps confident boxes as labels.
\NAME{} keeps the boxes that persist across frames.

Before adaptation, we create a set of pseudo-labels. 
The source detector runs on every target frame to get candidate boxes, and an offline tracker creates trajectories.
We sort the candidates into two sets.
Boxes on long, confident trajectories are added to $\mathcal{D}_{\mathrm{match}}$, where they become positive pseudo-labels.
Boxes on short or unstable trajectories are added to $\mathcal{D}_{\mathrm{ut}}$, where they become weak negative pseudo-labels.
Boxes that join no trajectory are not used as labels.
This selection is run once and frozen unless noted.

\noindent\textbf{A count caps how many trajectories become labels.}
When the tracker proposes more trajectories in a window than its count $N_i$, only the $N_i$ most confident trajectories' boxes are kept in $\mathcal{D}_{\mathrm{match}}$.
The rest are demoted to $\mathcal{D}_{\mathrm{ut}}$.
Background clutter that persists across frames also forms long trajectories, so the trajectories beyond the count are treated as false positives.
The cap filters out this clutter.

\noindent\textbf{A track-aware loss to raise confidence on tracked objects.}
On each frame, the loss matches the detector's predictions to that frame's pseudo-labels.
As in DETR \cite{carion2020detr}, Hungarian matching pairs each pseudo-label in $\mathcal{D}_{\mathrm{match}}$ with the best (highest box overlap and confidence) prediction.
We use this one-to-one assignment for both detector families (YOLOv5, Def-DETR, \cref{sec:detectors}). For YOLOv5, this replaces the native many-to-one anchor assignment.
Meanwhile, a prediction that overlaps a box in $\mathcal{D}_{\mathrm{ut}}$ is pushed toward zero confidence \cite{han2018coteaching,xie2020noisystudent,xu2021softteacher}.
Every unassigned prediction is treated as background and receives a negative term that more strongly pushes its confidence toward zero.
The weight of this background term grows with the window's count residual, so an over-counting detector is pushed harder (weights in \cref{sec:suppl-method}):
\begin{equation}
\begin{split}
\mathcal{L}_{\mathrm{track}} ={}& w_{\mathrm{ce}}\,\mathcal{L}_{\mathrm{ce}}
+ w_{\mathrm{bbox}}\,\mathcal{L}_{\mathrm{bbox}}
+ w_{\mathrm{giou}}\,\mathcal{L}_{\mathrm{giou}} \\
&+ w_{\mathrm{ut}}\,\mathcal{L}_{\mathrm{ut}}
+ w_{\mathrm{bg}}^{\mathrm{eff}}\,\mathcal{L}_{\mathrm{bg}}.
\end{split}
\label{eq:track_loss}
\end{equation}

\noindent\textbf{A count loss term.}
On each frame $t$, we define a soft count as the sum of the frame's $K$ highest confidences, $\hat{N}^{(t)}_{\mathrm{soft}}=\sum_{j\in\mathcal{K}_t}\hat{p}^{(t)}_j$.
The track loss matches pseudo-labels to this same set $\mathcal{K}_t$.
The count loss is the Huber distance between the soft count and the window's trajectory count, $\mathcal{L}_{\mathrm{count}}=\mathrm{Huber}(\hat{N}^{(t)}_{\mathrm{soft}},N_i)$.
Its gradient reaches every prediction in $\mathcal{K}_t$.
When the sum exceeds the count, the term lowers the frame's confidences.
When it falls short, the term raises them.
The full objective is
\begin{equation}
\textstyle\mathcal{L} = \lambda_{\mathrm{track}}\,\mathcal{L}_{\mathrm{track}} + \lambda_{\mathrm{count}}\,\mathcal{L}_{\mathrm{count}}.
\label{eq:total_loss}
\end{equation}

\subsection{\TTNAME{}: test-time re-scoring and remap}
\label{sec:calibration}

\TTNAME{} runs after adaptation and changes only the detector's confidences.
It has two steps, re-scoring and remapping.
Neither step reads labels or updates model weights.

\noindent\textbf{First, \TTNAME{} re-scores box confidences based on their temporal neighbors.}
We run non-maximum suppression on each frame, then run the frozen-gate tracker forward and backward in time.
The tracker links detections of one object across neighboring frames into tubelets.
Each detection in a tubelet takes the mean confidence of its tubelet within $\pm k$ frames \cite{han2016seqnms}.
A detection in no tubelet keeps its confidence.

\begin{figure}[t]
\centering
\input{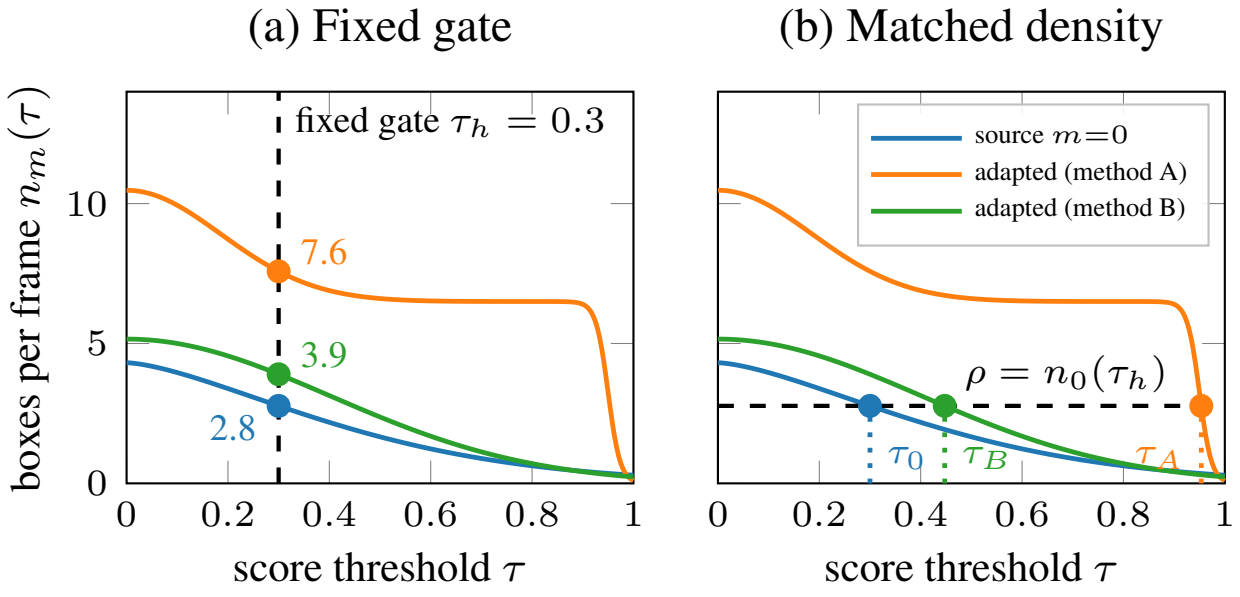}
\caption{\textbf{The remap gives every detector the source detector's density.} 
Each curve is $n_m(\tau)$, the number of boxes per frame that detector $m$ emits with confidence at least $\tau$ ($m=0$ is the source detector).
(a) At a fixed threshold $\tau_h$, adapted detectors send different numbers of boxes per frame to the tracker. 
(b) After the remap, each detector passes the source detector's density $\rho=n_0(\tau_h)$ through the threshold.}
\label{fig:matched_density}
\end{figure}

\noindent\textbf{Next, \TTNAME{} remaps confidences back to the source detector's scale.}
Let $n_0(\tau)$ be the number of boxes per frame the source detector emits with confidence $\ge\tau$, and $n(\tau)$ the same number for the adapted detector.
For each threshold, we find the adapted threshold that emits as many boxes as the source does at that threshold, so that $n(\hat\tau_h)=n_0(\tau_h)$ and $n(\hat\tau_\ell)=n_0(\tau_\ell)$.
We then rescale the adapted confidences so that $\hat\tau_h$ becomes $\tau_h$ and $\hat\tau_\ell$ becomes $\tau_\ell$, linearly in between, with $0$ and $1$ fixed (\cref{fig:matched_density}).
The adapted detector passes as many boxes through each threshold as the source does, so its tracking score is comparable to the source's and to every other remapped detector's.
The rescaling keeps the order of the confidences, so mAP$_{50}$ does not change.

\textit{Noted limitation.}
The remap assumes the source predicts the right number of boxes.
If the source misses objects, copying its density drops true detections and hurts it.

\begin{figure}[t]
    \centering
    \definecolor{Czero}{HTML}{1F77B4}
\begin{tikzpicture}[font=\scriptsize]
\begin{groupplot}[group style={group size=2 by 2, horizontal sep=0.2in, vertical sep=0.06in,
    x descriptions at=edge bottom, y descriptions at=edge left},
  scale only axis, tick label style={font=\scriptsize}, label style={font=\scriptsize},
  title style={font=\tiny, align=center, yshift=-4pt}, clip=false]
\nextgroupplot[width=0.95in, height=0.95in, xmin=0, xmax=1, ymin=0, ymax=1, xtick={0,0.5,1}, ytick={0.5,1}, extra y ticks={0}, title={{\small Source (unadapted)}\\D-ECE 0.147\\mAP$_{50}$ 0.592, HOTA 0.447}, ylabel={bin precision}, extra y tick style={tick style={draw=none}, tick label style={anchor=south east, inner ysep=0pt}}]
\addplot[black, dashed, no marks] coordinates {(0,0) (1,1)};
\fill[Czero, fill opacity=0.2] (axis cs:0.1159,0.1624) -- (axis cs:0.1659,0.2193) -- (axis cs:0.2335,0.2885) -- (axis cs:0.3001,0.3844) -- (axis cs:0.3671,0.4931) -- (axis cs:0.4335,0.6078) -- (axis cs:0.4997,0.7116) -- (axis cs:0.5649,0.7820) -- (axis cs:0.6310,0.8433) -- (axis cs:0.6979,0.9198) -- (axis cs:0.7624,0.9787) -- (axis cs:0.8232,0.9940) -- (axis cs:0.8768,1.0000) -- (axis cs:0.8768,0.8768) -- (axis cs:0.8232,0.8232) -- (axis cs:0.7624,0.7624) -- (axis cs:0.6979,0.6979) -- (axis cs:0.6310,0.6310) -- (axis cs:0.5649,0.5649) -- (axis cs:0.4997,0.4997) -- (axis cs:0.4335,0.4335) -- (axis cs:0.3671,0.3671) -- (axis cs:0.3001,0.3001) -- (axis cs:0.2335,0.2335) -- (axis cs:0.1659,0.1659) -- (axis cs:0.1159,0.1159) -- cycle;
\addplot[Czero, mark=*, mark size=1.3pt, mark options={fill=Czero, draw=Czero}] coordinates {(0.1159,0.1624) (0.1659,0.2193) (0.2335,0.2885) (0.3001,0.3844) (0.3671,0.4931) (0.4335,0.6078) (0.4997,0.7116) (0.5649,0.7820) (0.6310,0.8433) (0.6979,0.9198) (0.7624,0.9787) (0.8232,0.9940) (0.8768,1.0000)};
\nextgroupplot[width=0.95in, height=0.95in, xmin=0, xmax=1, ymin=0, ymax=1, xtick={0,0.5,1}, ytick={0.5,1}, extra y ticks={0}, title={{\small Self-training}\\D-ECE 0.432\\mAP$_{50}$ 0.643, HOTA 0.359}, extra y tick labels={}, extra y tick style={tick style={draw=none}}]
\addplot[black, dashed, no marks] coordinates {(0,0) (1,1)};
\fill[Czero, fill opacity=0.2] (axis cs:0.1156,0.0144) -- (axis cs:0.1639,0.0160) -- (axis cs:0.2317,0.0170) -- (axis cs:0.2985,0.0206) -- (axis cs:0.3660,0.0282) -- (axis cs:0.4326,0.0218) -- (axis cs:0.4996,0.0303) -- (axis cs:0.5665,0.0347) -- (axis cs:0.6331,0.0366) -- (axis cs:0.7000,0.0408) -- (axis cs:0.7671,0.0463) -- (axis cs:0.8354,0.0561) -- (axis cs:0.9027,0.0772) -- (axis cs:0.9894,0.5200) -- (axis cs:0.9894,0.9894) -- (axis cs:0.9027,0.9027) -- (axis cs:0.8354,0.8354) -- (axis cs:0.7671,0.7671) -- (axis cs:0.7000,0.7000) -- (axis cs:0.6331,0.6331) -- (axis cs:0.5665,0.5665) -- (axis cs:0.4996,0.4996) -- (axis cs:0.4326,0.4326) -- (axis cs:0.3660,0.3660) -- (axis cs:0.2985,0.2985) -- (axis cs:0.2317,0.2317) -- (axis cs:0.1639,0.1639) -- (axis cs:0.1156,0.1156) -- cycle;
\addplot[Czero, mark=*, mark size=1.3pt, mark options={fill=Czero, draw=Czero}] coordinates {(0.1156,0.0144) (0.1639,0.0160) (0.2317,0.0170) (0.2985,0.0206) (0.3660,0.0282) (0.4326,0.0218) (0.4996,0.0303) (0.5665,0.0347) (0.6331,0.0366) (0.7000,0.0408) (0.7671,0.0463) (0.8354,0.0561) (0.9027,0.0772) (0.9894,0.5200)};
\nextgroupplot[width=0.95in, height=0.22in, xmin=0, xmax=1, ymin=0, ymax=0.6, xtick={0,0.5,1}, ytick={0,0.3}, extra y ticks={0.6}, xlabel={mean bin score}, xlabel style={yshift=2pt}, yticklabels={0\%,30\%}, extra y tick labels={60\%}, extra y tick style={tick style={draw=none}, tick label style={yshift=-1pt}}, ylabel={\% of\\boxes}, ylabel style={align=center, yshift=-4pt}]
\addplot[ybar, bar width=3.20pt, fill=Czero, draw=none] coordinates {(0.0333,0.0000) (0.1000,0.0627) (0.1667,0.1006) (0.2333,0.0917) (0.3000,0.0915) (0.3667,0.1061) (0.4333,0.1239) (0.5000,0.1339) (0.5667,0.1141) (0.6333,0.0799) (0.7000,0.0540) (0.7667,0.0311) (0.8333,0.0100) (0.9000,0.0006) (0.9667,0.0000)};
\nextgroupplot[width=0.95in, height=0.22in, xmin=0, xmax=1, ymin=0, ymax=0.6, xtick={0,0.5,1}, ytick={0,0.3}, extra y ticks={0.6}, xlabel={mean bin score}, xlabel style={yshift=2pt}, yticklabels={}, extra y tick labels={}, extra y tick style={tick style={draw=none}}]
\addplot[ybar, bar width=3.20pt, fill=Czero, draw=none] coordinates {(0.0333,0.0000) (0.1000,0.0682) (0.1667,0.0880) (0.2333,0.0584) (0.3000,0.0430) (0.3667,0.0351) (0.4333,0.0318) (0.5000,0.0285) (0.5667,0.0264) (0.6333,0.0259) (0.7000,0.0264) (0.7667,0.0293) (0.8333,0.0350) (0.9000,0.0493) (0.9667,0.4546)};
\end{groupplot}
\end{tikzpicture}
\\[2pt]
\begin{tikzpicture}[font=\scriptsize]
\begin{groupplot}[group style={group size=2 by 2, horizontal sep=0.2in, vertical sep=0.06in,
    x descriptions at=edge bottom, y descriptions at=edge left},
  scale only axis, tick label style={font=\scriptsize}, label style={font=\scriptsize},
  title style={font=\tiny, align=center, yshift=-4pt}, clip=false]
\nextgroupplot[width=0.95in, height=0.95in, xmin=0, xmax=1, ymin=0, ymax=1, xtick={0,0.5,1}, ytick={0.5,1}, extra y ticks={0}, title={{\small \NAME{}}\\D-ECE 0.296\\mAP$_{50}$ 0.649, HOTA 0.450}, ylabel={bin precision}, extra y tick style={tick style={draw=none}, tick label style={anchor=south east, inner ysep=0pt}}]
\addplot[black, dashed, no marks] coordinates {(0,0) (1,1)};
\fill[Czero, fill opacity=0.2] (axis cs:0.1159,0.0743) -- (axis cs:0.1641,0.0971) -- (axis cs:0.2319,0.0860) -- (axis cs:0.2991,0.1046) -- (axis cs:0.3665,0.1186) -- (axis cs:0.4333,0.1381) -- (axis cs:0.4998,0.1620) -- (axis cs:0.5676,0.1793) -- (axis cs:0.6340,0.1875) -- (axis cs:0.7005,0.2089) -- (axis cs:0.7675,0.2529) -- (axis cs:0.8358,0.3052) -- (axis cs:0.9038,0.3499) -- (axis cs:0.9876,0.7219) -- (axis cs:0.9876,0.9876) -- (axis cs:0.9038,0.9038) -- (axis cs:0.8358,0.8358) -- (axis cs:0.7675,0.7675) -- (axis cs:0.7005,0.7005) -- (axis cs:0.6340,0.6340) -- (axis cs:0.5676,0.5676) -- (axis cs:0.4998,0.4998) -- (axis cs:0.4333,0.4333) -- (axis cs:0.3665,0.3665) -- (axis cs:0.2991,0.2991) -- (axis cs:0.2319,0.2319) -- (axis cs:0.1641,0.1641) -- (axis cs:0.1159,0.1159) -- cycle;
\addplot[Czero, mark=*, mark size=1.3pt, mark options={fill=Czero, draw=Czero}] coordinates {(0.1159,0.0743) (0.1641,0.0971) (0.2319,0.0860) (0.2991,0.1046) (0.3665,0.1186) (0.4333,0.1381) (0.4998,0.1620) (0.5676,0.1793) (0.6340,0.1875) (0.7005,0.2089) (0.7675,0.2529) (0.8358,0.3052) (0.9038,0.3499) (0.9876,0.7219)};
\nextgroupplot[width=0.95in, height=0.95in, xmin=0, xmax=1, ymin=0, ymax=1, xtick={0,0.5,1}, ytick={0.5,1}, extra y ticks={0}, title={{\small \NAME{}+\TTNAME{}}\\D-ECE 0.078\\mAP$_{50}$ 0.666, HOTA 0.472}, extra y tick labels={}, extra y tick style={tick style={draw=none}}]
\addplot[black, dashed, no marks] coordinates {(0,0) (1,1)};
\fill[Czero, fill opacity=0.2] (axis cs:0.1161,0.1494) -- (axis cs:0.1672,0.1831) -- (axis cs:0.2347,0.2721) -- (axis cs:0.2890,0.3843) -- (axis cs:0.3662,0.4260) -- (axis cs:0.4327,0.4723) -- (axis cs:0.5004,0.4880) -- (axis cs:0.5674,0.5314) -- (axis cs:0.6327,0.5557) -- (axis cs:0.6996,0.5837) -- (axis cs:0.7671,0.5930) -- (axis cs:0.8362,0.6146) -- (axis cs:0.9037,0.7068) -- (axis cs:0.9822,0.9162) -- (axis cs:0.9822,0.9822) -- (axis cs:0.9037,0.9037) -- (axis cs:0.8362,0.8362) -- (axis cs:0.7671,0.7671) -- (axis cs:0.6996,0.6996) -- (axis cs:0.6327,0.6327) -- (axis cs:0.5674,0.5674) -- (axis cs:0.5004,0.5004) -- (axis cs:0.4327,0.4327) -- (axis cs:0.3662,0.3662) -- (axis cs:0.2890,0.2890) -- (axis cs:0.2347,0.2347) -- (axis cs:0.1672,0.1672) -- (axis cs:0.1161,0.1161) -- cycle;
\addplot[Czero, mark=*, mark size=1.3pt, mark options={fill=Czero, draw=Czero}] coordinates {(0.1161,0.1494) (0.1672,0.1831) (0.2347,0.2721) (0.2890,0.3843) (0.3662,0.4260) (0.4327,0.4723) (0.5004,0.4880) (0.5674,0.5314) (0.6327,0.5557) (0.6996,0.5837) (0.7671,0.5930) (0.8362,0.6146) (0.9037,0.7068) (0.9822,0.9162)};
\nextgroupplot[width=0.95in, height=0.22in, xmin=0, xmax=1, ymin=0, ymax=0.6, xtick={0,0.5,1}, ytick={0,0.3}, extra y ticks={0.6}, xlabel={mean bin score}, xlabel style={yshift=2pt}, yticklabels={0\%,30\%}, extra y tick labels={60\%}, extra y tick style={tick style={draw=none}, tick label style={yshift=-1pt}}, ylabel={\% of\\boxes}, ylabel style={align=center, yshift=-4pt}]
\addplot[ybar, bar width=3.20pt, fill=Czero, draw=none] coordinates {(0.0333,0.0000) (0.1000,0.0352) (0.1667,0.0459) (0.2333,0.0325) (0.3000,0.0263) (0.3667,0.0223) (0.4333,0.0223) (0.5000,0.0218) (0.5667,0.0215) (0.6333,0.0228) (0.7000,0.0256) (0.7667,0.0293) (0.8333,0.0410) (0.9000,0.0699) (0.9667,0.5837)};
\nextgroupplot[width=0.95in, height=0.22in, xmin=0, xmax=1, ymin=0, ymax=0.6, xtick={0,0.5,1}, ytick={0,0.3}, extra y ticks={0.6}, xlabel={mean bin score}, xlabel style={yshift=2pt}, yticklabels={}, extra y tick labels={}, extra y tick style={tick style={draw=none}}]
\addplot[ybar, bar width=3.20pt, fill=Czero, draw=none] coordinates {(0.0333,0.0000) (0.1000,0.0435) (0.1667,0.0936) (0.2333,0.1037) (0.3000,0.0716) (0.3667,0.0231) (0.4333,0.0246) (0.5000,0.0274) (0.5667,0.0290) (0.6333,0.0325) (0.7000,0.0300) (0.7667,0.0351) (0.8333,0.0443) (0.9000,0.0705) (0.9667,0.3710)};
\end{groupplot}
\end{tikzpicture}
\\[0pt]
{\scriptsize\begin{tabular}{@{}c@{\,}l@{\qquad}c@{\,}l@{}}
\tikz[baseline=-0.6ex]{\draw[black, dashed] (0,0)--(12pt,0);} & perfect calibration &
\tikz[baseline=-0.6ex]{\draw[Czero] (0,0)--(12pt,0); \fill[Czero] (6pt,0) circle (1.3pt);} & score bins
\end{tabular}}
    \caption{\looseness=-1 
    \textbf{Self-training improves mAP$_{50}$ but inflates box confidences, leaving the detections miscalibrated for the tracker. Persistence during \NAME{} and \TTNAME{} adapt 
    detectors while preserving their source-domain calibration.}
    Each point is a score bin at its mean score and precision.
    The shaded area is the gap D-ECE averages (\cref{eq:dece}), bars are the share of boxes per bin, and points below the diagonal are over-confident.
    This shows experiments for CFC22-YOLOv5. Others are in \cref{fig:reliability_all}.}
    \label{fig:reliability}
\end{figure}
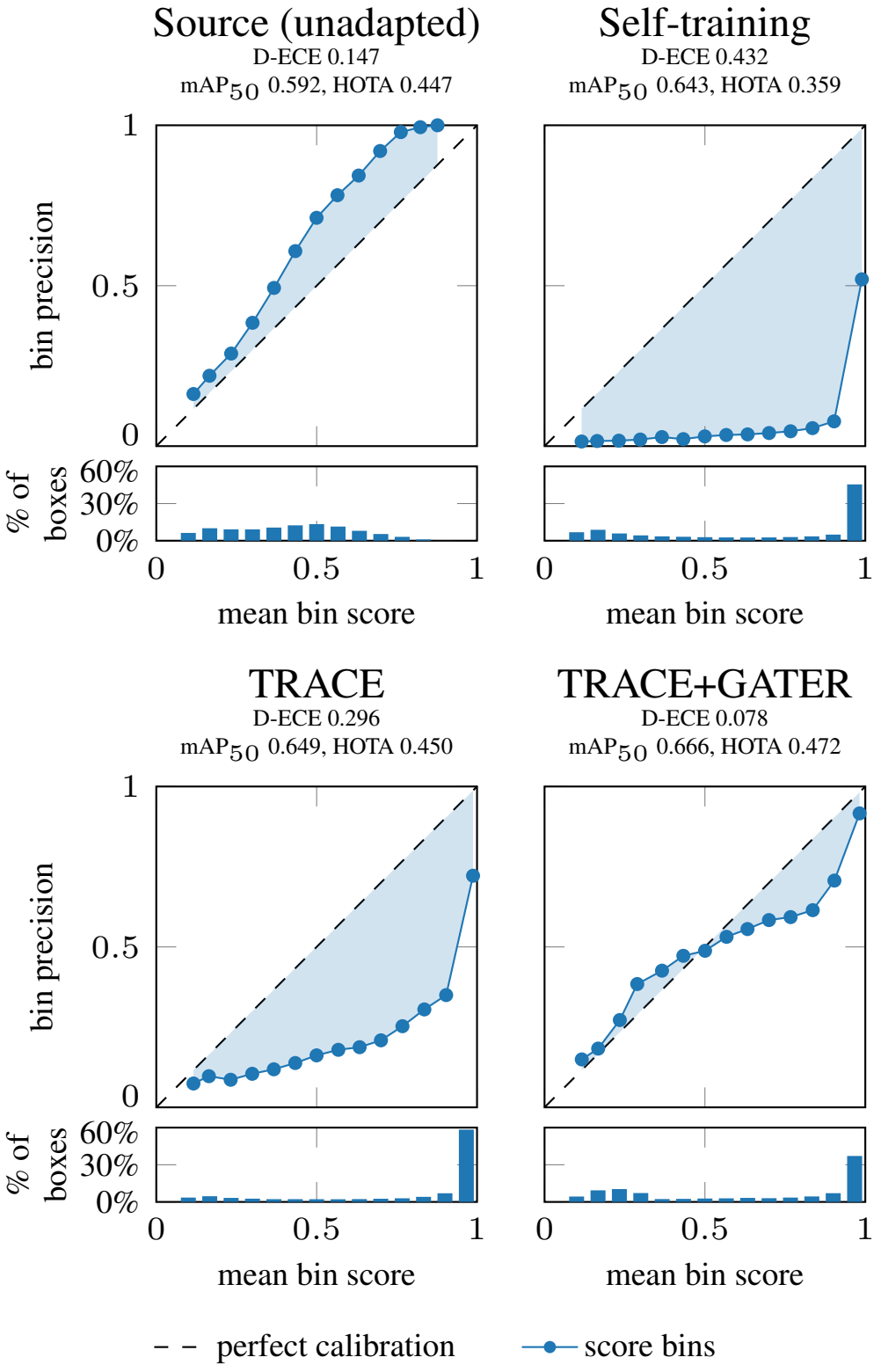
\subsection{Evaluation metrics}
\label{sec:protocol}

We report four quantities for every detector.

\noindent\textbf{Detection: mAP$_{50}$.}
mAP$_{50}$ stands for Mean Average Precision at an IoU threshold of 0.5 \cite{everingham2010pascal}.
It relies on the rank of confidence thresholds, rather than the value of thresholds.

\noindent\textbf{Fixed-gate tracking: HOTA.}
We run the same tracker, with the gates/hyperparams set by the source model, on every adapted detector. 
The tracker filters out all boxes below its gates.
We score tracks with HOTA\cite{luiten2021hota}, the geometric mean of a detection accuracy and an association accuracy.

\noindent\textbf{Matched-density tracking: HOTA.}
We also report HOTA after applying \TTNAME{} (\cref{sec:calibration}), with the same frozen gates.
Every detector then sends the tracker the same number of boxes per frame as the source detector.

\noindent\textbf{Calibration: D-ECE.}
We measure calibration with the detection expected calibration error (D-ECE)\cite{kuppers2020multivariate} on the target test set.
We sort the boxes with score at least $\tau_{l}$ into fifteen equal-width score bins.
For each bin $b$, we calculate the mean confidence score over $b$, $c_b$.
We also calculate the bin precision, $a_b$, as the fraction of the boxes that match a ground-truth object at IoU $0.5$.
D-ECE is the average gap between $c_b$ and $a_b$, normalized by the number of boxes in the bin ($n_b$) over the total boxes ($N$).
\begin{equation}
  \text{D-ECE} = \sum_{b} \frac{n_b}{N}\,\lvert a_b - c_b \rvert, \qquad N=\sum_b n_b .
  \label{eq:dece}
\end{equation}

\noindent\textbf{Calibration at the tracker threshold: gap($\tau_h$).}
\label{sec:gate_gap}
D-ECE averages over the whole score range.
$\tau_h$ is the score that most affects the tracker, since only boxes above $\tau_h$ can start a new track.
We want a metric that judges calibration at $\tau_h$.

\looseness=-1 
We report the over-confidence or under-confidence at $\tau_h$.
We calculate the mean confidence of the boxes above $\tau_h$ minus the fraction of boxes that match a ground-truth box.
On the labeled evaluation split, we mark a box $d$ as real, $y_d=1$, if it overlaps a ground-truth box with IoU $0.5$ or more, and as false, $y_d=0$, otherwise.
Let $\mathcal{D}_h=\{d : s_d \ge \tau_h\}$.
Then
\begin{equation}
  \mathrm{OC}(\tau_h) \;=\; \frac{1}{\lvert\mathcal{D}_h\rvert}\sum_{d\in\mathcal{D}_h} \bigl(s_d - y_d\bigr).
  \label{eq:gate_gap}
\end{equation}
Positive values mean over-confidence at $\tau_h$.

\section{Experiments}
\label{sec:experiments}

We ask three questions.
\begin{enumerate}
    \item Does vanilla self-training raise a detector's mAP$_{50}$ while miscalibrating the detector? (\cref{sec:results-map,sec:diagnosis})
    \item Can temporal persistence alone, with no box labels from either domain, fix the miscalibration of self-training while keeping the detection gains? Can the trajectory count (weak or unlabeled) help? (\cref{sec:results-repair,sec:results-ablation})
    \item Are the tracking gains reported for source-free adaptation calibration effects? (\cref{sec:results-protocol})
\end{enumerate}

\noindent\textbf{Q1.}
We self-train every dataset-detector pair. We say self-training miscalibrates the detector if D-ECE rises with mAP$_{50}$
 or if mAP$_{50}$ and HOTA move in opposite directions.

\noindent\textbf{Q2.}
To understand the value of temporal persistence and the trajectory count, we run five training experiments (\cref{tab:arms}).
Each experiment adds one component to the one before it.
Results are read three ways: raw, after re-scoring, and after both re-scoring and the remap, which ablates the two steps of \TTNAME{}.
We say that persistence restores the detector's calibration if the mAP$_{50}$ gain holds, D-ECE returns to the source detector's, and HOTA follows mAP$_{50}$.

\begin{table}[t]
\centering
\small
\setlength{\tabcolsep}{3pt}
\begin{tabular}{@{}lcccc@{}}
\toprule
Run & Persist. & Count from & Cap\,\&\,sel. & Labels \\
\midrule
Source & -- & -- & -- & none \\
Self-training & -- & -- & -- & none \\
Trajectory-only & \checkmark & -- & -- & none \\
\NAME{}-U & \checkmark & trajectories & \checkmark & none \\
\NAME{} & \checkmark & annotation & \checkmark & count \\
\midrule
\multicolumn{5}{@{}l}{\emph{Applied after training, to every run}} \\
$+$ re-scoring & \multicolumn{3}{c}{tubelet re-scoring} & none \\
$+$ remap (\TTNAME{}) & \multicolumn{3}{c}{source detector's density} & none \\
\bottomrule
\end{tabular}
\caption{\textbf{We answer Q2 with an ablation}. Source is the detector's unadapted performance.
Self-training learns from pseudo-labels above the tracker's low gate.
Trajectory-only keeps only pseudo-labels that persist across frames.
\NAME{}-U adds the count loss, cap and selection with the count read from the pseudo-label trajectories.
\NAME{} reads the annotated count per window instead.
The two test-time steps are applied to every run.
Results are in \cref{tab:results}.}
\label{tab:arms}
\end{table}

\noindent\textbf{Q3.}
All boxes below a threshold are filtered out by a tracker.
If adaptation moves the confidence scale (Q1), then two detectors with the same mAP can send the tracker different numbers of boxes.
HOTA moves with that number, since too few boxes lose objects and too many add noisy tracks.
Fixed-gate HOTA, then, mixes detection quality with calibration.
To separate detection quality and calibration, we read HOTA twice for adapted detectors, once at the frozen gates and once at the matched density of \cref{sec:calibration}, where every detector sends the same number of boxes per frame.

We assess how closely HOTA follows mAP$_{50}$ by running Spearman's rank correlation \cite{spearman1904proof}.
At the fixed tracker thresholds, the less HOTA follows mAP$_{50}$, the more the tracking change is a calibration effect.

\subsection{Setup}
\label{sec:experiment-setup}

\noindent\textbf{Datasets.}
\label{sec:datasets}
\textbf{CFC22} \cite{kay2022caltech} is imaging sonar of migrating salmon from stationary cameras.
Debris can look like a fish in a single frame but does not move the way a fish moves.
We adapt from \texttt{kenai-train} (482 clips) to \texttt{kenai-channel} (69 clips), the domain-shift pair of prior adaptation work on this data \cite{kay2025aldi}.
We split the target set into 5 folds of clips. We adapt on 4 of the 5 and evaluate on the held-out set five times. Each fold is included in training and evaluation but
never at the same time.
\textbf{Fluo-N2DL-HeLa} \cite{ulman2017ctc,maska2023ctc} is fluorescence microscopy of HeLa cell nuclei from the Cell Tracking Challenge.
Nuclei are small and faint, they divide, and they drift slowly under a fixed camera.
The source is its synthetic Fluo-N2DH-SIM+ \cite{svoboda2017mitogen}.
We cut each frame into $3{\times}2$ tiles, adapt on $12$ unlabeled tile-clips and evaluate on $12$ labeled ones.
\textbf{AnimalTrack} \cite{zhang2023animaltrack} is RGB video of herds and flocks from moving cameras.
Many animals are clear in a single frame and the camera moves.
It lets us ask, ``How useful is \NAME{} in higher-SNR video and in video where cameras have some motion?''
Its train and validation splits (32 clips) are the source and its test split (26 clips) the target. 
We similarly follow the 5-fold target training and evaluation on this dataset.
Details are in the Supp.\ Mat., \cref{sec:suppl-datasets}.

\looseness=-1
\noindent\textbf{Detectors.}
\label{sec:detectors}
We adapt YOLOv5 \cite{yolov5} and Deformable DETR detectors \cite{zhu2021deformable}.
\textbf{YOLOv5} \cite{yolov5} predicts a sigmoid objectness score for every anchor of a dense grid and removes overlapping duplicates with non-maximum suppression.
\textbf{Deformable DETR} \cite{zhu2021deformable} (Def-DETR) predicts $300$ queries with no suppression, so every query emits a box on every frame.
For parity with YOLOv5, every Def-DETR reading is taken after per-frame NMS at IoU $0.25$.
During adaptation, we fine-tune YOLOv5's detection head. Def-DETR updates all of its parameters.
Both use AdamW, cosine annealing, and one optimizer step per window of frames.
Each experiment's epoch budget is fixed before training, every number is read at the final epoch, and single runs are reported.
Recipes, loss weights, epochs, and hardware are in the Supp.\ Mat.\ (\cref{sec:suppl-settings}).

\noindent\textbf{Tracker and thresholds.}
\label{sec:trackers}
All datasets and methods use ByteTrack \cite{zhang2022bytetrack}. %
Boxes above the high gate $\tau_h$ may start a track, and boxes between the low gate $\tau_\ell$ and $\tau_h$ may only extend a track.
Its IoU threshold, maximum age, minimum hits and gates are set once on the source-validation HOTA and never re-tuned on the target (\cref{sec:suppl-trackers}).

\noindent\textbf{Pseudo-labels.}
The frozen source detector runs over every target frame, and the tracker links its boxes into trajectories (\cref{sec:trace,fig:fig1}).
Windows of up to 100 consecutive frames ($23$ on the microscopy tiles) are passed to the detector.
Each window is one training sample and has one count.
Windows have no overlap.
Self-training keeps every box at or above $\tau_\ell$ as a positive pseudo-label.
Trajectory-only, \NAME{}-U, and \NAME{} keep only trajectories of at least $L_{\min}=12$ frames.
Pseudo-labels are selected once and frozen. 
We ablate selection strategies in \cref{sec:suppl-refresh}.

\noindent\textbf{Baselines.}
\label{sec:baselines}
Progress in domain-adaptive detection is hard to judge because methods are built on different detection libraries \cite{kay2025aldi}.
We port six source-free methods onto one shared Def-DETR source: MIC \cite{mic2023}, TITAN \cite{titan2025}, DDT \cite{ddt2025}, WSCo \cite{wsco2024}, Adaptive Teacher \cite{li2022cross} and CGSA \cite{cgsa2026}.
Each runs in its published configuration (native) and in a density configuration, which replaces the fixed pseudo-label threshold of MIC, WSCo, Adaptive Teacher and CGSA with the label-free density threshold of \cref{sec:calibration}.
Every run has \NAME{}'s learning rate, optimizer, and scheduler.
Each method-comparison also runs with \NAME{}'s count loss added to its own objective and nothing else changed, so that every method sees the same count supervision (\cref{sec:suppl-allresults-ports}).
Seven published methods also run on their own backbones.
We cannot compare them to each other or to our method, because of the differing backbones, but we report their performance results for completeness (\cref{sec:suppl-allresults-nativebb}).
We compare \TTNAME{} with 5 calibrators, 3 methods that fit on target labels and so represent a ceiling (temperature scaling \cite{guo2017calibration}, Platt scaling \cite{platt1999probabilistic}, isotonic regression \cite{zadrozny2002transforming})
and 2 label-free methods (temperature-matched to source density and quantile map on source scores) (\cref{sec:suppl-calibrators}).

\section{Results}
\label{sec:results}
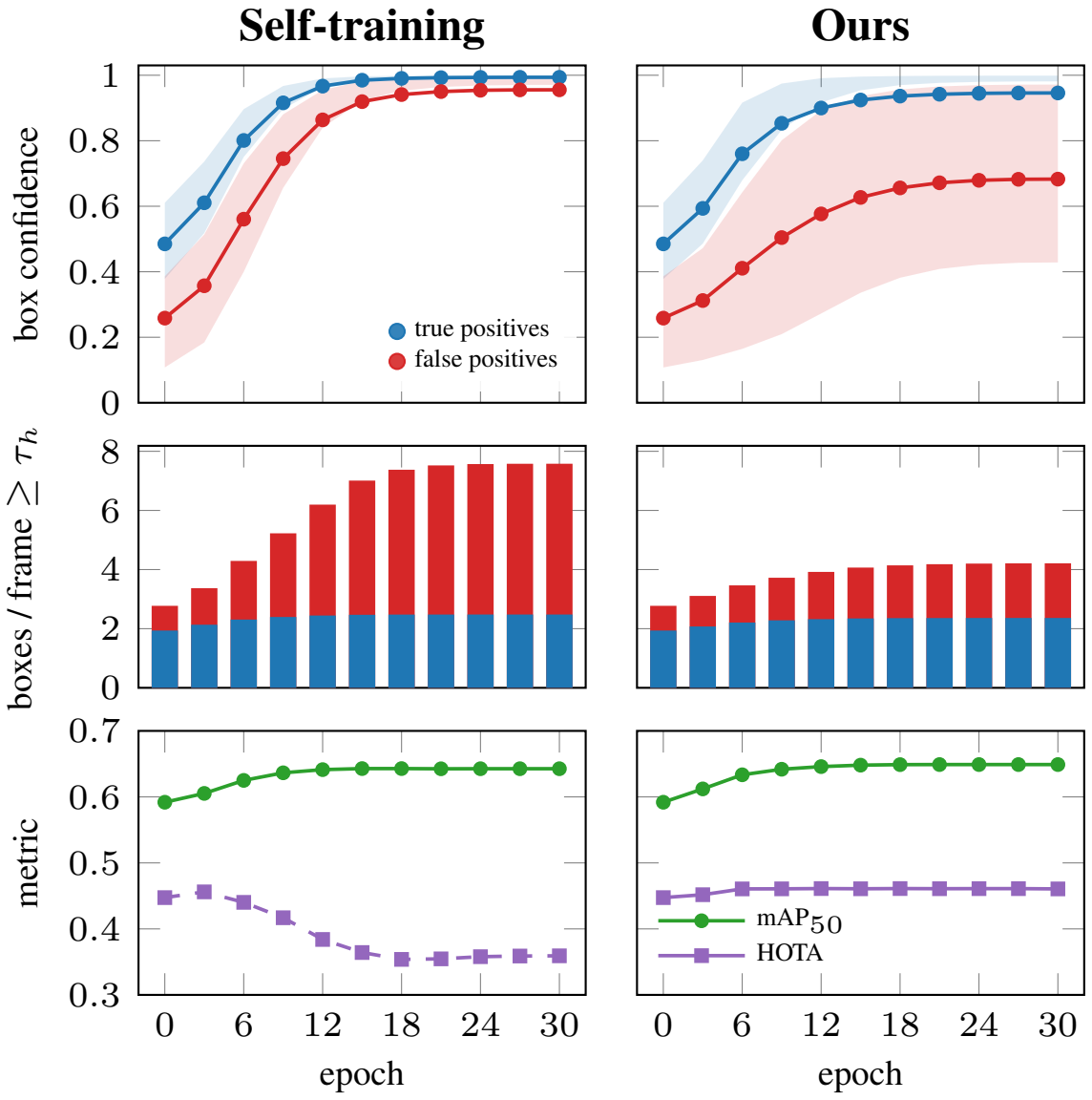
\begin{figure}[t]
\centering
\definecolor{Czero}{HTML}{1F77B4}\definecolor{Ctwo}{HTML}{2CA02C}\definecolor{Cthree}{HTML}{D62728}\definecolor{Cfour}{HTML}{9467BD}
\begin{tikzpicture}[font=\scriptsize]
\begin{groupplot}[group style={group size=2 by 3, horizontal sep=0.14in, vertical sep=0.1175in, x descriptions at=edge bottom, y descriptions at=edge left},
  scale only axis, width=1.22in, xmin=-2, xmax=32, xtick={0,6,...,30}, tick label style={font=\scriptsize}, label style={font=\scriptsize},
  clip=false,
  xticklabel style={/pgf/number format/fixed}, yticklabel style={/pgf/number format/fixed}, xlabel={epoch}, xlabel style={yshift=2pt}, ylabel style={at={(axis description cs:-0.185,0.5)}, anchor=south}]
\nextgroupplot[height=0.92in, ylabel={box confidence}, ymin=0, ymax=1.03, ytick={0,0.2,...,1}, legend style={at={(0.98,0.03)}, anchor=south east, font=\tiny, draw=none, fill=white, fill opacity=0.9, text opacity=1, inner sep=1.5pt, row sep=-3pt}, legend cell align=left]
\addplot[draw=none, fill=Czero, fill opacity=0.15, forget plot] coordinates {(0,0.3777) (3,0.5181) (6,0.7503) (9,0.8973) (12,0.9630) (15,0.9856) (18,0.9926) (21,0.9950) (24,0.9959) (27,0.9962) (30,0.9963) (30,0.9992) (27,0.9992) (24,0.9991) (21,0.9989) (18,0.9984) (15,0.9967) (12,0.9903) (9,0.9673) (6,0.8965) (3,0.7366) (0,0.6106)} --cycle;
\addplot[draw=none, fill=Cthree, fill opacity=0.15, forget plot] coordinates {(0,0.1077) (3,0.1840) (6,0.3996) (9,0.6560) (12,0.8396) (15,0.9228) (18,0.9527) (21,0.9641) (24,0.9687) (27,0.9703) (30,0.9705) (30,0.9951) (27,0.9950) (24,0.9946) (21,0.9935) (18,0.9904) (15,0.9818) (12,0.9550) (9,0.8807) (6,0.7310) (3,0.5140) (0,0.3860)} --cycle;
\addplot[Czero, mark=*, mark size=1.1pt, line width=0.7pt, forget plot] coordinates {(0,0.4851) (3,0.6106) (6,0.8009) (9,0.9157) (12,0.9667) (15,0.9848) (18,0.9904) (21,0.9926) (24,0.9934) (27,0.9937) (30,0.9937)};
\addplot[Cthree, mark=*, mark size=1.1pt, line width=0.7pt, forget plot] coordinates {(0,0.2584) (3,0.3572) (6,0.5605) (9,0.7454) (12,0.8637) (15,0.9194) (18,0.9410) (21,0.9501) (24,0.9541) (27,0.9553) (30,0.9555)};
\addlegendimage{only marks, mark=*, mark size=1.5pt, Czero}\addlegendentry{true positives}
\addlegendimage{only marks, mark=*, mark size=1.5pt, Cthree}\addlegendentry{false positives}
\nextgroupplot[height=0.92in,  ymin=0, ymax=1.03, ytick={0,0.2,...,1}]
\addplot[draw=none, fill=Czero, fill opacity=0.15, forget plot] coordinates {(0,0.3777) (3,0.4857) (6,0.6790) (9,0.8329) (12,0.9170) (15,0.9540) (18,0.9698) (21,0.9767) (24,0.9797) (27,0.9809) (30,0.9811) (30,0.9988) (27,0.9988) (24,0.9987) (21,0.9984) (18,0.9977) (15,0.9959) (12,0.9909) (9,0.9746) (6,0.9163) (3,0.7400) (0,0.6106)} --cycle;
\addplot[draw=none, fill=Cthree, fill opacity=0.15, forget plot] coordinates {(0,0.1077) (3,0.1305) (6,0.1644) (9,0.2094) (12,0.2724) (15,0.3358) (18,0.3816) (21,0.4085) (24,0.4217) (27,0.4273) (30,0.4284) (30,0.9715) (27,0.9713) (24,0.9698) (21,0.9658) (18,0.9566) (15,0.9364) (12,0.8929) (9,0.8014) (6,0.6425) (3,0.4721) (0,0.3860)} --cycle;
\addplot[Czero, mark=*, mark size=1.1pt, line width=0.7pt, forget plot] coordinates {(0,0.4851) (3,0.5935) (6,0.7602) (9,0.8533) (12,0.8999) (15,0.9244) (18,0.9363) (21,0.9420) (24,0.9447) (27,0.9457) (30,0.9459)};
\addplot[Cthree, mark=*, mark size=1.1pt, line width=0.7pt, forget plot] coordinates {(0,0.2584) (3,0.3121) (6,0.4107) (9,0.5043) (12,0.5766) (15,0.6269) (18,0.6560) (21,0.6716) (24,0.6792) (27,0.6823) (30,0.6828)};
\nextgroupplot[height=0.66in, ylabel={boxes / frame $\geq\tau_h$}, ymin=0, ymax=8.185, ytick={0,2,4,6,8}]
\addplot[ybar, bar width=5.19pt, fill=Cthree, draw=none] coordinates {(0,2.7735) (3,3.3687) (6,4.2921) (9,5.2260) (12,6.1961) (15,7.0091) (18,7.3760) (21,7.5223) (24,7.5675) (27,7.5779) (30,7.5789)};
\addplot[ybar, bar width=5.19pt, fill=Czero, draw=none] coordinates {(0,1.9375) (3,2.1338) (6,2.3090) (9,2.3959) (12,2.4455) (15,2.4702) (18,2.4775) (21,2.4788) (24,2.4799) (27,2.4798) (30,2.4798)};
\nextgroupplot[height=0.66in,  ymin=0, ymax=8.185, ytick={0,2,4,6,8}]
\addplot[ybar, bar width=5.19pt, fill=Cthree, draw=none] coordinates {(0,2.7735) (3,3.1083) (6,3.4650) (9,3.7228) (12,3.9207) (15,4.0671) (18,4.1419) (21,4.1813) (24,4.2018) (27,4.2100) (30,4.2113)};
\addplot[ybar, bar width=5.19pt, fill=Czero, draw=none] coordinates {(0,1.9375) (3,2.0750) (6,2.2078) (9,2.2824) (12,2.3224) (15,2.3471) (18,2.3570) (21,2.3598) (24,2.3621) (27,2.3628) (30,2.3627)};
\nextgroupplot[height=0.72in, ylabel={metric}, ymin=0.3, ymax=0.7, ytick={0.3,0.4,...,0.7}]
\addplot[Ctwo, mark=*, mark size=1.1pt, line width=0.7pt] coordinates {(0,0.5919) (3,0.6053) (6,0.6250) (9,0.6365) (12,0.6413) (15,0.6429) (18,0.6429) (21,0.6426) (24,0.6427) (27,0.6427) (30,0.6427)};
\addplot[Cfour, dashed, mark=square*, mark size=1.1pt, line width=0.7pt, mark options={solid}] coordinates {(0,0.4474) (3,0.4561) (6,0.4402) (9,0.4169) (12,0.3840) (15,0.3642) (18,0.3538) (21,0.3546) (24,0.3579) (27,0.3589) (30,0.3592)};
\nextgroupplot[height=0.72in,  ymin=0.3, ymax=0.7, ytick={0.3,0.4,...,0.7}, legend style={at={(0.03,0.04)}, anchor=south west, font=\tiny, draw=none, fill=none, inner sep=1pt, row sep=-2pt}, legend cell align=left]
\addplot[Ctwo, mark=*, mark size=1.1pt, line width=0.7pt] coordinates {(0,0.5919) (3,0.6121) (6,0.6335) (9,0.6419) (12,0.6459) (15,0.6481) (18,0.6489) (21,0.6490) (24,0.6490) (27,0.6490) (30,0.6490)};
\addplot[Cfour, solid, mark=square*, mark size=1.1pt, line width=0.7pt, mark options={solid}] coordinates {(0,0.4474) (3,0.4518) (6,0.4606) (9,0.4607) (12,0.4611) (15,0.4608) (18,0.4611) (21,0.4609) (24,0.4610) (27,0.4610) (30,0.4606)};
\legend{mAP$_{50}$, HOTA}
\end{groupplot}
\node[anchor=base, font=\small\bfseries, inner sep=0] at ([yshift=5pt]group c1r1.north) {Self-training};
\node[anchor=base, font=\small\bfseries, inner sep=0] at ([yshift=5pt]group c2r1.north) {Ours};
\end{tikzpicture}
\caption{\textbf{(Top)}
Under self-training (\textit{Left}), box confidences inflate when pseudo-labels are noisy. 
Our method (\textit{Right}) instead selects pseudo-labels by temporal persistence, and as a result, the confidence of false-positive boxes flattens.
\textbf{(Middle)}
Self-training increases the number of boxes per frame over the tracker's confidence gate (more false positives) over epochs.
Our method's boxes per frame plateau.
\textbf{(Bottom)}
With self-training, mAP$_{50}$ increases while HOTA decreases. With ours, both rise.
}
\label{fig:epochs}
\end{figure}

\Cref{tab:results} lists results from the experiments in \cref{tab:arms}.

\subsection{Q1: Does self-training raise target mAP$_{50}$?}
\label{sec:results-map}

\noindent\textbf{Yes, when pseudo-labels are not noisy.}
Self-training raises mAP$_{50}$ on 4/6 experiments and lowers it on 2/6 (Def-DETR on CFC22 and AnimalTrack) (\cref{tab:results}).
Where mAP$_{50}$ falls, pseudo-labels with $\tau_\ell <$ scores $ \leq \tau_h$ are mostly clutter (\cref{tab:suppl-band}) 
and the adapted detector learns the clutter.

\subsection{Q1: Does self-training miscalibrate detectors?}
\label{sec:diagnosis}

\noindent\textbf{For most experiments on these datasets, yes.} 
Self-training makes every detector over-confident, except the one whose source detector under-detects.
D-ECE rises on 5/6 experiments (\cref{tab:results}, \cref{fig:reliability,fig:reliability_all}).
The exception is AnimalTrack-YOLOv5, whose source under-detects and is under-confident, so the same confidence push moves 
predictions toward the truth.

\noindent\textbf{Where the detector is over-confident, fixed-threshold HOTA falls even where mAP$_{50}$ rose.}
mAP$_{50}$ reads only the ranking, which self-training improves.
The tracker keeps every box that clears the $\tau_h$ and $\tau_\ell$ gates, and after self-training too many do.
On the over-confident experiments roughly 90\% of the boxes are false positives.
The clutter becomes tracks, and HOTA falls on 5/6 experiments, three of them with a higher mAP$_{50}$.

\cref{fig:epochs} shows CFC22's epoch-by-epoch adaptation under self-training vs. \NAME{}.
Under self-training, the number of boxes predicted per frame above $\tau_h$ rises, increasing
the noise admitted to start or contribute to tracks. This results in a lower HOTA, despite
a higher mAP$_{50}$. \NAME{} reaches the same increased mAP$_{50}$ while slightly increasing HOTA.

\begin{table*}[t]
\centering
\small
\setlength{\tabcolsep}{3.5pt}
\begin{tabular}{@{}llcccccccc@{}}
\toprule
 & & \multicolumn{2}{c}{mAP$_{50}$} & \multicolumn{2}{c}{D-ECE} & boxes/fr. & \multicolumn{2}{c}{HOTA} \\
\cmidrule(lr){3-4}\cmidrule(lr){5-6}\cmidrule(lr){8-9}
Set & Experiment & raw & $+$\TTNAME{} & raw & remap & $\ge\tau_h$ & fixed gate & matched $+$\TTNAME{} \\
\midrule
CFC22, YOLOv5 & Source & 0.592 & 0.623 & 0.147 & -- & 2.8 & 0.447 & 0.462 \\
\quad{\footnotesize GT $3.2$ boxes/fr.} & Self-training & 0.643 & 0.656 & 0.432 & 0.018 & 7.6 & 0.359 & 0.462 \\
 & Trajectory-only & 0.644 & 0.662 & 0.302 & 0.111 & 4.3 & 0.447 & 0.469 \\
 & \NAME{}-U & 0.648 & 0.666 & 0.309 & 0.102 & 4.4 & 0.447 & \textbf{0.475} \\
 & \NAME{} & \textbf{0.649} & \textbf{0.666} & 0.296 & 0.111 & 4.2 & \textbf{0.450} & 0.472 \\
\midrule
CFC22, Def-DETR & Source & 0.462 & 0.477 & 0.066 & -- & 3.0 & 0.378 & 0.378                                    \\
\quad{\footnotesize GT $3.2$ boxes/fr.} & Self-training & 0.192 & 0.256 & 0.737 & 0.083 & 34.3 & 0.136 & 0.224                                    \\
 & Trajectory-only & 0.396 & 0.451 & 0.509 & 0.049 & 4.9 & 0.374 & 0.384                                    \\
 & \NAME{}-U & 0.380 & 0.398 & 0.386 & 0.115 & 5.7 & 0.306 & 0.349                                    \\
 & \NAME{} & \textbf{0.502} & \textbf{0.514} & 0.261 & 0.162 & 3.7 & \textbf{0.402} & \textbf{0.419}                                \\
\midrule
Fluo-N2DL-HeLa, YOLOv5 & Source & 0.883 & 0.890 & 0.092 & -- & 36.3 & 0.600 & 0.600 \\
\quad{\footnotesize GT $30.9$ boxes/fr.} & Self-training & 0.903 & 0.906 & 0.221 & 0.168 & 38.5 & 0.594 & 0.601 \\
 & Trajectory-only & 0.907 & 0.910 & 0.182 & 0.180 & 36.5 & \textbf{0.602} & \textbf{0.603} \\
 & \NAME{}-U & \textbf{0.908} & \textbf{0.911} & 0.187 & 0.184 & 36.6 & \textbf{0.602} & 0.602 \\
\midrule
Fluo-N2DL-HeLa, Def-DETR & Source & 0.739 & 0.731 & 0.102 & -- & 31.6 & \textbf{0.497} & 0.500                                    \\
\quad{\footnotesize GT $30.9$ boxes/fr.} & Self-training & 0.810 & 0.810 & 0.396 & 0.160 & 46.7 & 0.435 & \textbf{0.515}                                \\
 & Trajectory-only & \textbf{0.819} & \textbf{0.812} & 0.239 & 0.061 & 35.9 & 0.494 & 0.501                                    \\
 & \NAME{}-U & 0.723 & 0.702 & 0.148 & 0.133 & 34.0 & 0.469 & 0.470                                    \\
\midrule
AnimalTrack, YOLOv5 & Source & 0.512 & 0.518 & 0.134 & -- & 10.4 & 0.351 & 0.362 \\
\quad{\footnotesize GT $17.3$ boxes/fr.} & Self-training & \textbf{0.526} & \textbf{0.534} & 0.078 & 0.121 & 14.3 & \textbf{0.371} & \textbf{0.368} \\
 & Trajectory-only & 0.518 & 0.525 & 0.050 & 0.077 & 12.6 & 0.367 & 0.364 \\
 & \NAME{}-U & 0.515 & 0.522 & 0.040 & 0.073 & 12.1 & 0.366 & \textbf{0.368} \\
 & \NAME{} & 0.517 & 0.524 & 0.050 & 0.075 & 12.6 & 0.367 & 0.366 \\
\midrule
AnimalTrack, Def-DETR & Source & 0.518 & 0.523 & 0.018 & -- & 12.7 & \textbf{0.365} & 0.367                               \\
\quad{\footnotesize GT $17.3$ boxes/fr.} & Self-training & 0.481 & 0.488 & 0.396 & 0.029 & 19.1 & 0.335 & 0.350                               \\
 & Trajectory-only & 0.492 & 0.498 & 0.278 & 0.084 & 15.0 & 0.364 & 0.363                               \\
 & \NAME{}-U & 0.494 & 0.502 & 0.261 & 0.043 & 22.0 & 0.315 & 0.353      \\
 & \NAME{} & \textbf{0.529} & \textbf{0.535} & 0.250 & 0.062 & 21.4 & 0.344 & \textbf{0.372}                           \\
\bottomrule
\end{tabular}
\caption{Self-training inflates confidence on 5/6 sets. D-ECE rises and HOTA at the fixed gate falls.
Our best experiment on each set raises mAP$_{50}$ over the source and, after \TTNAME{}, tracks at or above it.
The label-free remap returns every adapted D-ECE to within 0.1 of the source's. 
The experiments are defined in \cref{tab:arms}, \NAME{} and \NAME{}-U in \cref{sec:trace} and \TTNAME{} in \cref{sec:calibration}.
\textbf{Bold}: best of the set.}
\label{tab:results}
\end{table*}
\begin{figure}[t]
\centering
\input{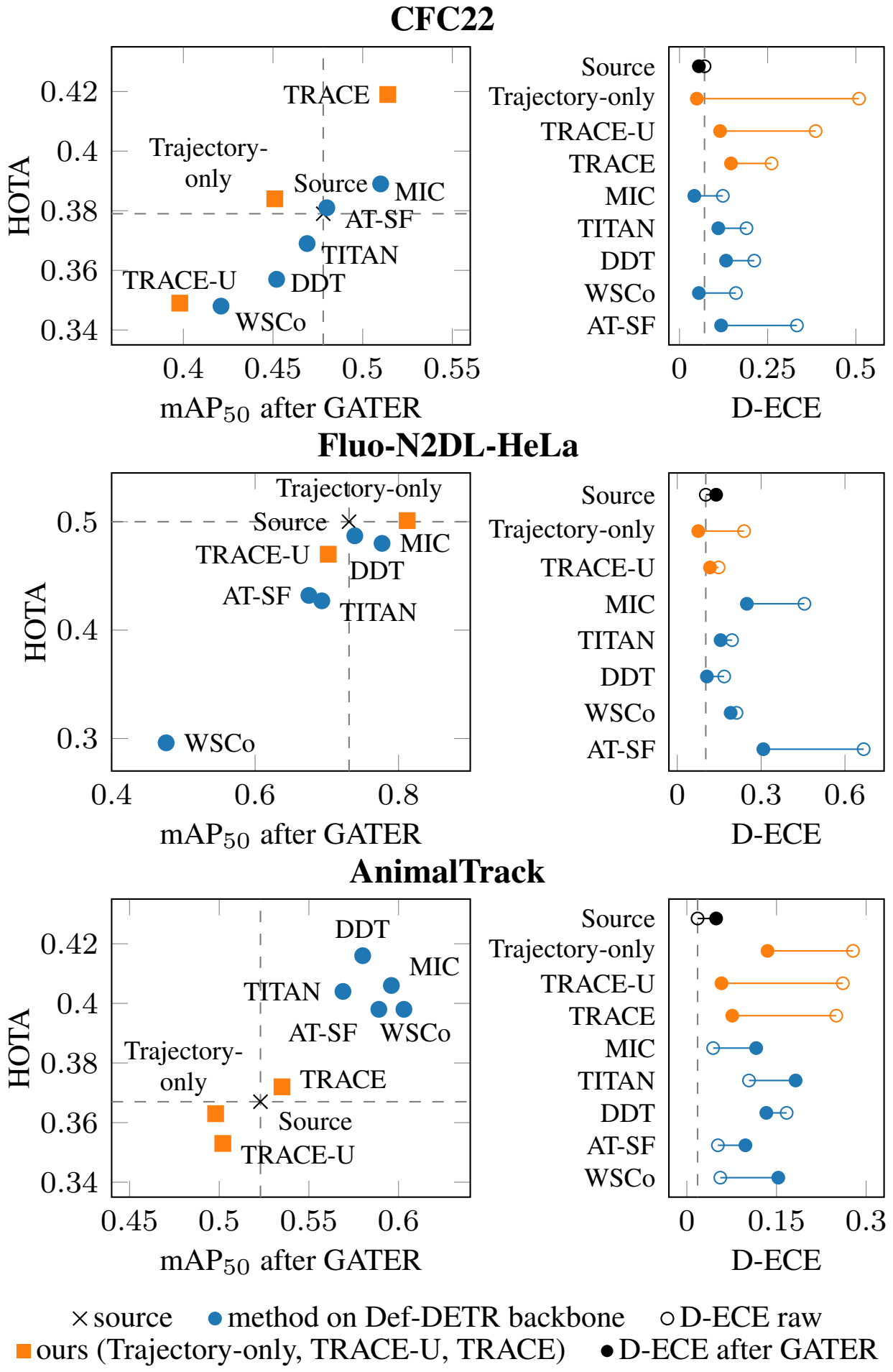}
\caption{\textbf{On low-SNR video (CFC22, Fluo-N2DL-HeLa), ours leads detection and tracking, and most existing methods track worse than the source.
On higher-SNR video (AnimalTrack), existing methods lead. Every method ends less calibrated than the source.}
All methods share one Def-DETR source per dataset.
\textbf{Left:} mAP$_{50}$ vs.\ HOTA, both after \TTNAME{} at the matched density, one marker per method.
Dashed lines are the source, so markers up and right of them beat it on both.
\textbf{Right:} D-ECE raw (open) and after \TTNAME{} (filled) against the source's raw D-ECE (dashed).
Every method is source-free. AT-SF is the source-free run of Adaptive Teacher, which \cref{tab:samebb} 
also reports as a joint run.
Numbers are in \cref{tab:samebb} and calibration diagrams in \cref{fig:reliability_ports,fig:reliability_ports_gater}.}
\label{fig:ports}
\end{figure}

\subsection{Q2: Can persistence restore the confidences?}
\label{sec:results-repair}

\noindent\textbf{During training, yes in part. Persistence keeps the detection gain and closes part of the confidence drift.}
The right column of \cref{fig:epochs} shows this epoch by epoch.
Using trajectories to select pseudo-labels matches or beats self-training's mAP$_{50}$ on 5/6 experiments (\cref{tab:results}), 
D-ECE falls wherever self-training raised it, and HOTA moves with mAP$_{50}$ again.

\noindent\textbf{At inference, yes. Re-scoring raises mAP$_{50}$ on most detectors, and the remap returns D-ECE to the source's D-ECE.}
Re-scoring raises mAP$_{50}$ on all of our experiments except the Fluo-DETR ones, and on every other method trained on the shared Def-DETR (\cref{tab:samebb}).
It improves the ranking but does not calibrate, because it only moves the scores of persistent boxes upward.
The remap, applied after it, returns every adapted detector's D-ECE to 
within $0.1$ of its source's and beats temperature scaling fitted on 
target labels on every adapted CFC22 and AnimalTrack Def-DETR experiment (\cref{tab:suppl-calibrators-perarm}, \cref{fig:reliability_ports_gater}).

\noindent\textbf{Our combined methods restore the confidences while improving detection and tracking performance}.
After train- and test-time adaptation, the repaired detectors track as well as or better than the source, and the overdetection from self-training disappears.
\NAME{} after \TTNAME{} is at or above its source on both mAP$_{50}$ and HOTA across all detectors, and \NAME{}-U, which 
reads no target label, matches \NAME{} on CFC22-YOLOv5.
The Supp. Mat. reads the same comparison clip by clip against the leading other method of each dataset (\cref{fig:perclip}).
On Fluo-DETR, trajectory-only self-training is the top performer.
In the Fluo dataset, the counts of objects are not persistent (the dataset is of nuclei splitting), so trajectories help while counts hurt.

\subsection{Q2 (ablation): Which component adds what?}
\label{sec:results-ablation}

\noindent\textbf{Self-training improves detection, persistence improves calibration, and the count matters when there are too many false pseudo-labels} (\cref{tab:results}).
Trajectory-only improves on self-training on 5/6 experiments while lowering every D-ECE it raised, and \NAME{} improves on trajectory-only on 3/4 experiments that run it. 
On YOLOv5, the count adds nothing to calibration.
On CFC22-DETR, persistence alone still leaves too many false positives above the frozen tracker threshold. 
The count cap removes some of them.
On Fluo-DETR trajectory-only leads mAP$_{50}$ and HOTA, perhaps because cells divide within a window.

In the Supp.\ Mat., we further ablate the count.
A count error of up to $\pm30\%$ barely moves mAP$_{50}$ (\cref{sec:suppl-countnoise}) and the count alone, with no tracker, does not adapt the detector (\cref{sec:suppl-countonly}).
To test whether the count supervision helps beyond our method, and to fairly compare supervision levels, we also add the count loss to the existing unsupervised source-free domain-adaptation methods (\cref{fig:ports-stages}).
It raises detection performance on all but WSCo on CFC22 and lowers it on AnimalTrack, where most pseudo-labels are correct and do not need filtering.

\subsection{Q3: Are tracking gains calibration effects?}
\label{sec:results-protocol}

\looseness=-1
\noindent\textbf{In part, yes. Fixed-gate HOTA only partly follows detection quality, and the remainder is the confidence scale.}
Across the AnimalTrack adaptations of \cref{tab:samebb}, fixed-gate HOTA follows mAP$_{50}$ at only $\rho_s=+0.30$.
At the matched density, every detector passes the same number of boxes per frame, so detectors differ only in how many boxes are right.
There, HOTA follows mAP$_{50}$ at $\rho_s=+0.79$.
Only the confidence scale changes between the two readings, so the gap between the two correlations is a calibration effect.
The gap is smaller on CFC22 ($+0.82$ to $+0.87$) and Fluo ($+0.71$ to $+0.84$).
On AnimalTrack, part of a fixed-gate tracking gain reflects a shifted confidence scale, not stronger detection.

\section{Discussion}
\label{sec:discussion}

\subsection{Limitations}
\label{sec:limitations}

\noindent\textbf{Experiments are single runs at fixed epochs.}
No label from either domain selects a model, so every method is read at its schedule's end, not necessarily at its best.
We did this to be source-free and target-label free, but it is a limitation.

\noindent\textbf{The remap transfers the source's calibration and cannot exceed it.}
On AnimalTrack-YOLOv5 the source detects too few animals, so the remap raises every adapted D-ECE.

\noindent\textbf{Persistence admits clutter that persists, and the detector learns it.}
Sonar near-field noise and nuclei cut by a tile border persist as false tracks.
On clips with this clutter, \NAME{} trails every ported method (\cref{sec:suppl-qualitative}).

\noindent\textbf{Persistence removes false pseudo-labels and cannot add missed objects.}
On AnimalTrack its pseudo-labels are mostly correct but miss half the animals, and \NAME{} does not recover them (\cref{sec:suppl-forensics}).

\subsection{Future work}

\noindent\textbf{Keep the scale during training, not only after it.}
A loss that holds the detector to the source's density during adaptation could make the test-time step unnecessary.

\noindent\textbf{Let persistence select negatives as well as positives.}
The clutter the filter admits does not move and recurs where objects rarely are (\cref{fig:clutter}).
The same tracker could mark these tracks as hard negatives.

\noindent\textbf{Pair persistence with a method that adds labels.}
Existing methods recover animals the source misses but are less precise than \NAME{} on CFC22 and Fluo (\cref{sec:suppl-allresults-ports}).
Selecting their teacher's boxes by persistence instead of confidence could combine their recall with \NAME{}'s precision.

\section{Conclusion}
\label{sec:conclusion}

We introduce \NAME{} and \TTNAME{}, a source-free framework that adapts pretrained object detectors to video domains using temporal persistence during adaptation and after it.
\NAME{} self-trains only on detections that persist along trajectories, with optional count labels, and \TTNAME{} re-scores and remaps the adapted detector onto its source's score density.
Together, these steps turn unreliable per-frame detections from a pretrained model into a usable training signal and keep the tracker's source-defined thresholds meaningful.
On three visually distinct domains (sonar, microscopy, and natural video), they restore the calibration that self-training breaks while matching or improving on the source's detection and tracking, across two detector architectures and with at most a weak count label from the target.

\section{LLM Usage Statement}
We used Anthropic's Claude Opus 5.5 model to:
(1) Write code for our experiments,
(2) Port existing baselines onto the shared Def-DETR backbone,
(3) Translate figures to latex tikz, so that all results are in latex,
(4) Edit sentences in latex for concision,
(5) Fix latex errors.
We have reviewed/verified the code and the results.

{
    \small
    \bibliographystyle{ieeenat_fullname}
    \bibliography{main}
}

\clearpage  %

\appendix
\maketitlesupplementary

This supplement gives the method details and settings, the per-set results behind every table of the main paper, the ablations of \NAME{}, and qualitative examples.
\Crefrange{sec:suppl-q1}{sec:suppl-q3} follow the three questions of \cref{sec:experiments}.

\section*{Ethics statement}
\label{sec:suppl-ethics}

\textbf{This work uses only public datasets and collects no new data.}
No animals were handled and no human participants were involved.
\NAME{} adapts without target labels, so we recommend validating its counts against a few human annotations before they inform any management or scientific decision.

\section{Method details}
\label{sec:suppl-method}

\textbf{Top-$K$ prediction set and matching.}
A training forward pass scores every query (Deformable DETR) or anchor cell (YOLO).
Feeding all of them to the loss could drown it in background, so only the $K$ highest-scoring predictions $\mathcal{K}_t$ are kept. 
We set $K$ to the number of boxes the source detector scored above $\tau_h$ on that frame.
We clip $K$ to $[10,100]$.
These $K$ predictions are Hungarian-matched to the frame's pseudo-label boxes on GIoU plus a confidence term.
Matched predictions receive the positive terms of \cref{eq:track_loss}. 
Unmatched ones receive the background term.

\textbf{Loss terms.}
$\mathcal{L}_{\mathrm{ce}}$ is binary cross-entropy on $\hat{p}^{(t)}_j$ toward one for every prediction assigned to a box in $\mathcal{D}_{\mathrm{match}}$.
$\mathcal{L}_{\mathrm{bbox}}$ and $\mathcal{L}_{\mathrm{giou}}$ are the L1 and generalized-IoU distances between a matched box $\hat{b}^{(t)}_j$ and its trajectory-derived pseudo-box $b^{(t)\star}_j$\cite{carion2020detr}.
$\mathcal{L}_{\mathrm{ut}}$ penalizes the confidence of every prediction that overlaps a box in $\mathcal{D}_{\mathrm{ut}}$, weighted by the overlap, as a hard negative with a reduced weight\cite{han2018coteaching,xie2020noisystudent,xu2021softteacher}.
$\mathcal{L}_{\mathrm{bg}}$ is the mean confidence of the predictions left unassigned by the Hungarian matching.

\textbf{Soft-count.}
\label{sec:suppl-countform}
The soft count of \cref{sec:trace} sums the confidences of all $K$ predictions in $\mathcal{K}_t$, matched or not. 
This is the default soft count, and every Deformable DETR run uses it.
A variant, the \textit{matched} soft count, sums only the confidences of the predictions assigned to 
pseudo-labels on the frame, $\hat{N}^{(t)}_{\mathrm{soft}}=\sum_{j\in\mathcal{M}_t}\hat{p}^{(t)}_j$, where $\mathcal{M}_t$ is the set of assigned predictions.
Its gradient reaches only tracked objects, and a frame with no pseudo-label contributes nothing.
Every YOLOv5 run in this paper uses the matched variant.
On YOLOv5 the top-$K$ set holds many anchors below the gate whose summed confidence already exceeds the count, so the default pushes every anchor down and the detector toward predicting nothing.
On Deformable DETR the variant leaves the unassigned queries to the background term alone, and the head floods.

\textbf{Adaptive background weight.}
The background term is scaled by
\begin{equation}
\textstyle w_{\mathrm{bg}}^{\mathrm{eff}} = w_{\mathrm{bg}} \left(1 + \lambda_{\mathrm{adapt}} \cdot \max(0, \hat{N} - N_i)\right),
\end{equation}
where $\hat{N}$ is the current predicted trajectory count of the window.
We set $\lambda_{\mathrm{adapt}}=0.5$ on Def-DETR and $0$ on YOLOv5 (\cref{tab:lossweights}).
When the detector over-counts, the background penalty grows.
Unlike re-weighting schemes keyed to per-detection confidence\cite{li2022cross,umt2021}, the coefficient is a window-level count residual.
It is applied to $\mathcal{L}_{\mathrm{bg}}$ only.
Untracked boxes are often ambiguous foreground, and amplifying their penalty under count error suppresses weak true positives.
The trajectory-only experiments set $\lambda_{\mathrm{adapt}}=0$.

\textbf{\TTNAME{} recipe.}
The re-scoring recipe is fixed on the source domain's validation video before any target number is read (\cref{tab:suppl-tt-recipes}).
A grid covers the tubelet window, the linking gate and per-frame NMS.
We keep the variant with the highest mAP$_{50}$ among those that do not lower HOTA.
For the YOLOv5 detectors the pick is a window of $\pm5$ frames, a linking gate of $0.01$, a minimum tubelet length of $2$ and NMS  at IoU $0.25$.
For Deformable DETR the grid was run on the NMS-free output, and the pick is the same window with a linking gate of $0.1$ and per-frame NMS at IoU $0.5$ on the linking pool.
Every Deformable DETR number of this paper is read under per-frame NMS at IoU $0.25$ on the detector's output, which leaves no pair the recipe's NMS could remove.

\section{Datasets and settings}
\label{sec:suppl-data}

\subsection{Dataset statistics}
\label{sec:suppl-datasets}

\Cref{tab:datasets} gives the statistics of the three datasets of \cref{sec:datasets}.
CFC22's objects (fish) range from small to large and from faint to clear, and they are intermittently visible.
AnimalTrack covers ten species, and its source is the train and validation splits ($26$ and $6$ clips).
We include it as the case where \NAME{}'s assumptions are weakest.
\Cref{sec:suppl-micro} describes the tiling of Fluo-N2DL-HeLa.

\begin{table*}[t]
\centering
\small
\setlength{\tabcolsep}{4pt}
\begin{tabular}{@{}lccc@{}}
\toprule
 & CFC22 & Fluo-N2DL-HeLa & AnimalTrack \\
\midrule
Imagery & sonar & fluorescence & RGB \\
Camera & static & static & moving \\
Source clips & 482 & 2 (synthetic) & 32 \\
Target clips & 69 & 12 $+$ 12 tiles & 26 \\
Target frames & 13{,}159 & 2{,}208 & 13{,}167 \\
Frames/clip (mean) & 191 & 92 & 506 \\
Objects/clip (median) & 5 & 82 & 37 \\
Boxes/frame, src$\rightarrow$tgt & 0.81$\rightarrow$3.19 & 27.8$\rightarrow$30.9 & 16.1$\rightarrow$18.5 \\
Box side (median px) & 40 & 27 & 159 \\
Image size (W$\times$H) & ${\sim}217{\times}485$ & $367{\times}350$ tiles & 720p--1440p \\
\bottomrule
\end{tabular}
\caption{\textbf{The three datasets differ in imagery, object density and object size.}
Statistics are from the target annotations unless the row names the source.
Fluo-N2DL-HeLa is counted on its $3{\times}2$ tiles.}
\label{tab:datasets}
\end{table*}

\subsection{Detector and training settings}
\label{sec:suppl-settings}

This section gives the settings each detector shares across datasets, which \cref{sec:detectors} summarizes.
\Cref{tab:settings} gives what changes between dataset-detector pairs, and \cref{tab:lossweights} the loss weights, which are set once per detector family.

\textbf{Source detectors.}
Each source detector is trained on its dataset's source split with the detector's standard supervised recipe, and the checkpoint with the highest source-validation mAP$_{50}$ is the source model.

YOLOv5s is the Ultralytics YOLOv5s, initialized from COCO weights and trained on the source split with the Ultralytics default augmentation at the input size of its set.
The Ultralytics trainer picks the optimizer from the run length, AdamW at $2{\times}10^{-3}$ under $10{,}000$ iterations and SGD at $10^{-2}$ above. 
Every source here falls under, so all three use AdamW with momentum $0.9$, batch $16$, weight decay $5{\times}10^{-4}$, a three-epoch warmup and a linear decay.

For Def-DETR, we use the DDT implementation\cite{ddt2025} of Deformable DETR: an ImageNet-pretrained ResNet-50 with three feature levels, six encoder and six decoder layers, hidden size $256$, $300$ queries and dropout $0.1$ during source training, trained with horizontal flips and the $800$-pixel short-edge resize on the annotated source frames.
Its loss is DDT's.
It sums a focal classification term ($\alpha=0.25$, weight 2), an L1 box term (weight 5) and a GIoU box term (weight 2) over all six decoder layers.
The learning rate is $2{\times}10^{-4}$ and drops ten-fold at the epoch in \cref{tab:settings}. The batch is $2$ ($8$ on AnimalTrack), the weight decay $10^{-4}$ and gradients are clipped at $0.5$.

\textbf{Adaptation.}
The target clips are cut into windows of consecutive frames that do not overlap.
For CFC22 and AnimalTrack, windows are $\min(100, f)$ frames, where $f$ is the number of frames left in the clip.
For Fluo, windows are $23$ frames (\cref{sec:suppl-micro}).
Each window is one training sample and takes one optimizer step, so the steps per epoch in \cref{tab:settings} are the windows per epoch.
Both detectors adapt with AdamW ($\beta_1=0.9$, $\beta_2=0.999$), weight decay $0.01$, gradient clipping at norm $1$ and cosine annealing to the final epoch.
A whole window does not fit in GPU memory, so the detector processes it four frames at a time.
Gradients accumulate over these chunks before the single optimizer step.
Each chunk's loss is divided by the window length, so the step uses the mean per-frame loss over the window.
YOLOv5 trains the two branches of its Detect head, $2.1$M of $9.1$M parameters, with the backbone and neck frozen.
Def-DETR trains all $40.0$M of its parameters, with only the backbone's batch-norm layers frozen.
The count-loss weight ramps linearly from $5\%$ of its value over the warmup epochs of \cref{tab:lossweights}.
For the first ten epochs the background term is computed on a random $60\%$ of the unassigned predictions.
Input size is the longest side for YOLOv5 and the short edge, capped at $1{,}332$ on the long side, for Def-DETR.
Input sizes are fixed per dataset-detector pair and are identical in adaptation and evaluation.

\textbf{Model selection.}
No target label selects a model.
Each experiment's epoch budget is fixed before training (\cref{tab:settings}) and every number is read at the final epoch.
Due to resource constraints, single runs are reported.

\textbf{Evaluation tracker and gates.}
\label{sec:suppl-trackers}
This tracker turns a detector's boxes into the tracks that we score.
For evaluation, every experiment on every dataset uses the same online tracker, ByteTrack\cite{zhang2022bytetrack}, so a difference in HOTA comes from the detector.
ByteTrack matches boxes to tracks by IoU with a Kalman prediction, in two rounds.
Boxes above the high gate $\tau_h$ are matched first and may start a track.
Boxes between the low gate $\tau_\ell$ and $\tau_h$ are matched second and may only extend one.
The gates are $\tau_h=0.3$ and $\tau_\ell=0.1$ for both detectors.
The association IoU threshold is $0.01$.
A track is confirmed after $4$ hits ($3$ on AnimalTrack) and dropped after $27$ frames without a match.
These values come from one sweep per dataset on the YOLOv5 and Def-DETR source detectors, keeping the setting with the highest source-validation HOTA.
Fluo-N2DL-HeLa inherits CFC22's values unchanged, since its nuclei move a tenth of a box side per frame and consecutive boxes overlap.
No value is re-tuned on the target.
ByteTrack was chosen over two other trackers on the source detectors of CFC22 and AnimalTrack (\cref{sec:suppl-tracker}).
Tracking metrics are computed by TrackEval\cite{luiten2021hota} and aggregated over the test videos.

\textbf{Tracker for pseudo-label selection.}
This tracker decides which of the source detector's boxes become training labels (\cref{sec:trace}).
It runs before adaptation, on the unlabeled target videos.
It is the same ByteTrack as the evaluation tracker, with the same gates and IoU threshold and three differences.
It forms tracks more readily, confirming one after $2$ hits and keeping it for $30$ frames without a match.
\textit{It runs offline, so a second pass joins broken tracks.}
Two tracks are joined by Hungarian matching when one ends at most $30$ frames before the other begins and within two box diagonals of where it was heading.
It then keeps less, since only trajectories of at least $L_{\min}=12$ frames become positive pseudo-labels.
These values are the same in every experiment and were not tuned for any dataset or detector.
\Cref{sec:suppl-tracker} varies them one at a time.
Self-training uses no tracker and keeps every source box above $\tau_\ell$, the same pool this tracker links.

\textbf{Hardware.}
The YOLOv5 sources and the CFC22 and AnimalTrack Def-DETR sources were trained on one RTX A6000 (48 GB). 
The Fluo-N2DH-SIM+ Def-DETR source was trained on one L40S.
Adaptation ran on a shared SLURM cluster, one GPU per experiment: YOLOv5 experiments on a V100 (32 GB), Def-DETR experiments on an H200 for CFC22 and AnimalTrack and an L40S for Fluo-N2DL-HeLa.
Detection dumps, tracking and metrics ran on the A6000.
YOLOv5 uses PyTorch $2.7$ and Ultralytics $8.4$. 
Def-DETR uses PyTorch $2.5$ with the DDT deformable-attention kernels.

\begin{table*}[t]
\centering
\small
\setlength{\tabcolsep}{4pt}
\begin{tabular}{@{}llccccccccc@{}}
\toprule
 & & \multicolumn{3}{c}{Source training} & \multicolumn{6}{c}{Adaptation} \\
\cmidrule(lr){3-5}\cmidrule(lr){6-11}
Dataset & Detector & Epochs & Batch & LR drop & Input & Epochs & LR warmup & Steps/epoch & Steps & GPU \\
\midrule
CFC22 & YOLOv5 & 5 & 16 & -- & 896 & 30 & 3 & 69 & 2{,}070 & V100 \\
CFC22 & Def-DETR & 50 & 2 & 40 & 800 & 20 & 10 & 69 & 1{,}380 & H200 \\
AnimalTrack & YOLOv5 & 50 & 16 & -- & 640 & 30 & 3 & 26 & 780 & V100 \\
AnimalTrack & Def-DETR & 35 & 8 & 30 & 800 & 30 & 10 & 26 & 780 & H200 \\
Fluo-N2DL-HeLa & YOLOv5 & 40 & 16 & -- & 896 & 30 & 3 & 48 & 1{,}440 & V100 \\
Fluo-N2DL-HeLa & Def-DETR & 50 & 2 & 40 & 800 & 30 & 10 & 48 & 1{,}440 & L40S \\
\bottomrule
\end{tabular}
\caption{\textbf{Settings per dataset-detector pair.}
Source columns are those of the supervised source run; adaptation columns are shared by every experiment of the pair.
Steps per epoch is the number of optimizer steps per epoch; input is the longest side (YOLOv5) or the short edge (Def-DETR) in pixels.}
\label{tab:settings}
\end{table*}

\begin{table}[t]
\centering
\footnotesize
\setlength{\tabcolsep}{3pt}
\begin{tabular}{@{}lcc@{}}
\toprule
 & YOLOv5 & Def-DETR \\
\midrule
Trainable parameters & Detect head & all \\
Base learning rate & $3{\times}10^{-6}$ & $10^{-5}$ \\
LR warmup (epochs) & 3 & 10 \\
Precision & float32 & float16 \\
\midrule
$\mathcal{L}_{\mathrm{ce}}$ & 5 & 2 \\
$\mathcal{L}_{\mathrm{bbox}}$ & 1 & 1 \\
$\mathcal{L}_{\mathrm{giou}}$ & 0 & 0.5 \\
$\mathcal{L}_{\mathrm{ut}}$ & 0 & 0.5 \\
$\mathcal{L}_{\mathrm{bg}}$ & 0.3 & 0.3 \\
$\lambda_{\mathrm{adapt}}$ & 0 & 0.5 \\
$\mathcal{L}_{\mathrm{count}}$ & 5 & 5 \\
Count-loss warmup (epochs) & 3 & 10 \\
Top-$K$ cap & 100$^{\dagger}$ & 100 \\
\bottomrule
\end{tabular}
\caption{\textbf{Per-detector adaptation settings and loss weights}, set once per detector family.
The loss terms are those of \cref{eq:track_loss} and \cref{sec:suppl-method}.
$^{\dagger}$$512$ on Fluo-N2DL-HeLa, whose tiles hold up to $300$ nuclei.}
\label{tab:lossweights}
\end{table}

\subsection{The microscopy set}
\label{sec:suppl-micro}

\textbf{Setup.}
Fluo-N2DL-HeLa is the Cell Tracking Challenge's widefield HeLa set, $1100{\times}700$ pixels and $92$ frames per sequence, with boxes from its silver-truth masks and identities that split at mitosis\cite{neumann2010mitocheck,ulman2017ctc}.
The source is its synthetic Fluo-N2DH-SIM+\cite{svoboda2017mitogen}, split 80/20 (train/val) in time.
During adaptation, the source model trains on the two unlabeled test videos of Fluo-N2DL-HeLa. 
We evaluate on the two ``training'' videos of Fluo-N2DL-HeLa (which we do not use for training), since they have labels.

Each frame is cut into $3{\times}2$ tiles because a whole frame squashed to $896$ pixels puts a nucleus at a third of the source's scale.
With $12$ tile-clips and $23$-frame windows an epoch has $48$ windows and a run $1{,}440$ steps, near CFC22's budget.
On whole frames the budget is $60$ steps and no experiment moved from the source.
Evaluation runs on the $12$ labeled tile-clips with the CFC22 tracker.
The Def-DETR source is the DDT stage-1 model on the same split, after per-frame NMS at IoU $0.25$.

\section{Q1: self-training's detection gain and its flood}
\label{sec:suppl-q1}

\begin{figure*}[t]
    \centering
    \includegraphics[width=\textwidth]{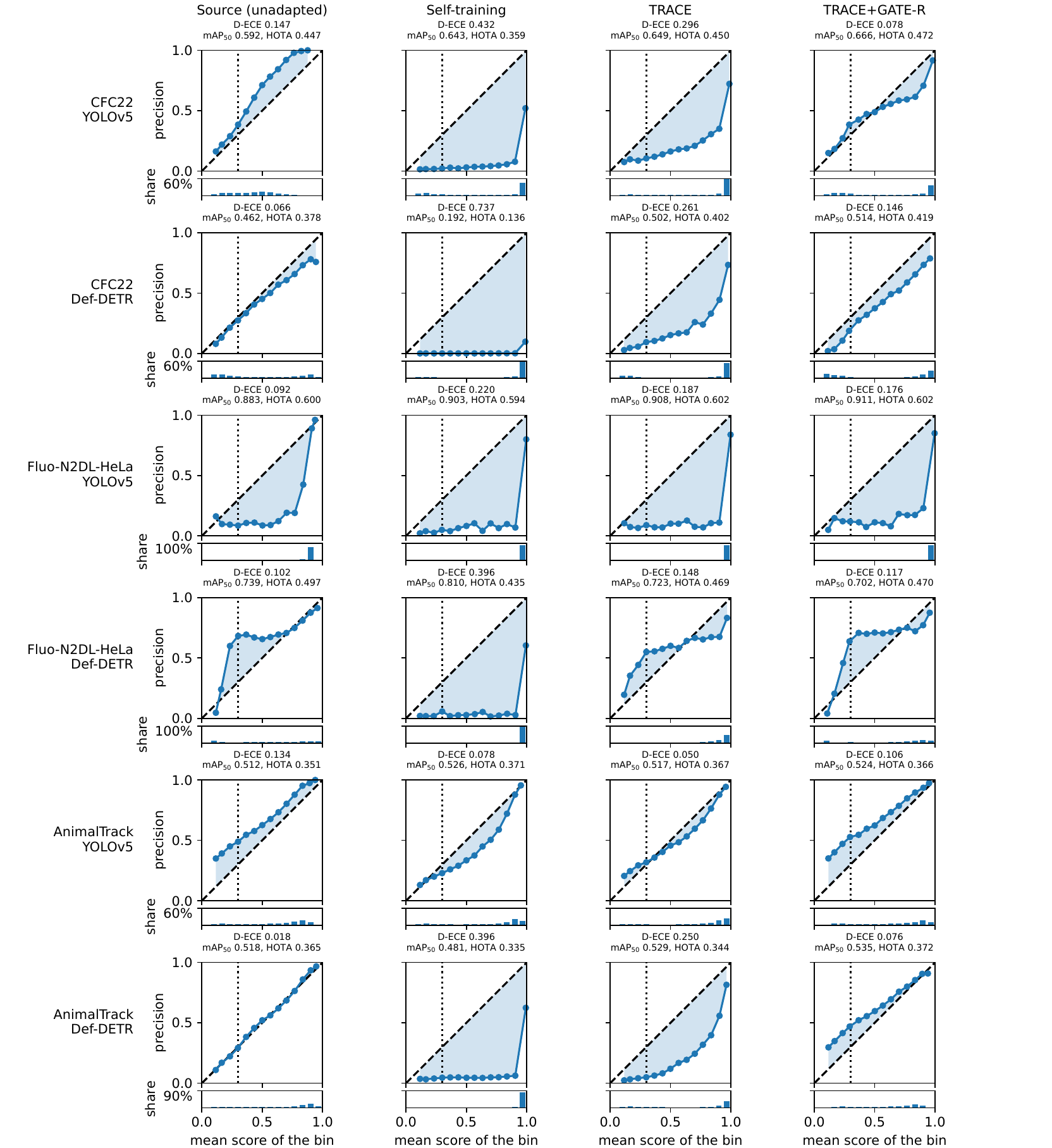}
    \caption{\textbf{Adaptation bends the calibration curve away from the diagonal on five of the six sets, and the label-free remap brings it back on every set but AnimalTrack with YOLOv5, where the source under-detects.}
    Rows are the six sets of \cref{tab:results}; columns are the source, self-training, \NAME{} (\NAME{}-U on Fluo-N2DL-HeLa) and \NAME{} after \TTNAME{}.
    Panels are drawn as in \cref{fig:reliability}; the dotted line is the tracker's high gate $\tau_h=0.3$.
    The three Deformable DETR rows are read under per-frame NMS at IoU $0.25$ on the detector's output, as in \cref{tab:results}.}
    \label{fig:reliability_all}
\end{figure*}

\begin{figure*}[t]
    \centering
    \includegraphics[width=\textwidth]{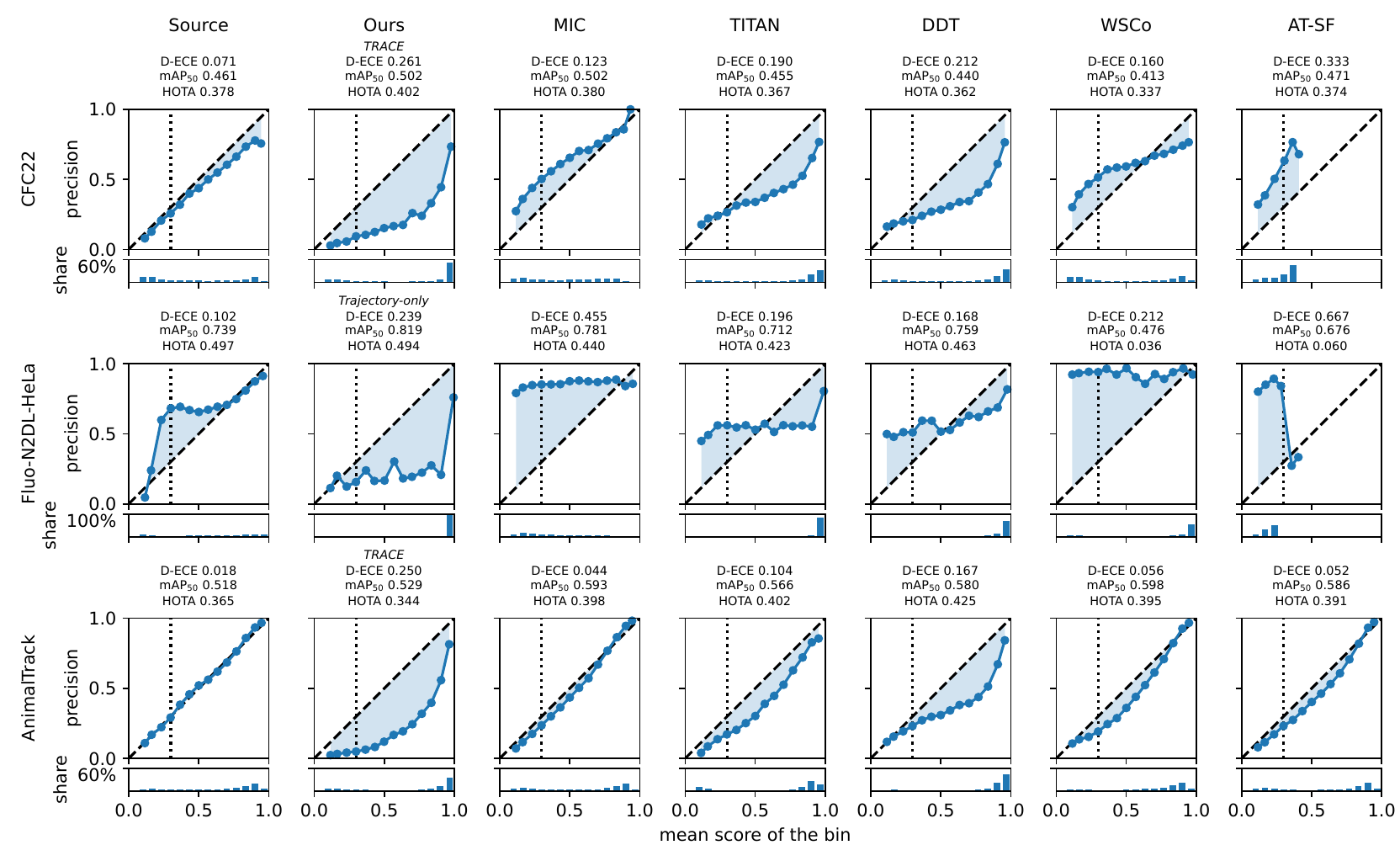}
    \caption{\textbf{Adaptation leaves every method less calibrated than its source, ours included.}
    Each panel is one method adapted from the shared Deformable DETR source and read before \TTNAME{}. All methods use the density configuration of \cref{tab:samebb}.
    Ours is \NAME{} on CFC22 and AnimalTrack and trajectory-only on Fluo-N2DL-HeLa.
    AT-SF is the source-free run of Adaptive Teacher.
    The first column is the unadapted source, the calibration the remap aims at.
    Panels are drawn as in \cref{fig:reliability_all}.}
    \label{fig:reliability_ports}
\end{figure*}

\begin{figure*}[t]
    \centering
    \includegraphics[width=\textwidth]{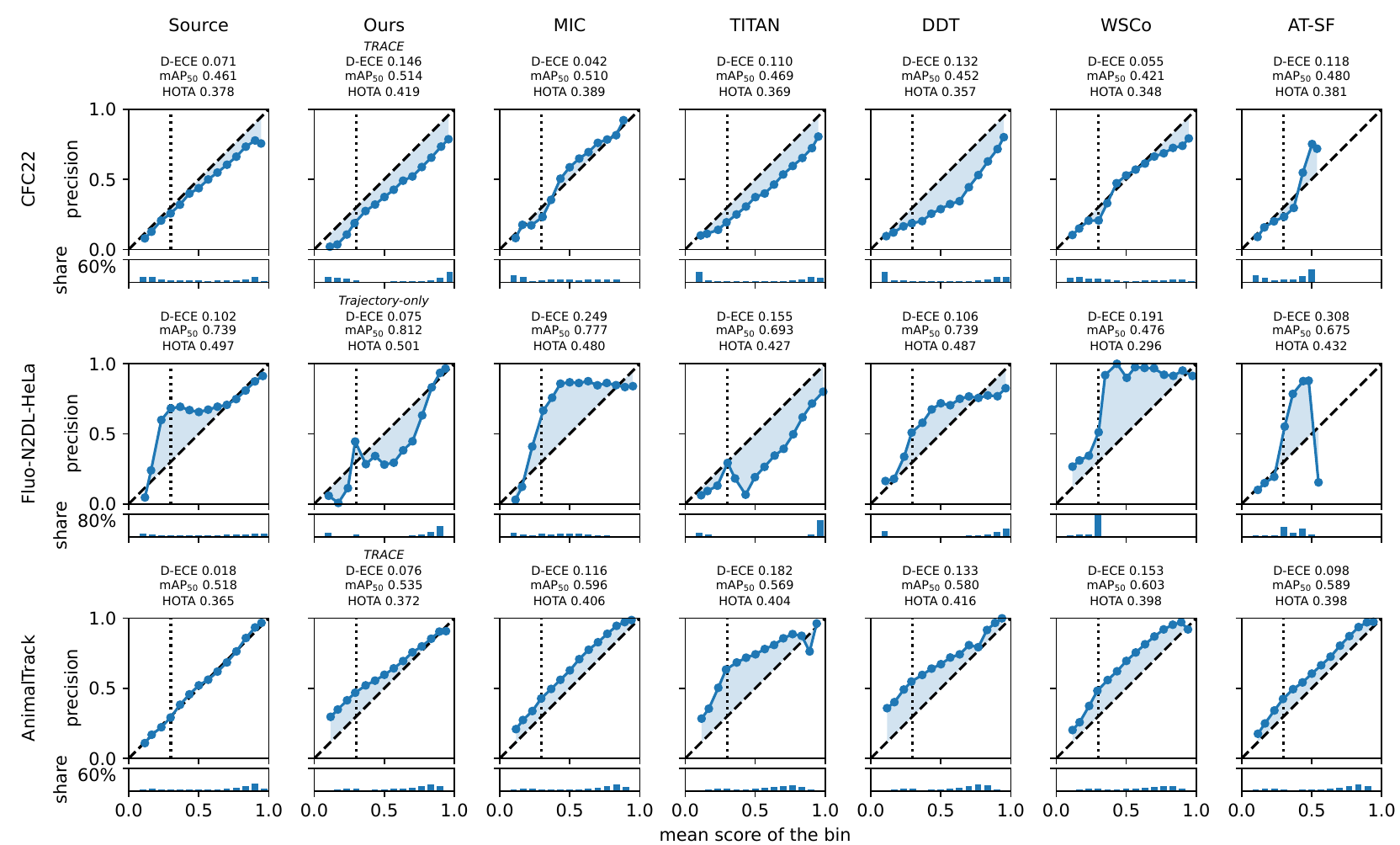}
    \caption{\textbf{After \TTNAME{}, ours is the best-calibrated-to-source method on Fluo-N2DL-HeLa and AnimalTrack and the least calibrated on CFC22.}
    These are the methods of \cref{fig:reliability_ports} evaluated after \TTNAME{}.
    The source column repeats the unadapted source of \cref{fig:reliability_ports}, since it is the calibration the remap aims at.
    The remap lowers every method's D-ECE on CFC22 and Fluo-N2DL-HeLa and raises it on AnimalTrack for every method but DDT and ours.}
    \label{fig:reliability_ports_gater}
\end{figure*}

\begin{figure*}[t]
    \centering
    \includegraphics[width=\textwidth]{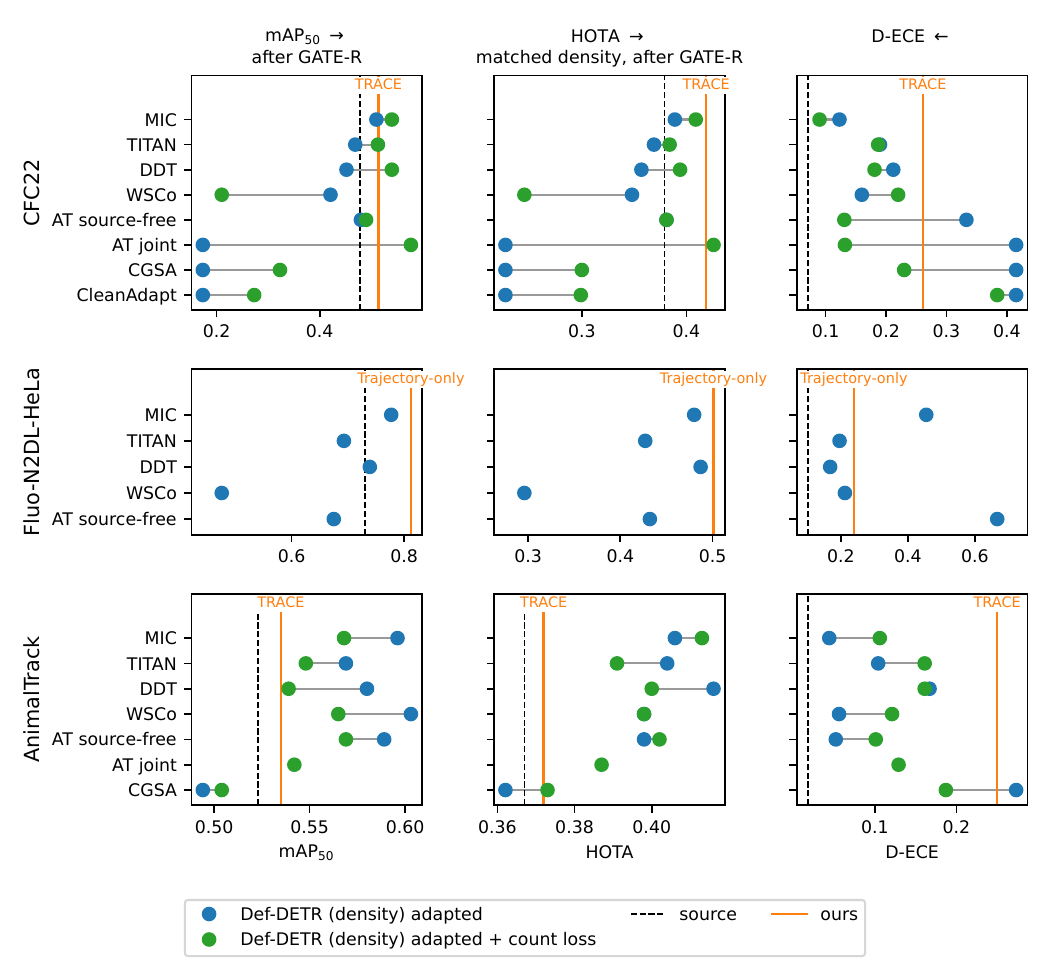}
    \caption{\textbf{Our method leads every method on CFC22 and Fluo-N2DL-HeLa in detection and tracking and trails every method on AnimalTrack. 
    The count loss lifts every method but WSCo on CFC22, but it costs every method on AnimalTrack detection and all but DDT calibration.}
    Each row is one method adapted from the shared Deformable DETR source using the density configuration from \cref{tab:samebb}.
    The density configuration is \NAME{}'s learning rate and the label-free density threshold of \cref{sec:calibration}.
    Dashed is the source and solid orange is ours.}
    \label{fig:ports-stages}
\end{figure*}

\subsection{Pseudo-label selection forensics}
\label{sec:suppl-forensics}

\textbf{The band between the gates is mostly false alarms} (\cref{tab:suppl-band}).
The band is the set of source boxes that score between $\tau_\ell$ and $\tau_h$.
This is true on all three datasets and for both detectors.

\textbf{Persistence trades pseudo-label recall for precision.}
We compare self-training's pseudo-labels (the source's boxes above $\tau_\ell$) with \NAME{}'s (the boxes on the selected trajectories) on CFC22 and AnimalTrack.
Persistence raises the precision of the pseudo-labels on both datasets and for both detectors, and lowers their recall a little (\cref{tab:suppl-labels}).
The selected labels still miss true boxes on both datasets, and \NAME{}'s filter cannot add a missed box.
On AnimalTrack, they miss more annotated boxes for every false box they keep than on CFC22.
The selected trajectories are split no more often on AnimalTrack.

\begin{table*}[t]
\centering\small
\setlength{\tabcolsep}{6pt}
\begin{tabular}{@{}llccccccccc@{}}
\toprule
 & & \multicolumn{3}{c}{$\ge\tau_h$} & \multicolumn{3}{c}{$[\tau_\ell,\tau_h)$} & \multicolumn{3}{c}{$\ge\tau_\ell$} \\
\cmidrule(lr){3-5}\cmidrule(lr){6-8}\cmidrule(lr){9-11}
Dataset & Source detector & boxes/fr. & P & R & boxes/fr. & P & R & boxes/fr. & P & R \\
\midrule
CFC22 & YOLOv5 & 2.77 & 0.699 & 0.581 & 1.19 & 0.250 & 0.089 & 3.96 & 0.564 & 0.670 \\
 & Def-DETR & 3.01 & 0.606 & 0.546 & 1.89 & 0.141 & 0.080 & 4.89 & 0.427 & 0.626 \\
AnimalTrack & YOLOv5 & 10.38 & 0.809 & 0.454 & 2.30 & 0.411 & 0.051 & 12.68 & 0.736 & 0.506 \\
 & Def-DETR & 12.75 & 0.762 & 0.526 & 3.14 & 0.180 & 0.031 & 15.88 & 0.647 & 0.556 \\
Fluo-N2DL-HeLa & YOLOv5 & 36.30 & 0.791 & 0.931 & 0.82 & 0.109 & 0.003 & 37.13 & 0.776 & 0.934 \\
 & Def-DETR & 31.59 & 0.766 & 0.784 & 10.84 & 0.240 & 0.084 & 42.43 & 0.631 & 0.868 \\
\bottomrule
\end{tabular}
\caption{\textbf{The band between the gates is mostly clutter.}
Rows are the source models before adaptation.
On Def-DETR, the pseudo-labels scoring within $\tau_\ell \leq$ score $< \tau_h$  are a larger fraction of pseudo-labels than on the YOLOv5 model.
Both detectors run output NMS at IoU $0.25$.
P is precision and R is recall against the annotated boxes.
The band's R is the recall it adds.}
\label{tab:suppl-band}
\end{table*}

\section{Q2: persistence, the count and the test-time step}
\label{sec:suppl-q2}

\subsection{Ablations of \NAME{}}
\label{sec:suppl-experiments}
Every ablation is read at the fixed final epoch and the fixed gate.
Unless a table says otherwise, it is on YOLOv5 with frozen labels.

\textbf{Label refresh and count anchors.}
\label{sec:suppl-refresh}
\label{sec:suppl-anchors}
We compare frozen labels with labels re-selected every epoch from a mean-teacher copy of the detector (decay $0.996$).
\textbf{Re-selection causes more failures than frozen labels do} (\cref{tab:suppl-refresh,tab:suppl-anchors}).
With frozen labels no experiment diverges on any dataset.
Re-selection results in no mAP$_{50}$ gain above frozen labels, and it results in training diverging or too many false-positive labels to learn from.
With no count at all, re-selection keeps mAP$_{50}$ and loses HOTA as precision falls.

We also compare the annotated count with four counts that use no target label.
These are the frozen source detector's trajectories (\NAME{}-U), a constant, the student's own epoch-1 count, and none (trajectory-only).
For YOLOv5, all four count anchors result in similar mAP$_{50}$ performance (\cref{tab:suppl-anchors}).
For Def-DETR, the count matters more.
The annotated count gives the highest mAP$_{50}$ on CFC22 and AnimalTrack, and the source detector's count trails trajectory-only on CFC22 and Fluo-N2DL-HeLa (\cref{tab:results}).

\underline{CFC22.}
With the annotated count, re-selection and frozen labels on both detectors perform comparably.
With the source detector's count or the student's own epoch-1 count, re-selection causes training to diverge, so \NAME{}-U requires frozen labels.
The constant survives re-selection with a lower mAP$_{50}$ and a higher HOTA than it has under frozen labels.

\underline{AnimalTrack.}
When pseudolabels are re-selected every epoch, all experiments apart from Def-DETR+trajectory only on AnimalTrack show minimal change. 
On Def-DETR+trajectory only, pseudo-labels confidences grow, making too many false positives pass through the tracker thresholds. HOTA declines as a result.

\underline{Fluo-N2DL-HeLa.}
Every count is label-free, since the videos it adapts on have no annotation.
On YOLOv5, no experiment diverges, and re-selection changes little under every count anchor.
The constant costs about a point of mAP$_{50}$ under both label policies.
On Def-DETR, \NAME{}-U is unchanged by re-selection, while trajectory-only floods the gate and loses more than half of its HOTA.
The source's count therefore holds the labels in place here, where it failed to on CFC22.

\begin{table}[t]
\centering\small
\setlength{\tabcolsep}{4pt}
\begin{tabular}{@{}lcc@{}}
\toprule
Annotated count (\NAME{}) & Frozen & Re-selected \\
\midrule
CFC22, YOLOv5 & 0.6489 / 0.4498 & 0.6544 / 0.4405 \\
CFC22, Def-DETR & 0.5017 / 0.4019 & 0.4878 / 0.3941 \\
AnimalTrack, YOLOv5 & 0.5173 / 0.3669 & 0.5171 / 0.3689 \\
AnimalTrack, Def-DETR & 0.5294 / 0.3444 & 0.5443 / 0.3436 \\
\bottomrule
\end{tabular}
\caption{\textbf{There is little difference between using frozen labels and using re-selected labels when using annotated counts.}
mAP$_{50}$ / HOTA at the fixed final epoch and the fixed gate; 
Fluo-N2DL-HeLa is not in this table because it has no annotated count.
}
\label{tab:suppl-refresh}
\end{table}

\begin{table}[t]
\centering\small
\setlength{\tabcolsep}{3pt}
\begin{tabular}{@{}lcc@{}}
\toprule
Count anchor & Frozen & Re-selected \\
\midrule
\multicolumn{3}{@{}l}{\emph{CFC22, YOLOv5 (source $0.5919$ / $0.4474$)}} \\
source detector (\NAME{}-U) & 0.6475 / 0.4471 & diverged (ep.~21) \\
constant $4$ & 0.6499 / 0.4478 & 0.6347 / 0.4582 \\
own epoch-1 count & 0.6481 / 0.4462 & diverged (ep.~19) \\
none (trajectory-only) & 0.6438 / 0.4469 & 0.6531 / 0.3937 \\
\midrule
\multicolumn{3}{@{}l}{\emph{Fluo-N2DL-HeLa, YOLOv5 (source $0.8827$ / $0.5999$)}} \\
source detector (\NAME{}-U) & 0.9079 / 0.6023 & 0.9079 / 0.6015 \\
constant $30$ & 0.8963 / 0.6013 & 0.8966 / 0.6012 \\
own epoch-1 count & 0.9080 / 0.6025 & 0.9081 / 0.6016 \\
none (trajectory-only) & 0.9069 / 0.6022 & 0.9069 / 0.6014 \\
\midrule
\multicolumn{3}{@{}l}{\emph{Fluo-N2DL-HeLa, Def-DETR (source $0.7390$ / $0.4970$)}} \\
source detector (\NAME{}-U) & 0.7234 / 0.4692 & 0.7281 / 0.4744 \\
none (trajectory-only) & 0.8191 / 0.4936 & 0.8242 / 0.2203 \\
\midrule
\multicolumn{3}{@{}l}{\emph{AnimalTrack, YOLOv5 (source $0.5123$ / $0.3510$)}} \\
source detector (\NAME{}-U) & 0.5149 / 0.3660 & 0.5151 / 0.3653 \\
constant $18$ & 0.5173 / 0.3668 & 0.5171 / 0.3683 \\
own epoch-1 count & 0.5173 / 0.3667 & 0.5171 / 0.3682 \\
none (trajectory-only) & 0.5176 / 0.3675 & 0.5173 / 0.3673 \\
\midrule
\multicolumn{3}{@{}l}{\emph{AnimalTrack, Def-DETR (source $0.5177$ / $0.3646$)}} \\
source detector (\NAME{}-U) & 0.4939 / 0.3151 & 0.4894 / 0.3124 \\
none (trajectory-only) & 0.4921 / 0.3639 & 0.4700 / 0.2505 \\
\bottomrule
\end{tabular}
\caption{\textbf{Counts that use no target label perform alike under frozen labels, and only re-selection makes training diverge or flood.}
mAP$_{50}$ / HOTA at the fixed final epoch and the fixed gate.}
\label{tab:suppl-anchors}
\end{table}

\textbf{Noisy and approximate counts.}
\label{sec:suppl-countnoise}
We perturb the per-window annotated count with symmetric noise, and we scale it up, down, and to zero, on CFC22 and AnimalTrack (\cref{tab:suppl-countnoise}).
Symmetric noise and over-counts are nearly free, which we attribute to the Huber loss capping the per-frame gradient.
Under-counts are not free, because the cap then removes more trajectories from the pseudo-labels.
On CFC22 the cost grows with the size of the under-count, and a zero count falls below the source.
On AnimalTrack, pseudo-label selection already under-counts the dense scenes. Further under-counts hurt detection.
This robustness is why the frozen source detector's own trajectory count can stand in for the annotated one in the case when the pseudo-labels are not being updated every epoch.

\begin{table}[t]
\centering\small
\setlength{\tabcolsep}{4pt}
\begin{tabular}{@{}lcccc@{}}
\toprule
 & \multicolumn{2}{c}{CFC22} & \multicolumn{2}{c}{AnimalTrack} \\
\cmidrule(lr){2-3}\cmidrule(lr){4-5}
Count per window & mAP$_{50}$ & HOTA & mAP$_{50}$ & HOTA \\
\midrule
Source & 0.5919 & 0.4474 & 0.5123 & 0.3510 \\
annotated (\NAME{}) & 0.6490 & 0.4498 & 0.5173 & 0.3669 \\
$\pm10\%$ & 0.6489 & 0.4498 & 0.5173 & 0.3668 \\
$\pm20\%$ & 0.6474 & 0.4513 & 0.5173 & 0.3669 \\
$\pm30\%$ & 0.6451 & 0.4504 & 0.5174 & 0.3667 \\
$\times 2$ & 0.6486 & 0.4468 & 0.5173 & 0.3668 \\
$\times 10$ & 0.6482 & 0.4461 & 0.5173 & 0.3668 \\
$\times 0.5$ & 0.6312 & 0.4482 & 0.5176 & 0.3678 \\
$\times 0.1$ & 0.6015 & 0.4502 & 0.5177 & 0.3644 \\
$0$ & 0.5782 & 0.4437 & 0.4808 & 0.2951 \\
\bottomrule
\end{tabular}
\caption{\textbf{Symmetric noise and over-counts are nearly free; under-counts are not.}
YOLOv5, epoch 30, fixed gate; the pseudo-labels are identical across rows, so only the count target and the cap change.}
\label{tab:suppl-countnoise}
\end{table}

\textbf{Count-only, without tracking.}
\label{sec:suppl-countonly}
A $2{\times}2$ grid crosses trajectory membership with the count loss, so that the count can be read with no tracker in the loop (\cref{tab:suppl-countonly}).
\textbf{The count alone does not adapt the detector.}
Count-only training resulted in detection and tracking performance below the source on all three datasets.
Note that on Fluo-N2DL-HeLa the count target is the source detector's own trajectory count.

\begin{table}[t]
\centering\small
\setlength{\tabcolsep}{4pt}
\begin{tabular}{@{}lcccc@{}}
\toprule
Experiment & mAP$_{50}$ & Precision & Recall & HOTA \\
\midrule
\multicolumn{5}{@{}l}{\emph{CFC22, YOLOv5}} \\
Source & 0.5919 & 0.7445 & 0.6074 & 0.4474 \\
Count-only, per frame & 0.5684 & 0.8520 & 0.4758 & 0.4001 \\
Count-only, per window & 0.5744 & 0.8367 & 0.5116 & 0.4173 \\
Trajectory-only & 0.6438 & 0.6880 & 0.6609 & 0.4469 \\
\NAME{} & 0.6491 & 0.6952 & 0.6608 & 0.4498 \\
\midrule
\multicolumn{5}{@{}l}{\emph{AnimalTrack, YOLOv5}} \\
Source & 0.5123 & 0.7910 & 0.4417 & 0.3510 \\
Count-only, per frame & 0.4915 & 0.8203 & 0.3762 & 0.3200 \\
Count-only, per window & 0.5008 & 0.8128 & 0.4019 & 0.3286 \\
Trajectory-only & 0.5176 & 0.7446 & 0.4858 & 0.3675 \\
\NAME{} & 0.5173 & 0.7456 & 0.4852 & 0.3668 \\
\midrule
\multicolumn{5}{@{}l}{\emph{Fluo-N2DL-HeLa, YOLOv5}} \\
Source & 0.8827 & 0.8220 & 0.8769 & 0.5999 \\
Count-only, per window & 0.7507 & 0.6765 & 0.2135 & 0.2796 \\
Trajectory-only & 0.9069 & 0.8225 & 0.8802 & 0.6022 \\
\NAME{}-U & 0.9079 & 0.8224 & 0.8807 & 0.6023 \\
\bottomrule
\end{tabular}
\caption{\textbf{The count alone does not adapt the detector.}
YOLOv5, epoch 30, fixed gate; count-only trains on the detector's own boxes above the low gate with no tracker.
Fluo-N2DL-HeLa has no annotated count on the videos it adapts on, so its count is the frozen source detector's trajectory count per window and it has no per-frame row.}
\label{tab:suppl-countonly}
\end{table}

\textbf{Tracker choice and hyperparameters.}
\label{sec:suppl-tracker}
ByteTrack itself was chosen over a constant-velocity Kalman tracker (SORT \cite{bewley2016sort}) and a switching linear dynamical system tracker \cite{murphy1998switching}.
It gave the highest HOTA of the three when run on detections from the source-trained detectors of CFC22, AnimalTrack, and Fluo-N2DL-HeLA (\cref{tab:suppl-tracker-choice}).
The three trackers read the same detections at the same gates, IoU threshold, maximum age and minimum hits, so only the association differed.

To understand the effect of tracker hyperparameters during training, we ablate the selection tracker's minimum hits, maximum age and minimum track length parameters 
one at a time (\cref{tab:suppl-tracker}).
None of these three hyperparameters had a significant effect.
The adapted detector's mAP$_{50}$ and HOTA stay within one point of the defaults on all datasets.

\begin{table*}[t]
\centering\small
\setlength{\tabcolsep}{6pt}
\begin{tabular}{@{}lcccccc@{}}
\toprule
\shortstack[l]{Dataset\\HOTA ($\uparrow$)} & \multicolumn{2}{c}{CFC22} & \multicolumn{2}{c}{AnimalTrack} & \multicolumn{2}{c}{Fluo-N2DL-HeLa} \\
\cmidrule(lr){2-3}\cmidrule(lr){4-5}\cmidrule(lr){6-7}
Tracker & YOLOv5 & Def-DETR & YOLOv5 & Def-DETR & YOLOv5 & Def-DETR \\
\midrule
ByteTrack\cite{zhang2022bytetrack} & \textbf{0.4474} & \textbf{0.3785} & \textbf{0.3510} & \textbf{0.3646} & \textbf{0.5999} & \textbf{0.4970} \\
Kalman\cite{bewley2016sort} & 0.3761 & 0.2542 & 0.2922 & 0.2536 & 0.2781 & 0.1994 \\
SLDS\cite{murphy1998switching} & 0.3830 & 0.2556 & 0.2786 & 0.2201 & 0.3009 & 0.1857 \\
\bottomrule
\end{tabular}
\caption{\textbf{ByteTrack gives the highest HOTA on every source detector.}
HOTA of the source detectors of \cref{tab:results} at the fixed gate, with the same detections and tracker settings for all three.
SLDS is the switching linear dynamical tracker.}
\label{tab:suppl-tracker-choice}
\end{table*}

\begin{table*}[t]
\centering\small
\setlength{\tabcolsep}{6pt}
\begin{tabular}{@{}lcccccc@{}}
\toprule
 & \multicolumn{2}{c}{CFC22} & \multicolumn{2}{c}{AnimalTrack} & \multicolumn{2}{c}{Fluo-N2DL-HeLa} \\
\cmidrule(lr){2-3}\cmidrule(lr){4-5}\cmidrule(lr){6-7}
Selection tracker & mAP$_{50}$ & HOTA & mAP$_{50}$ & HOTA & mAP$_{50}$ & HOTA \\
\midrule
Control (2 / 30 / 12) & 0.6395 & 0.4390 & 0.5107 & 0.3652 & 0.9079 & 0.6023 \\
min hits 1 & 0.6375 & 0.4393 & 0.5104 & 0.3643 & 0.9041 & 0.6038 \\
min hits 4 & 0.6414 & 0.4468 & 0.5110 & 0.3661 & 0.9081 & 0.6022 \\
max age 5 & -- & -- & -- & -- & 0.9079 & 0.6023 \\
max age 10 & 0.6388 & 0.4429 & 0.5108 & 0.3650 & 0.9079 & 0.6023 \\
max age 60 & 0.6396 & 0.4396 & 0.5108 & 0.3655 & -- & -- \\
$L_{\min}$ 1 & 0.6427 & 0.4451 & 0.5108 & 0.3647 & 0.8979 & 0.6021 \\
$L_{\min}$ 18 & -- & -- & -- & -- & 0.9082 & 0.6020 \\
$L_{\min}$ 24 & 0.6396 & 0.4425 & 0.5109 & 0.3657 & -- & -- \\
\bottomrule
\end{tabular}
\caption{\textbf{The pseudo-label selection tracker's hyperparameters do not appear to matter.}
YOLOv5, fixed gate, one knob at a time; the control is min hits $2$, max age $30$ and $L_{\min}=12$.
Fluo-N2DL-HeLa trains \NAME{}-U on $23$-frame windows, so its maximum age and $L_{\min}$ are varied below the window length.
Cells marked -- were not run.}
\label{tab:suppl-tracker}
\end{table*}

\subsection{Calibrators}
\label{sec:suppl-calibrators}

\textbf{Five calibrators are compared with the remap.}
Three comparison calibrators use target labels.
They are temperature scaling\cite{guo2017calibration} (TS), Platt scaling\cite{platt1999probabilistic} and isotonic regression\cite{zadrozny2002transforming}.
Each is fit on one random half of the target detections and applied to the other, and vice versa, so no detection is calibrated by a map fit on its own label.
For our work, these represent a ceiling, since source-free adaptation has no label from either domain.

Two comparison calibrators are label-free.
TS$_\rho$ fits a single temperature so that the adapted detector matches the source's density above the threshold.
The quantile map (q-map) maps the adapted scores quantile by quantile onto the source's score distribution.

\textbf{The remap lowers D-ECE on five of the six detectors} (\cref{tab:calibrators}).
Each column is one adapted detector of \cref{tab:results}.
The exception is AnimalTrack with YOLOv5, likely because its source detector under-detects.
The \TTNAME{} remap beats temperature scaling fitted on target labels on 3/6 detectors.
The \TTNAME{} remap beats quantile map on 3/6 detectors.
TS$_\rho$ has no solution on 5/6 detectors, because temperature scaling cannot move a score across $0.5$, and the scores are then left raw.

\begin{table}[t]
\centering
\scriptsize
\setlength{\tabcolsep}{2.5pt}
\begin{tabular}{@{}lcccccc@{}}
\toprule
\shortstack[l]{Dataset\\D-ECE ($\downarrow$)} & \multicolumn{2}{c}{CFC22} & \multicolumn{2}{c}{AnimalTrack} & \multicolumn{2}{c}{Fluo-N2DL-HeLa} \\
\cmidrule(lr){2-3}\cmidrule(lr){4-5}\cmidrule(lr){6-7}
Calibrator & YOLOv5 & Def-DETR & YOLOv5 & Def-DETR & YOLOv5 & Def-DETR \\
\midrule
raw & 0.296 & 0.261 & 0.050 & 0.250 & 0.187 & 0.148 \\
\addlinespace[2pt]
\multicolumn{7}{@{}l}{\emph{fit on target labels (ceilings)}} \\
TS\cite{guo2017calibration} & 0.198 & 0.270 & 0.042 & 0.215 & 0.112 & 0.112 \\
Platt\cite{platt1999probabilistic} & 0.055 & 0.039 & 0.044 & 0.035 & 0.044 & 0.095 \\
isotonic\cite{zadrozny2002transforming} & 0.006 & 0.004 & 0.001 & 0.002 & 0.002 & 0.006 \\
\addlinespace[2pt]
\multicolumn{7}{@{}l}{\emph{label-free}} \\
TS$_\rho$ & 0.296$^\dagger$ & 0.261$^\dagger$ & 0.050$^\dagger$ & 0.250$^\dagger$ & 0.194 & 0.148$^\dagger$ \\
q-map & 0.171 & 0.084 & 0.138 & 0.077 & 0.092 & 0.103 \\
\textbf{remap} & 0.111 & 0.162 & 0.075 & 0.062 & 0.184 & 0.133 \\
\bottomrule
\end{tabular}
\caption{\textbf{The label-free remap lowers D-ECE on five of the six detectors and beats temperature scaling fitted on target labels on three.}
D-ECE of \NAME{} on CFC22 and AnimalTrack and of \NAME{}-U on Fluo-N2DL-HeLa, the experiments of \cref{tab:results}.
TS, Platt and isotonic are fit on target labels and are ceilings.
$^\dagger$TS$_\rho$ has no solution and the scores stay raw.}
\label{tab:calibrators}
\end{table}

\subsection{The test-time step}
\label{sec:suppl-allresults-testtime}

\begin{table}[t]
\centering\footnotesize
\setlength{\tabcolsep}{2.5pt}
\begin{tabular}{@{}lccccc@{}}
\toprule
Variant (kenai-val, source) & mAP$_{50}$ & HOTA & P & R & tracks \\
\midrule
\multicolumn{6}{@{}l}{\emph{YOLOv5} (window mean, $\tau_h=0.3$, forward and backward)} \\
raw & 0.6802 & 0.5485 & 0.884 & 0.720 & 272 \\
$k{=}5$, gate $0.01$, min.\ length 2 (chosen) & \textbf{0.6878} & 0.5517 & 0.872 & 0.733 & 275 \\
$k{=}5$, gate $0.01$, min.\ length 4 & 0.6877 & 0.5518 & 0.873 & 0.734 & 277 \\
$k{=}5$, gate $0.05$ & 0.6855 & 0.5496 & 0.879 & 0.725 & 274 \\
whole tubelet, gate $0.01$ & 0.6812 & 0.5513 & 0.876 & 0.729 & 274 \\
whole tubelet, gate $0.05$ & 0.6816 & 0.5489 & 0.882 & 0.722 & 277 \\
\midrule
\multicolumn{6}{@{}l}{\emph{Deformable DETR} ($800$ px; min.\ length 2)} \\
raw (no NMS) & 0.4208 & 0.2833 & -- & -- & -- \\
$k{=}5$, gate $0.1$, NMS $0.25$ (chosen) & \textbf{0.4313} & \textbf{0.3020} & 0.437 & 0.583 & 1{,}180 \\
$k{=}5$, gate $0.05$, NMS $0.25$ & 0.4363 & 0.2701 & 0.357 & 0.590 & 1{,}054 \\
whole, gate $0.1$, NMS $0.25$ & 0.4090 & 0.3092 & 0.455 & 0.582 & 1{,}077 \\
whole, gate $0.05$, NMS $0.25$ & 0.3881 & 0.2327 & 0.284 & 0.562 & 996 \\
\bottomrule
\end{tabular}
\caption{\textbf{The re-scoring recipe was chosen in-domain with no target number.} 
In the $k{=}5$ rows, each detection takes the mean confidence of its tubelet within $\pm5$ frames.
In the whole-tubelet rows, it takes the mean over the full tubelet.
The gate is the lowest confidence at which a detection is linked into a tubelet.
The minimum length is the fewest detections a tubelet needs to be re-scored.
}
\label{tab:suppl-tt-recipes}
\end{table}

\textbf{Re-scoring alone can lower fixed-gate HOTA, and the remap after it recovers it.}
Re-scoring raises the scores of persistent boxes, false ones included.
On CFC22 with YOLOv5 it pushes more boxes of \NAME{}, \NAME{}-U and self-training over $\tau_h$, and their fixed-gate HOTA falls.
The remap returns the density to the source's and lifts HOTA above its raw value, which is the matched column of \cref{tab:results}.

\section{Baseline comparisons}
\label{sec:suppl-q3}

\subsection{Every method on the shared Deformable DETR source}
\label{sec:suppl-allresults-ports}

\textbf{\Cref{tab:samebb} is the table behind \cref{fig:ports}.}
Each method runs on one Deformable DETR source per dataset, in two configurations.
The native configuration (native) is the method as published.
The density configuration (density) changes two things, and neither reads a target label.
First, every method adapts at \NAME{}'s learning rate.
Second, MIC, WSCo, Adaptive Teacher and CGSA get a pseudo-label threshold set by density.
These four self-train on pseudo-labels above a fixed confidence threshold with a teacher-student architecture.
We replace that fixed threshold with the confidence at which the shared source emits $\rho_{\mathrm{val}}$ boxes per frame on the unlabeled target, 
where $\rho_{\mathrm{val}}$ is the source-validation density of \cref{sec:setting}.
DDT and TITAN keep their published thresholds, so their density rows differ from their native rows by the learning rate alone.
\textbf{The native rows measure each method as published, and the density rows make the methods comparable.
When adapting Def-DETR, all methods share the same hyperparameters, optimizer, and scheduler as \NAME{}.}
MIC is a joint method that we run in two stages so that the adaptation is source-free.
Each method is evaluated with the head (student or teacher) that its authors evaluate.
\Cref{fig:ports-stages} draws the density rows without and with the count loss.
\Cref{fig:reliability_ports,fig:reliability_ports_gater} draw each method's calibration diagram before and after the test-time step.

\begin{table*}[p]
\centering
\footnotesize
\setlength{\tabcolsep}{3pt}
\begin{tabular}{@{}llccccccc@{}}
\toprule
 & & \multicolumn{2}{c}{mAP$_{50}$} & \multicolumn{2}{c}{D-ECE} & gap & \multicolumn{2}{c}{HOTA} \\
\cmidrule(lr){3-4}\cmidrule(lr){5-6}\cmidrule(lr){8-9}
Dataset & Method (threshold) & raw & $+$\TTNAME{} & raw & $+$\TTNAME{} & @$\tau_h$ & @$\tau_h$ & matched $+$\TTNAME{} \\
\midrule
CFC22 & Source & 0.461 & 0.478 & 0.071 & 0.055 & +0.09 & 0.378 & 0.379                     \\
 & \NAME{} & \textbf{0.502} & \textbf{0.514} & 0.261 & 0.146 & +0.30 & \textbf{0.402} & \textbf{0.419}                 \\
 & \NAME{}, label refresh & 0.488 & 0.503 & 0.265 & 0.135 & +0.30 & 0.394 & 0.409                     \\
 & MIC (native) & 0.498 & 0.502 & 0.250 & 0.079 & $-$0.20 & 0.395 & 0.392                     \\
 & MIC (density) & \textbf{0.502} & 0.510 & 0.123 & 0.042 & $-$0.09 & 0.380 & 0.389                     \\
 & TITAN (native) & 0.440 & 0.462 & 0.233 & 0.070 & +0.27 & 0.393 & 0.390                     \\
 & TITAN (density) & 0.455 & 0.469 & 0.190 & 0.110 & +0.22 & 0.367 & 0.369                     \\
 & DDT (native) & 0.239 & 0.254 & 0.518 & 0.045 & +0.58 & 0.311 & 0.327                     \\
 & DDT (density) & 0.440 & 0.452 & 0.212 & 0.132 & +0.25 & 0.362 & 0.357                     \\
 & WSCo (density) & 0.413 & 0.421 & 0.160 & 0.055 & +0.06 & 0.337 & 0.348                     \\
 & AT source-free (density) & 0.471 & 0.480 & 0.333 & 0.118 & $-$0.39 & 0.374 & 0.381                     \\
 & CGSA (native) & 0.000 & -- & -- & -- & none & 0.000 & -- \\
 & CGSA (density) & 0.049 & -- & 0.156 & -- & $-$0.11 & 0.007 & -- \\
 & AT joint (density) & 0.143 & -- & 0.495 & -- & $-$0.42 & 0.006 & -- \\
 & CleanAdapt & 0.000 & -- & 0.997 & -- & +1.00 & 0.017 & -- \\
\midrule
AnimalTrack & Source & 0.518 & 0.523 & 0.018 & 0.049 & $-$0.01 & 0.365 & 0.367 \\
 & \NAME{} & 0.529 & 0.535 & 0.250 & 0.076 & +0.28 & 0.344 & 0.372 \\
 & MIC (native) & 0.581 & 0.583 & 0.287 & 0.228 & $-$0.34 & 0.398 & 0.397 \\
 & TITAN (native) & 0.513 & 0.519 & 0.187 & 0.263 & +0.20 & 0.410 & 0.388 \\
 & AT source-free (native) & 0.567 & 0.567 & 0.643 & 0.336 & none & 0.000 & 0.404 \\
 & CGSA (native) & 0.281 & 0.281 & 0.307 & 0.097 & $-$0.12 & 0.119 & 0.240 \\
 & WSCo (native) & 0.128 & 0.131 & 0.207 & 0.027 & +0.14 & 0.100 & 0.242 \\
 & MIC (density) & 0.593 & 0.596 & 0.044 & 0.116 & +0.00 & 0.398 & 0.406 \\
 & TITAN (density) & 0.566 & 0.569 & 0.104 & 0.182 & +0.11 & 0.402 & 0.404 \\
 & DDT (native) & 0.429 & 0.433 & 0.328 & 0.241 & +0.34 & 0.415 & 0.347 \\
 & DDT (density) & 0.580 & 0.580 & 0.167 & 0.133 & +0.18 & \textbf{0.425} & \textbf{0.416} \\
 & AT source-free (density) & 0.586 & 0.589 & 0.052 & 0.098 & +0.03 & 0.391 & 0.398 \\
 & CGSA (density) & 0.170 & 0.139 & 0.827 & 0.227 & +0.84 & 0.114 & 0.065 \\
 & WSCo (density) & \textbf{0.598} & \textbf{0.603} & 0.056 & 0.153 & +0.04 & 0.395 & 0.398 \\
\midrule
Fluo-N2DL-HeLa & Source & 0.739 & 0.731 & 0.102 & 0.139 & $-$0.06 & \textbf{0.497} & 0.500                     \\
 & \NAME{}-U & 0.723 & 0.702 & 0.148 & 0.117 & +0.12 & 0.469 & 0.470                     \\
 & Trajectory-only & \textbf{0.819} & \textbf{0.812} & 0.239 & 0.075 & +0.24 & 0.494 & 0.501                     \\
 & MIC (native) & 0.736 & 0.729 & 0.190 & 0.165 & +0.05 & 0.284 & 0.480                     \\
 & MIC (density) & 0.781 & 0.777 & 0.455 & 0.249 & $-$0.31 & 0.440 & 0.480                 \\
 & TITAN (native) & 0.617 & 0.610 & 0.217 & 0.182 & +0.20 & 0.398 & 0.379                     \\
 & TITAN (density) & 0.712 & 0.693 & 0.196 & 0.155 & +0.19 & 0.423 & 0.427                     \\
 & DDT (native) & 0.733 & 0.727 & 0.206 & 0.175 & +0.17 & 0.449 & \textbf{0.510}                     \\
 & DDT (density) & 0.759 & 0.739 & 0.168 & 0.106 & +0.15 & 0.463 & 0.487                     \\
 & WSCo (native) & 0.205 & -- & -- & -- & -- & 0.030 & --             \\
 & WSCo (density) & 0.476 & 0.476 & 0.212 & 0.191 & $-$0.05 & 0.036 & 0.296                     \\
 & AT source-free (native) & 0.522 & -- & -- & -- & none & 0.000 & --             \\
 & AT source-free (density) & 0.676 & 0.675 & 0.667 & 0.308 & $-$0.33 & 0.060 & 0.432                     \\
 & CGSA (native) & 0.000 & -- & -- & -- & -- & 0.000 & -- \\
 & CGSA (density) & 0.000 & -- & -- & -- & -- & 0.000 & -- \\
 & AT joint (native) & 0.003 & -- & -- & -- & -- & 0.001 & -- \\
 & AT joint (density) & 0.008 & -- & -- & -- & -- & 0.016 & -- \\
\bottomrule
\end{tabular}
\caption{\textbf{On the shared Deformable DETR source \NAME{} leads or ties every mAP$_{50}$ and HOTA column on CFC22, trajectory-only leads detection on Fluo-N2DL-HeLa, and on AnimalTrack the other adaptation methods lead.}
Columns as in \cref{tab:results}, every row under per-frame NMS at IoU $0.25$, and bold is the best of the dataset in each column.
Each method runs at its published threshold (native) and at the label-free density threshold (density).
A cell marked -- has no reading because the run collapsed.}
\label{tab:samebb}
\end{table*}

\begin{figure*}[p]
    \centering
    \includegraphics[width=\textwidth]{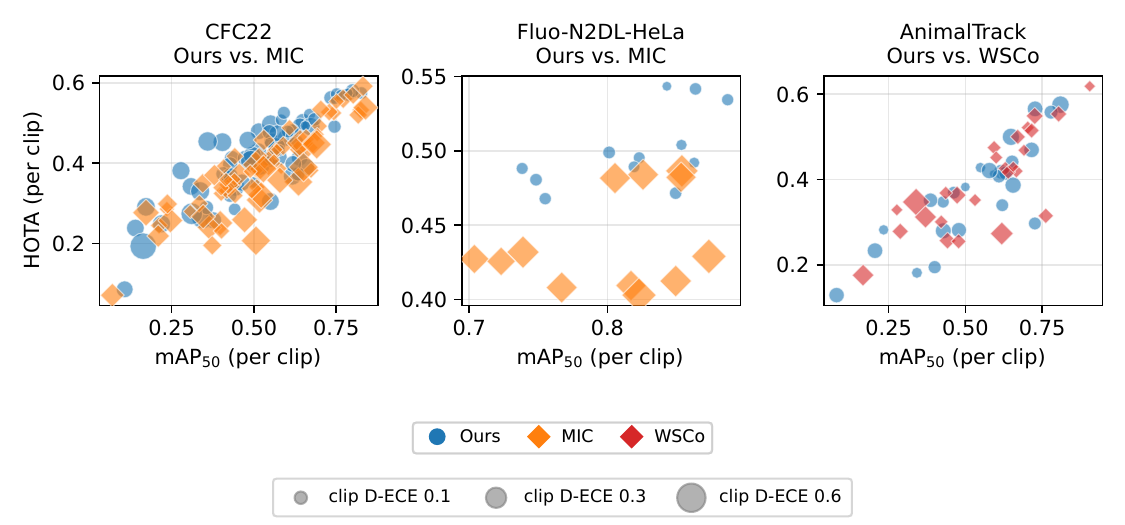}
    \caption{We show clip-by-clip performance across all three datasets of our method vs. the next-best (or best) method. All are on the Def-DETR backbone with a shared configuration.
    One marker exists per clip. We plot per-clip mAP$_{50}$ and HOTA and scale the size of the mark by the clip's D-ECE (smaller is better).
    On Fluo-N2DL-HeLa, ours is better in HOTA and D-ECE on every clip, and better in mAP$_{50}$ in aggregate. 
    On CFC22, ours is better on HOTA and better in aggregate on mAP$_{50}$. 
    On AnimalTrack, WSCo is the best aggregate performer in mAP$_{50}$, but on HOTA and mAP$_{50}$, scores are close. 
    We discuss more of AnimalTrack's failure modes in \cref{sec:suppl-qualitative}.
    }
    \label{fig:perclip}
\end{figure*}

\begin{figure*}[p]
\centering
\includegraphics[width=\textwidth]{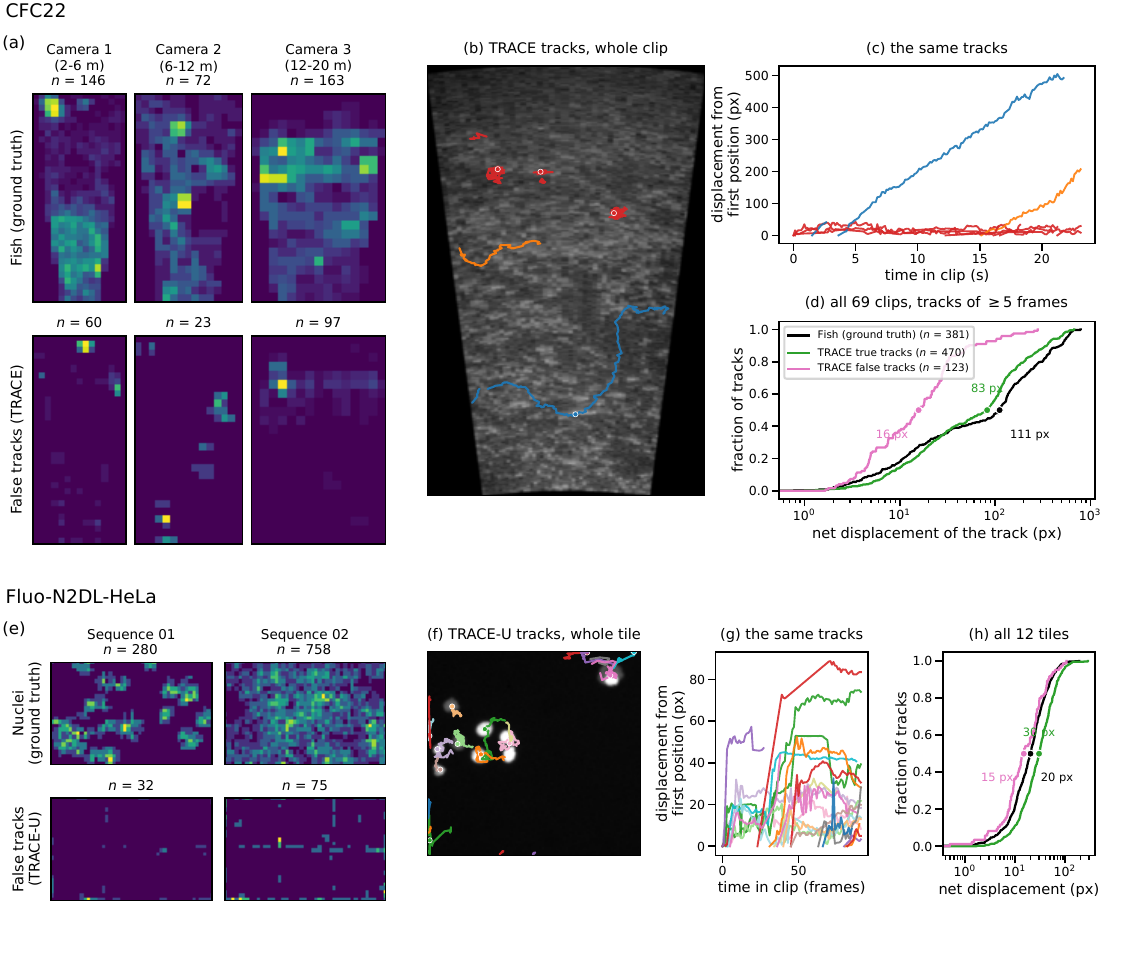}
\caption{\textbf{Persistent clutter is identifiable without labels, by where it sits on Fluo-N2DL-HeLa (the tile seams) and by how little it moves on CFC22.}
In CFC22, the movement/displacement of false tracks is distinct from that of true tracks, and true tracks' movement mimics the ground truth. 
In Fluo-N2DL-HeLa, the movement/displacement of false tracks is less distinct from that of true tracks.
}
\label{fig:clutter}
\end{figure*}

\subsection{Every method with true count supervision}
Every method of \cref{tab:samebb} was retrained with the annotated count loss of \cref{sec:trace} added to its own objective, so that all methods receive the same weak supervision.
In the density configuration, the count loss raises mAP$_{50}$ for every method but WSCo on CFC22 (\cref{tab:count-ports,fig:ports-stages}).
On AnimalTrack, it lowers detection for every method that was healthy without it.
It raises fixed-gate HOTA for no healthy method on either dataset.
After the remap, it raises HOTA for MIC, TITAN and DDT on CFC22 and changes it little on AnimalTrack.
In the native configuration, it lowers detection and HOTA for every method.
This covers CFC22 and AnimalTrack only.
Fluo-N2DL-HeLa adapts on unlabeled sequences that have no annotated count (\cref{sec:suppl-micro}).

\textbf{The count loss helps a method whose label density runs away.}
Without the count loss, joint Adaptive Teacher and CGSA keep too few pseudo-labels on CFC22 and Fluo-N2DL-HeLa and too many on AnimalTrack, and they collapse.
The count loss holds the number of pseudo-label trajectories near the count, and most of these runs recover (\cref{fig:ports-stages}).
Fluo-N2DL-HeLa has no annotated count, so there the count comes from the source's trajectories.

\textbf{For a method whose label density is stable, the count loss is inconclusive.} It helps on CFC22, hurts on AnimalTrack and is mixed on Fluo-N2DL-HeLa.
On CFC22, where most of the source's candidate boxes are clutter (\cref{tab:suppl-band}), the addition of the count loss raised mAP$_{50}$ and D-ECE for every healthy method but WSCo.
On AnimalTrack, where the selected labels are mostly correct (\cref{sec:suppl-forensics}), the inclusion of the count loss cost mAP$_{50}$ performance and, on all but DDT, D-ECE performance.
On Fluo-N2DL-HeLa it raises mAP$_{50}$ and HOTA for TITAN and DDT, whose density at the gate was already close to the annotated one.
It lowers detection for MIC, WSCo and source-free Adaptive Teacher.
These three select very few labels, so the count raises confidence without telling the detector where the objects are, and too many false positives are within the tracker thresholds.
With a count estimated from the source's trajectories, \NAME{}-U trails trajectory-only on Def-DETR and ties it on YOLOv5 (\cref{tab:results}).
Dividing nuclei change the count within a window, which may be why.

\subsection{Published methods on their own backbones}
\label{sec:suppl-allresults-nativebb}
\label{sec:suppl-extra-metrics}

\textbf{\Cref{tab:suppl-nativebb-matched} gives HOTA, MOTA\cite{bernardin2008clear}, IDF1\cite{ristani2016performance} and the count error of the published methods on their own backbones, after the density remap.}
These are separate runs from the main text's comparison, which puts every method on one shared Def-DETR source (\cref{tab:samebb}).
Here each method runs with its authors' code on the backbone it was published with, so the rows are not comparable to each other or to the main tables.

\textbf{The three methods that are not on the shared Def-DETR backbone all use the YOLOv5 family. When applied to these datasets, none improves on the source.}
On CFC22 all three end in a flood of false positives.
Roy Chowdhury (RC) \cite{roychowdhury2019automatic} is the one published method that mines pseudo-labels from tracks.
We use a source-free version of RC on the same YOLOv5 source as ours.

SF-YOLO, the one published source-free method built on the same YOLOv5 family, never improves on its source for these datasets.
Its teacher degrades over training for both CFC22 and AnimalTrack.

AdaBN is the cheapest adaptation of all, since it only recomputes the normalization statistics on target frames.
It also degrades the detector on CFC22 and AnimalTrack.

\section{Qualitative examples}
\label{sec:suppl-qualitative}

\begin{figure*}[t]
\centering
\includegraphics[width=\textwidth]{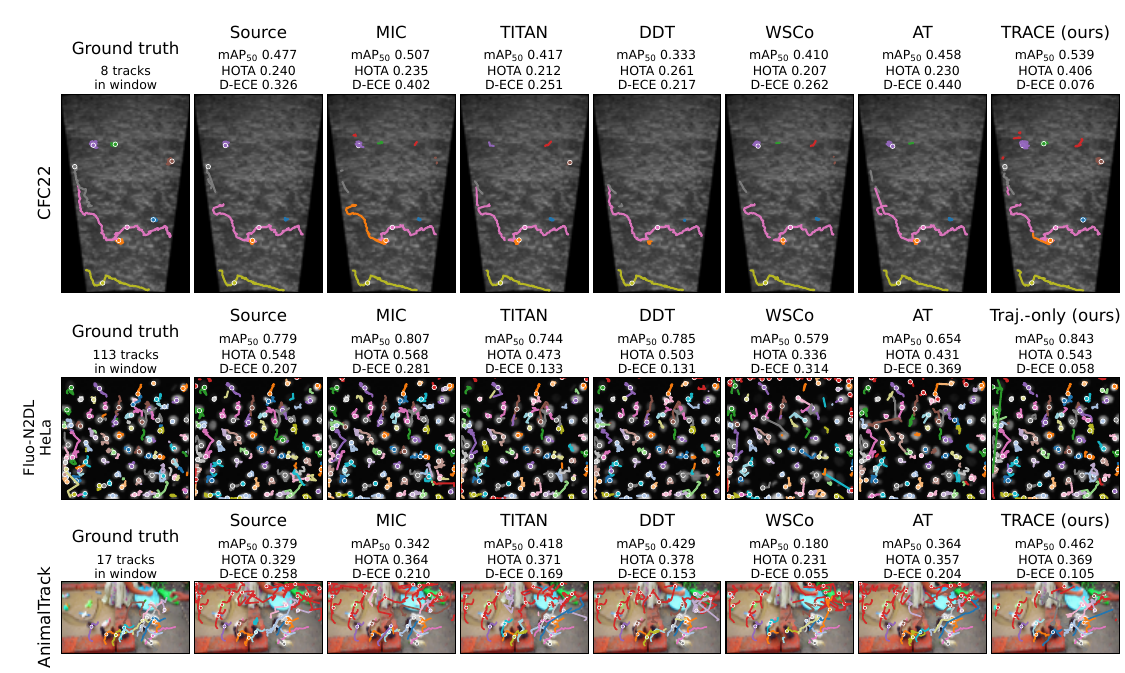}
\caption{\textbf{On the CFC22 clip \NAME{} leads every adaptation method on all three metrics. 
On the Fluo-N2DL-HeLa clip trajectory-only leads detection and calibration, on the AnimalTrack clip \NAME{} leads detection.}
Each panel draws one adaptation method's trajectories around the clip's middle frame, colored by the ground-truth identity they overlap most with 
and red when the track is a false positive.
Every panel is read as \cref{tab:samebb} on the shared Def-DETR after \TTNAME{}, with the clip's raw mAP$_{50}$, HOTA and D-ECE.}
\label{fig:qualitative}
\end{figure*}

\begin{figure*}[p]
\centering
\includegraphics[width=\textwidth]{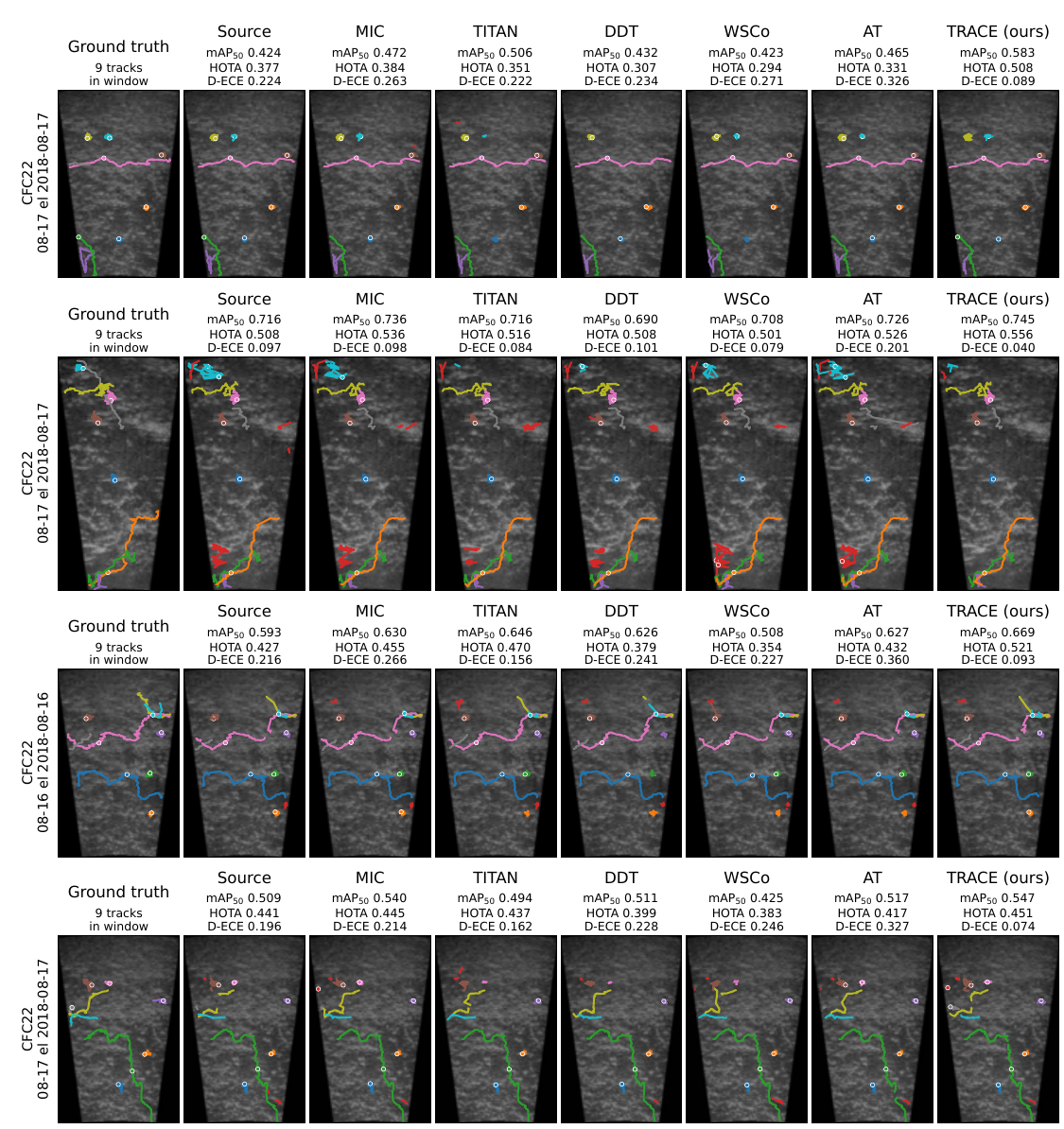}
\caption{\textbf{More examples of where \NAME{} leads every adaptation method on all three metrics for CFC22.}
Panels as in \cref{fig:qualitative}.}
\label{fig:qualitative-more-cfc22}
\end{figure*}

\begin{figure*}[p]
\centering
\includegraphics[width=\textwidth]{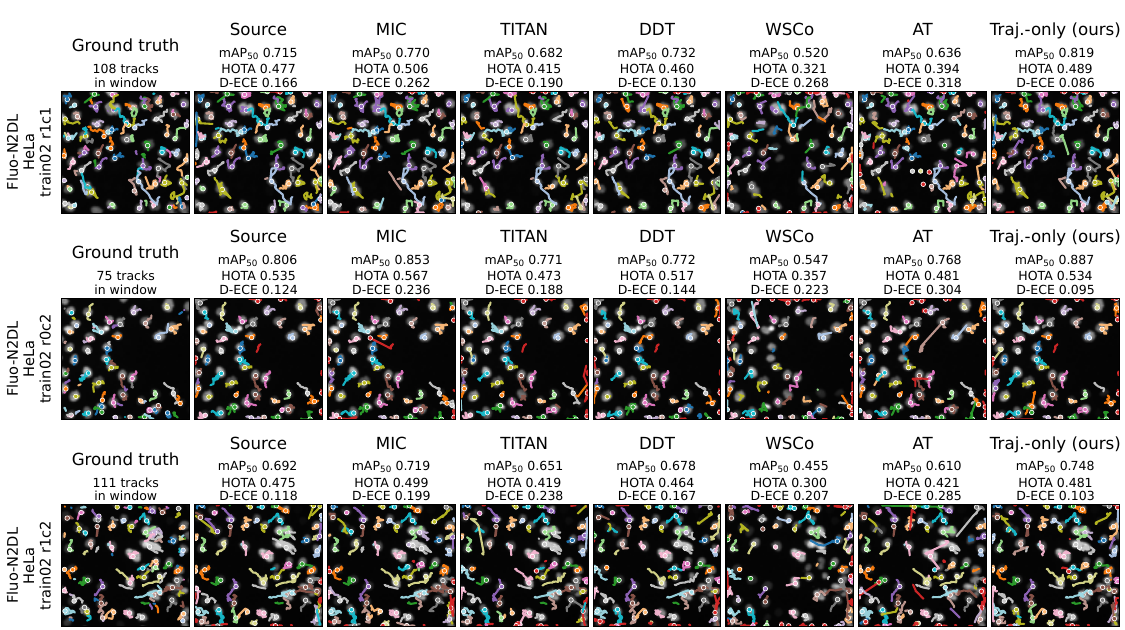}
\caption{\textbf{Example tiles where the trajectory-only variant leads the other adaptation methods.}
Panels as in \cref{fig:qualitative}. The red tracks (false positives) can be seen at the tile edges.}
\label{fig:qualitative-more-hela}
\end{figure*}

\begin{figure*}[p]
\centering
\includegraphics[width=\textwidth]{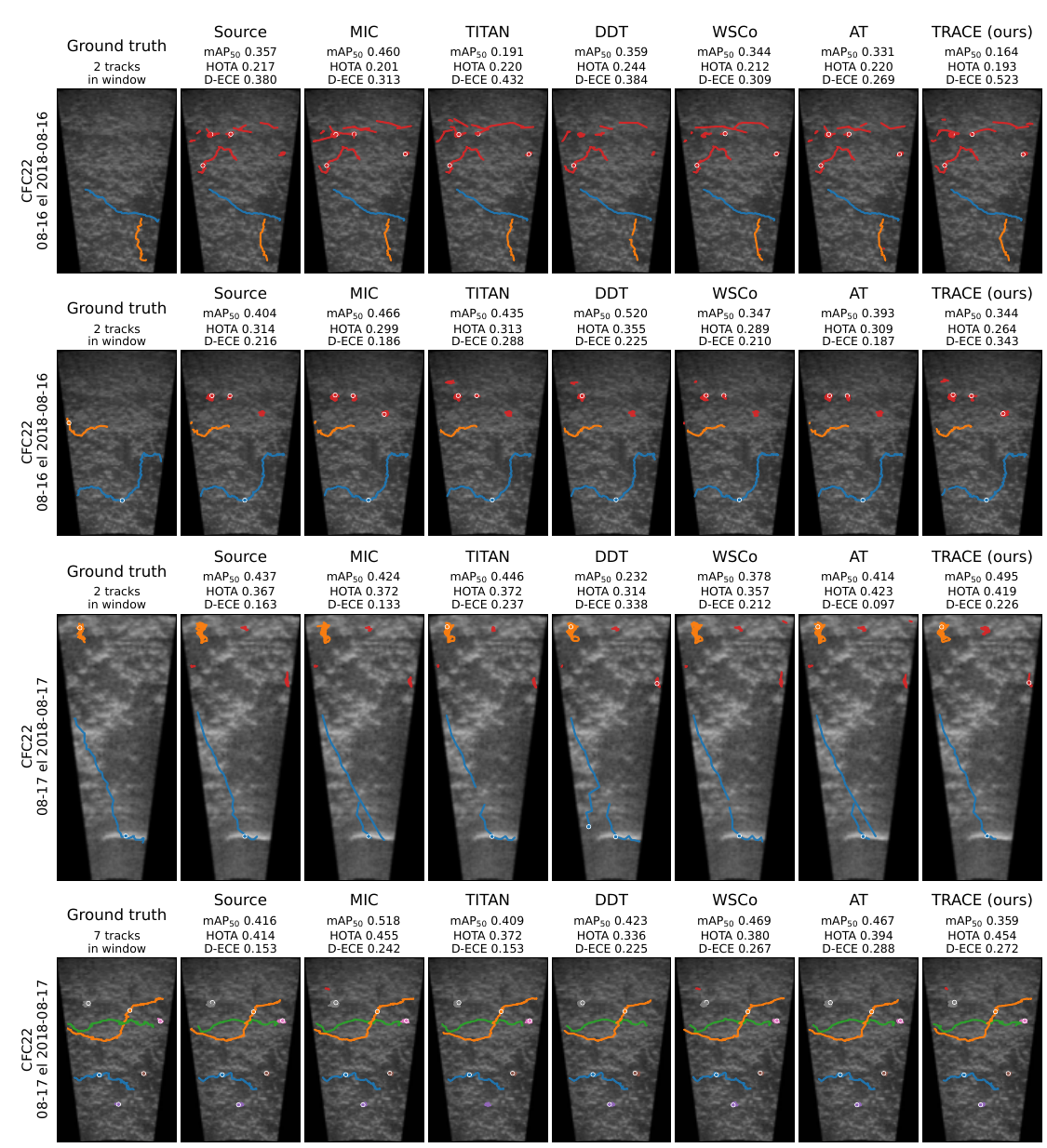}
\caption{\textbf{\NAME{} failure cases on CFC22 in terms of detection}.
Every adaptation method tracks the same clutter in the sonar's near-field camera, and \NAME{} tracks it with the most confidence. 
On the fourth clip no experiment emits clutter and \NAME{} trails on ranking alone.
}
\label{fig:qualitative-fail-cfc22}
\end{figure*}

\begin{figure*}[p]
\centering
\includegraphics[width=\textwidth]{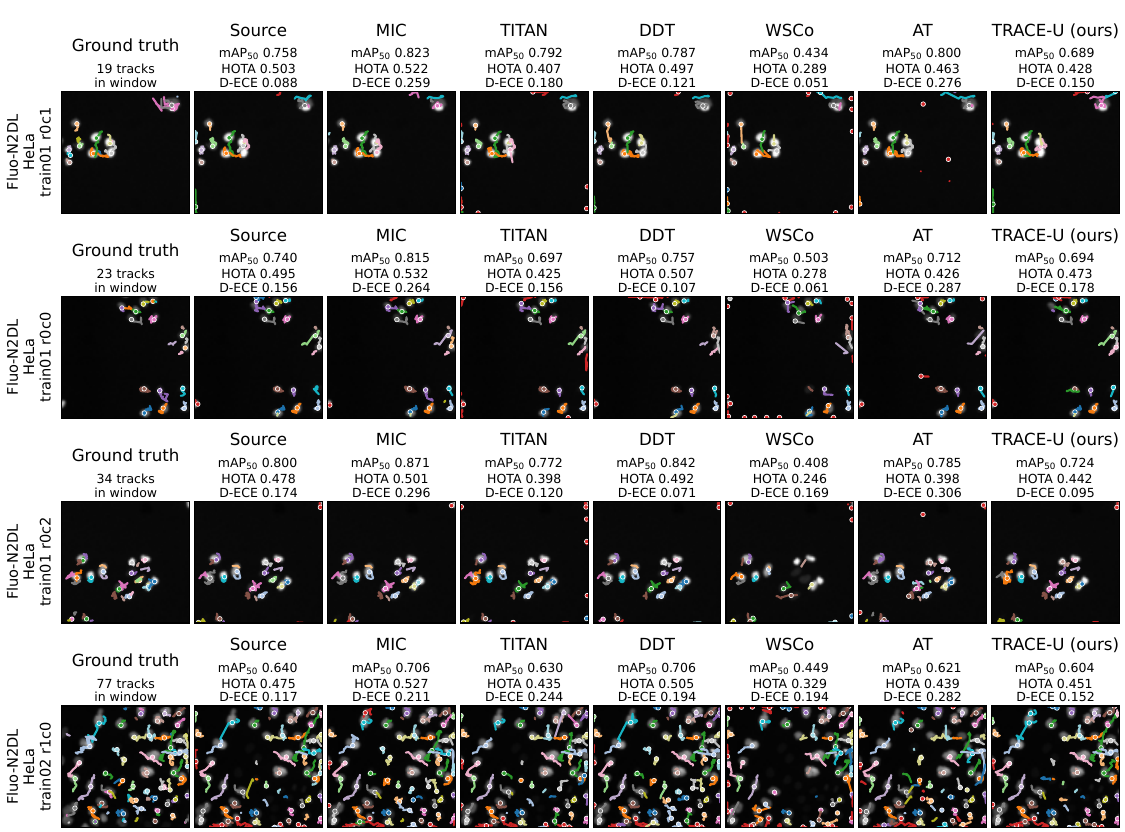}
\caption{\textbf{Where \NAME{}-U trails, it covers the same nuclei as the source and scores the border fragments higher.}
The four largest deficits on Fluo-N2DL-HeLa; panels as in \cref{fig:qualitative}, $\pm20$ frames.
Density-set MIC and DDT lead these tiles.}
\label{fig:qualitative-fail-hela}
\end{figure*}

\begin{figure*}[p]
\centering
\includegraphics[width=\textwidth]{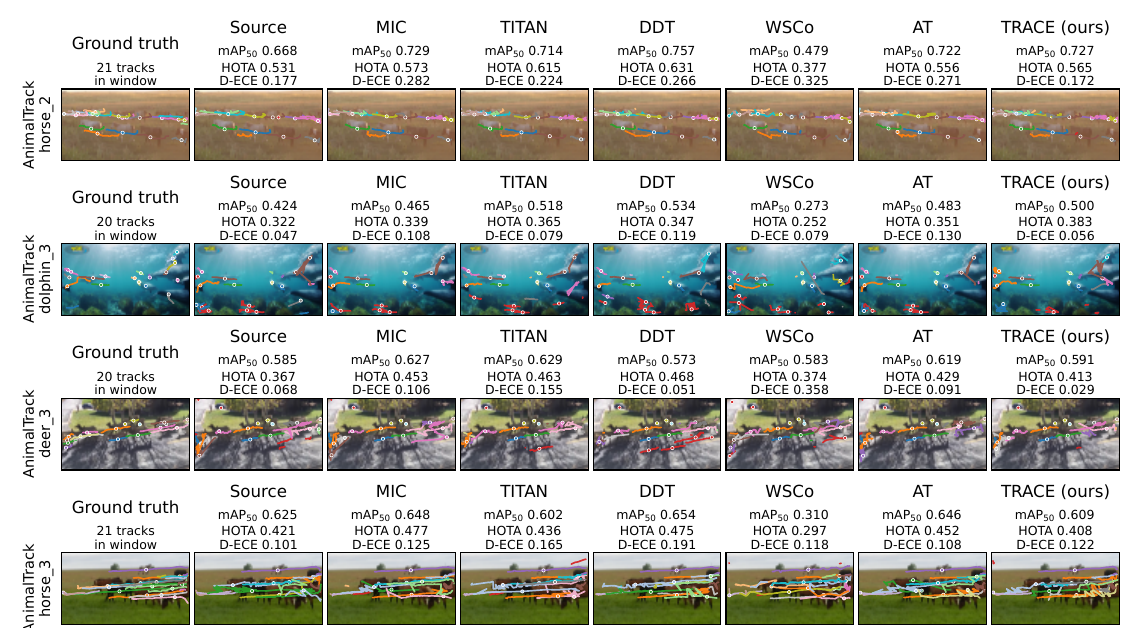}
\caption{\textbf{On AnimalTrack no clip has \NAME{} ahead of every port on all three metrics; these are the four where it comes closest.}
Panels as in \cref{fig:qualitative}.}
\label{fig:qualitative-more-animaltrack}
\end{figure*}

\begin{figure*}[p]
\centering
\includegraphics[width=\textwidth]{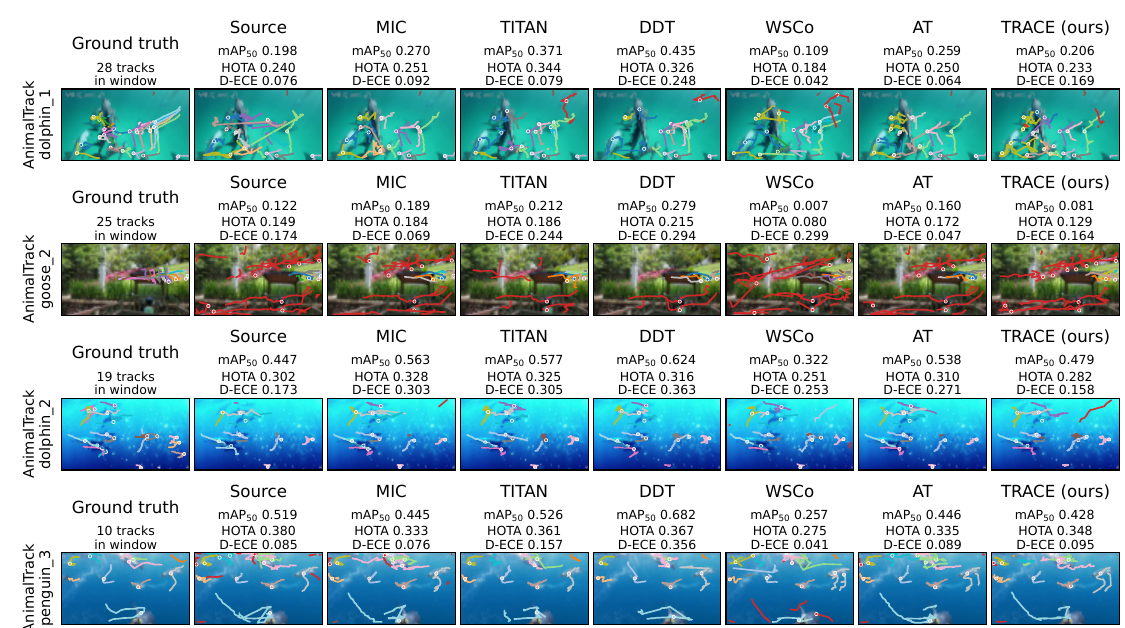}
\caption{\textbf{\NAME{} does not do well adapting a source model that is already well calibrated but under-predicts, as on AnimalTrack.}
}
\label{fig:qualitative-fail-animaltrack}
\end{figure*}

\Cref{fig:qualitative} draws one clip per dataset.
\Cref{fig:qualitative-more-cfc22,fig:qualitative-more-hela} draw further clips where our method leads, and \cref{fig:qualitative-more-animaltrack} the AnimalTrack clips where it comes closest.
\Cref{fig:qualitative-fail-cfc22,fig:qualitative-fail-hela,fig:qualitative-fail-animaltrack} draw failure-case clips from each dataset compared to existing methods.
Every panel is read as in \cref{tab:samebb}, after tubelet re-scoring and the remap to the shared source's density.
Each panel shows the middle frame of the clip.
Trajectories are drawn as lines through the box centers, with a dot at the box of the shown frame.
A false-positive track is red.
Under each panel are the clip's mAP$_{50}$ ($\uparrow$), HOTA ($\uparrow$) and D-ECE ($\downarrow$).

\textbf{The dataset means hide a wide per-clip spread} (\cref{fig:perclip}).
On CFC22, \NAME{} leads the dataset mean of every metric but not every clip.
It leads on all three metrics on some clips (\cref{fig:qualitative,fig:qualitative-more-cfc22}) and trails on all three on others (\cref{fig:qualitative-fail-cfc22}).
On Fluo-N2DL-HeLa, trajectory-only leads in mAP$_{50}$ on most tiles and in HOTA on none, though its HOTA is close to the next-best method's (\cref{fig:qualitative-more-hela}).
On AnimalTrack, \NAME{} never leads the other adaptation methods on all three metrics.
It leads on one or two metrics on some clips (\cref{fig:qualitative-more-animaltrack}) and trails on all three on others (\cref{fig:qualitative-fail-animaltrack}).

\textbf{Where \NAME{} fails on clips, every method tracks the same clutter, but \NAME{} tracks it with the most confidence.}
For CFC22, the red tracks of \cref{fig:qualitative-fail-cfc22} sit in the near field of the sonar, in the top third of the frame, and do not move.
\Cref{fig:clutter}a pools every clip by camera. We can see the false tracks stick in particular parts of the frame, while the ground-truth fish move more diffusely.
\Cref{fig:clutter}b--d measure the motion.
Fish cross hundreds of pixels while a false track stays near where it started, and the net displacement of a track separates most fish from most clutter.

For Fluo-N2DL-HeLa, most false tracks of every experiment lie at nuclei at the tile border. This clutter is the cost of our tiling, not of 
any detector. In \cref{fig:clutter}e, we can see the false tracks around the tile seams.
On this dataset, though, net displacement does not separate the false tracks from the nuclei, which move little between frames (\cref{fig:clutter}h).
\NAME{}-U scores these tracks higher than other existing adaptation methods (\cref{fig:perclip}).

\Cref{sec:limitations} states the limitation these failures expose.

\clearpage

\begin{table*}[p]
\centering\scriptsize
\setlength{\tabcolsep}{2.5pt}
\begin{tabular}{@{}lccccccc@{}}
\toprule
 & & \multicolumn{3}{c}{target labels} & \multicolumn{3}{c}{label-free} \\
\cmidrule(lr){3-5}\cmidrule(lr){6-8}
Experiment & raw & TS & Platt & isotonic & TS$_\rho$ & q-map & \textbf{Ours} \\
\midrule
\multicolumn{8}{@{}l}{\emph{CFC22 (Def-DETR)}} \\
Source & 0.071 (+0.09) & 0.120 (+0.14) & 0.099 (+0.05) & 0.004 (+0.00) & 0.071 (+0.09) & 0.071 (+0.09) & 0.071 (+0.09) \\
Self-training & 0.737 (+0.82) & 0.444 (+0.44) & 0.038 (+0.10) & 0.001 (+0.00) & 0.737 (+0.82) & 0.283 (+0.39) & \textbf{0.079 (+0.08)} \\
Trajectory-only & 0.509 (+0.53) & 0.251 (+0.25) & 0.060 ($-$0.01) & 0.004 (+0.00) & 0.509 (+0.53) & 0.118 (+0.12) & \textbf{0.045 ($-$0.01)} \\
\NAME{}-U & 0.386 (+0.49) & 0.393 (+0.49) & 0.032 ($-$0.00) & 0.004 (+0.00) & 0.386 (+0.49) & \textbf{0.109 (+0.15)} & 0.132 (+0.15) \\
\NAME{} & 0.261 (+0.30) & 0.270 (+0.31) & 0.039 (+0.01) & 0.004 (+0.00) & 0.261 (+0.30) & \textbf{0.084 (+0.03)} & 0.162 (+0.22) \\
MIC (density) & 0.123 ($-$0.09) & 0.126 ($-$0.07) & 0.099 (+0.05) & 0.004 (+0.00) & 0.115 ($-$0.12) & 0.055 (+0.07) & \textbf{0.030 ($-$0.02)} \\
TITAN (density) & 0.190 (+0.22) & 0.204 (+0.23) & 0.069 (+0.05) & 0.004 (+0.00) & 0.112 (+0.15) & \textbf{0.080 (+0.10)} & 0.148 (+0.23) \\
DDT (density) & 0.212 (+0.25) & 0.216 (+0.25) & 0.058 (+0.05) & 0.005 (+0.00) & 0.168 (+0.22) & \textbf{0.097 (+0.13)} & 0.167 (+0.26) \\
WSCo (density) & 0.160 (+0.06) & 0.190 (+0.10) & 0.195 (+0.12) & 0.004 (+0.00) & 0.130 ($-$0.05) & 0.097 (+0.15) & \textbf{0.066 (+0.06)} \\
AT source-free (density) & 0.333 ($-$0.39) & 0.302 ($-$0.36) & 0.038 (+0.03) & 0.004 (+0.00) & 0.117 ($-$0.19) & \textbf{0.068 (+0.09)} & 0.104 ($-$0.15) \\
\emph{mean} & \emph{0.323} & \emph{0.266} & \emph{0.070} & \emph{0.004} & \emph{0.282} & \emph{0.110} & \textbf{\emph{0.104}} \\
\midrule
\multicolumn{8}{@{}l}{\emph{AnimalTrack (Def-DETR)}} \\
Source & 0.018 ($-$0.01) & 0.016 ($-$0.00) & 0.016 (+0.00) & 0.001 (+0.00) & 0.018 ($-$0.01) & 0.018 ($-$0.01) & 0.018 ($-$0.01) \\
Self-training & 0.396 (+0.41) & 0.219 (+0.22) & 0.074 ($-$0.00) & 0.002 (+0.00) & 0.396 (+0.41) & 0.048 (+0.00) & \textbf{0.029 ($-$0.03)} \\
Trajectory-only & 0.278 (+0.29) & 0.200 (+0.22) & 0.067 (+0.01) & 0.002 (+0.00) & 0.278 (+0.29) & \textbf{0.028 ($-$0.01)} & 0.084 (+0.10) \\
\NAME{}-U & 0.261 (+0.30) & 0.227 (+0.26) & 0.030 ($-$0.01) & 0.001 (+0.00) & 0.261 (+0.30) & 0.079 (+0.03) & \textbf{0.043 ($-$0.01)} \\
\NAME{} & 0.250 (+0.28) & 0.215 (+0.24) & 0.035 ($-$0.01) & 0.002 (+0.00) & 0.250 (+0.28) & 0.077 ($-$0.00) & \textbf{0.062 ($-$0.04)} \\
MIC (density) & 0.044 (+0.00) & 0.031 (+0.03) & 0.018 (+0.01) & 0.001 (+0.00) & \textbf{0.044 (+0.00)} & 0.077 ($-$0.07) & 0.095 ($-$0.09) \\
TITAN (density) & 0.104 (+0.11) & 0.119 (+0.13) & 0.030 (+0.00) & 0.002 (+0.00) & \textbf{0.104 (+0.11)} & 0.140 ($-$0.06) & 0.162 ($-$0.13) \\
DDT (density) & 0.167 (+0.18) & 0.140 (+0.16) & 0.032 (+0.01) & 0.001 (+0.00) & 0.167 (+0.18) & \textbf{0.117 ($-$0.04)} & 0.132 ($-$0.11) \\
WSCo (density) & 0.056 (+0.04) & 0.063 (+0.07) & 0.025 (+0.01) & 0.002 (+0.00) & \textbf{0.056 (+0.04)} & 0.089 ($-$0.07) & 0.128 ($-$0.12) \\
AT source-free (density) & 0.052 (+0.03) & 0.050 (+0.05) & 0.026 (+0.01) & 0.001 (+0.00) & \textbf{0.052 (+0.03)} & 0.071 ($-$0.06) & 0.076 ($-$0.07) \\
CGSA (density) & 0.827 (+0.84) & 0.464 (+0.46) & 0.078 ($-$0.69) & 0.001 (+0.00) & 0.827 (+0.84) & 0.391 (+0.46) & \textbf{0.193 (+0.20)} \\
\emph{mean} & \emph{0.243} & \emph{0.173} & \emph{0.042} & \emph{0.002} & \emph{0.243} & \emph{0.112} & \textbf{\emph{0.100}} \\
\midrule
\multicolumn{8}{@{}l}{\emph{Fluo-N2DL-HeLa (Def-DETR)}} \\
Source & 0.102 ($-$0.06) & 0.117 ($-$0.04) & 0.113 ($-$0.01) & 0.006 (+0.00) & 0.102 ($-$0.06) & 0.102 ($-$0.06) & 0.102 ($-$0.06) \\
Self-training & 0.396 (+0.40) & 0.206 (+0.13) & 0.058 ($-$0.02) & 0.004 (+0.00) & 0.396 (+0.40) & \textbf{0.106 ($-$0.12)} & 0.160 ($-$0.17) \\
Trajectory-only & 0.239 (+0.24) & 0.176 (+0.19) & 0.119 (+0.01) & 0.007 (+0.00) & 0.239 (+0.24) & 0.096 ($-$0.11) & \textbf{0.061 ($-$0.04)} \\
\NAME{}-U & 0.148 (+0.12) & 0.112 (+0.09) & 0.095 (+0.00) & 0.006 (+0.00) & 0.148 (+0.12) & \textbf{0.103 ($-$0.05)} & 0.133 (+0.09) \\
MIC (density) & 0.455 ($-$0.31) & 0.436 ($-$0.36) & 0.122 ($-$0.03) & 0.003 (+0.00) & 0.193 ($-$0.38) & \textbf{0.141 ($-$0.12)} & 0.255 ($-$0.31) \\
TITAN (density) & 0.196 (+0.19) & 0.133 (+0.14) & 0.052 (+0.01) & 0.006 (+0.00) & 0.145 (+0.01) & \textbf{0.057 ($-$0.04)} & 0.158 (+0.18) \\
DDT (density) & 0.168 (+0.15) & 0.109 (+0.09) & 0.069 (+0.02) & 0.005 (+0.00) & 0.203 (+0.19) & \textbf{0.090 ($-$0.06)} & 0.141 (+0.15) \\
WSCo (density) & 0.212 ($-$0.05) & 0.196 ($-$0.19) & 0.059 ($-$0.02) & 0.003 (+0.00) & \textbf{0.169 ($-$0.21)} & 0.179 (+0.17) & 0.192 ($-$0.21) \\
AT source-free (density) & 0.667 ($-$0.33) & 0.193 ($-$0.19) & 0.042 ($-$0.02) & 0.004 (+0.00) & 0.278 ($-$0.33) & \textbf{0.058 ($-$0.03)} & 0.309 ($-$0.36) \\
\emph{mean} & \emph{0.310} & \emph{0.195} & \emph{0.077} & \emph{0.005} & \emph{0.221} & \textbf{\emph{0.104}} & \emph{0.176} \\
\bottomrule
\end{tabular}
\caption{\textbf{Ours lowers D-ECE on 23 of the 27 adapted Def-DETR experiments and beats temperature scaling fit on target labels on 19.}
The four it raises are AnimalTrack ports with little drift to remove.
Gate gap at $\tau_h$ (from \cref{sec:gate_gap}), to describe the change at the deciding threshold, is in parentheses.
Bold is the lowest D-ECE among the label-free maps of each row.
TS, Platt and isotonic use target labels and are ceilings.
Means are over the adapted experiments.}
\label{tab:suppl-calibrators-perarm}
\end{table*}

\begin{table*}[p]
\centering\footnotesize
\setlength{\tabcolsep}{3.5pt}
\begin{tabular}{@{}llcccccc@{}}
\toprule
Dataset & Method (backbone) & model & mAP$_{50}$ & HOTA & MOTA & IDF1 & count MAE \\
\midrule
CFC22 & CGSA (RT-DETRv2) & source & 0.5600 & 0.2624 & $-$2.1677 & 0.3062 & 27.83 \\
 & & adapted & 0.5837 & 0.3932 & 0.0602 & 0.5347 & 8.10 \\
 & WSCo (Faster R-CNN) & source & 0.5348 & 0.2985 & $-$0.4012 & 0.3635 & 37.30 \\
 & & adapted, student & 0.5948 & 0.3421 & $-$0.6386 & 0.4166 & 23.88 \\
 & & adapted, teacher & 0.5591 & 0.3071 & $-$0.5890 & 0.3618 & 37.20 \\
 & TITAN (Def-DETR) & source & 0.4500 & 0.3114 & $-$0.3127 & 0.3991 & 14.71 \\
 & & adapted & 0.4680 & 0.3081 & $-$0.3522 & 0.3827 & 13.71 \\
 & SF-YOLO (YOLOv5s) & source & 0.5919 & 0.4474 & 0.3199 & 0.6097 & 5.68 \\
 & & adapted, best teacher & 0.5847 & 0.4349 & 0.0321 & 0.5529 & 11.41 \\
 & & adapted, last teacher & 0.1405 & 0.0954 & $-$15.98 & 0.0624 & 191.32 \\
 & AdaBN (SF-YOLO's YOLOv5s) & source & 0.6020 & 0.4532 & 0.218 & -- & 8.4 \\
 & & recalibrated & 0.2807 & 0.2838 & $-$0.647 & -- & 62.1 \\
\midrule
AnimalTrack & CGSA (RT-DETRv2) & source & 0.8713 & 0.4229 & 0.1537 & 0.4755 & 77.50 \\
 & & adapted & 0.8744 & 0.5005 & 0.4063 & 0.5677 & 69.46 \\
 & WSCo (Faster R-CNN) & source & 0.5603 & 0.3532 & 0.2698 & 0.4316 & 41.04 \\
 & & adapted, student & 0.6727 & 0.3984 & 0.0557 & 0.4749 & 81.92 \\
 & & adapted, teacher & 0.6586 & 0.3975 & 0.1668 & 0.4778 & 67.42 \\
 & TITAN (Def-DETR) & source & 0.6439 & 0.3614 & 0.2643 & 0.4380 & 43.42 \\
 & SF-YOLO (YOLOv5s) & source & 0.6132 & 0.4003 & 0.3630 & 0.5103 & 36.00 \\
 & & adapted, best teacher & 0.6036 & 0.4040 & 0.3005 & 0.5036 & 36.85 \\
 & & adapted, last teacher & 0.4980 & 0.3526 & 0.0950 & 0.4316 & 30.69 \\
 & AdaBN (SF-YOLO's YOLOv5s) & source & 0.6131 & 0.3997 & 0.363 & -- & 35.8 \\
 & & recalibrated & 0.5217 & 0.3317 & 0.253 & -- & 44.0 \\
\bottomrule
\end{tabular}
\caption{\textbf{On their own backbones detection and tracking part ways, as CGSA gains far more tracking than detection on CFC22, TITAN gains detection and loses tracking, and SF-YOLO never improves on its source.}
Matched tracking protocol (score $0.001$, ByteTrack at $0.3$ / $0.1$), each method run with its authors' code on its own source model; the rows are read for their orderings and not against the main tables.}
\label{tab:suppl-nativebb-matched}
\end{table*}

\clearpage

\section{Additional analyses}
\label{sec:suppl-additional}
\Cref{tab:suppl-labels} gives the pseudo-label precision and recall discussed in \cref{sec:suppl-forensics}.
\Cref{tab:count-ports} gives the per-method numbers behind \cref{fig:ports-stages}.

\begin{table}[!ht]
\centering\footnotesize
\setlength{\tabcolsep}{2pt}
\begin{tabular}{@{}llcccccc@{}}
\toprule
 & & \multicolumn{3}{c}{Self-training labels} & \multicolumn{3}{c}{\NAME{} labels} \\
\cmidrule(lr){3-5}\cmidrule(lr){6-8}
Dataset & Detector & boxes/fr. & P & R & boxes/fr. & P & R \\
\midrule
CFC22 & YOLOv5 & 3.60 & 0.548 & 0.670 & 2.76 & 0.656 & 0.613 \\
 & Def-DETR & 5.90 & 0.321 & 0.642 & 3.22 & 0.526 & 0.573 \\
AnimalTrack & YOLOv5 & 12.67 & 0.738 & 0.469 & 10.83 & 0.792 & 0.431 \\
 & Def-DETR & 23.16 & 0.534 & 0.622 & 16.57 & 0.693 & 0.577 \\
\bottomrule
\end{tabular}
\caption{\textbf{Persistence raises pseudo-label precision and costs a little recall.}
Self-training labels are the source's boxes above $\tau_\ell$, and \NAME{} labels are the boxes on the selected trajectories.
P and R are box-level precision and recall against the annotated boxes at IoU $0.5$, on the first training window of each target clip.
The Def-DETR labels are read without NMS, as they are in training.}
\label{tab:suppl-labels}
\end{table}

\begin{table*}[t]
\centering
\footnotesize
\setlength{\tabcolsep}{3pt}
\resizebox{\textwidth}{!}{\begin{tabular}{@{}llcccccccc@{}}
\toprule
 & & \multicolumn{2}{c}{mAP$_{50}$} & \multicolumn{2}{c}{D-ECE} & gap & \multicolumn{2}{c}{HOTA} & $\Delta$ vs.\ no count \\
\cmidrule(lr){3-4}\cmidrule(lr){5-6}\cmidrule(lr){8-9}
Dataset & Method (threshold) & raw & $+$\TTNAME{} & raw & $+$\TTNAME{} & @$\tau_h$ & @$\tau_h$ & matched $+$\TTNAME{} & mAP$_{50}$ $+$\TTNAME{} / matched HOTA \\
\midrule
CFC22 & \NAME{} (ours) & 0.502 & 0.514 & 0.261 & 0.146 & +0.30 & 0.402 & 0.419 & -- \\
 & MIC\cite{mic2023} (density) $+$ count & 0.535 & 0.540 & 0.090 & 0.080 & +0.02 & 0.360 & 0.409 & +0.030 / +0.020 \\
 & TITAN\cite{titan2025} (density) $+$ count & 0.500 & 0.513 & 0.187 & 0.117 & +0.22 & 0.336 & 0.384 & +0.044 / +0.015 \\
 & DDT\cite{ddt2025} (density) $+$ count & 0.529 & 0.540 & 0.181 & 0.116 & +0.22 & 0.358 & 0.394 & +0.087 / +0.037 \\
 & WSCo\cite{wsco2024} (density) $+$ count & 0.201 & 0.210 & 0.220 & 0.208 & +0.34 & 0.216 & 0.245 & $-$0.211 / $-$0.104 \\
 & AT\cite{li2022cross} source-free (density) $+$ count & 0.481 & 0.490 & 0.131 & 0.048 & +0.13 & 0.304 & 0.381 & +0.010 / $-$0.000 \\
 & AT\cite{li2022cross} joint (density) $+$ count & \textbf{0.571} & \textbf{0.577} & 0.132 & 0.084 & +0.13 & \textbf{0.376} & \textbf{0.426} & -- / -- \\
 & CGSA\cite{cgsa2026} (density) $+$ count & 0.322 & 0.323 & 0.230 & 0.149 & +0.32 & 0.249 & 0.300 & -- / -- \\
 & CGSA\cite{cgsa2026}, EMA fixed (density) $+$ count & \multicolumn{8}{l}{collapsed: mAP$_{50}\le0.01$} \\
 & MIC\cite{mic2023} (native) $+$ count & 0.301 & 0.303 & 0.103 & 0.057 & +0.12 & 0.268 & 0.281 & $-$0.199 / $-$0.111 \\
 & TITAN\cite{titan2025} (native) $+$ count & 0.303 & 0.302 & 0.223 & 0.227 & +0.36 & 0.280 & 0.258 & $-$0.161 / $-$0.132 \\
 & DDT\cite{ddt2025} (native) $+$ count & 0.113 & 0.114 & 0.469 & 0.366 & +0.61 & 0.254 & 0.223 & $-$0.140 / $-$0.103 \\
 & CleanAdapt\cite{cleanadapt2025} $+$ count & 0.264 & 0.273 & 0.384 & 0.169 & +0.43 & 0.305 & 0.299 & -- / -- \\
\midrule
AnimalTrack & \NAME{} (ours) & 0.529 & 0.535 & 0.250 & 0.076 & +0.28 & 0.344 & 0.372 & -- \\
 & MIC\cite{mic2023} (density) $+$ count & 0.568 & 0.568 & 0.106 & 0.095 & +0.11 & 0.389 & \textbf{0.413} & $-$0.028 / +0.008 \\
 & TITAN\cite{titan2025} (density) $+$ count & 0.549 & 0.548 & 0.161 & 0.124 & +0.17 & 0.379 & 0.391 & $-$0.021 / $-$0.013 \\
 & DDT\cite{ddt2025} (density) $+$ count & 0.538 & 0.539 & 0.161 & 0.184 & +0.18 & \textbf{0.396} & 0.400 & $-$0.041 / $-$0.016 \\
 & WSCo\cite{wsco2024} (density) $+$ count & 0.565 & 0.565 & 0.121 & 0.107 & +0.12 & 0.383 & 0.398 & $-$0.038 / $-$0.000 \\
 & AT\cite{li2022cross} source-free (density) $+$ count & \textbf{0.568} & \textbf{0.569} & 0.101 & 0.096 & +0.10 & 0.391 & 0.402 & $-$0.020 / +0.004 \\
 & AT\cite{li2022cross} joint (density) $+$ count & 0.540 & 0.542 & 0.129 & 0.116 & +0.14 & 0.371 & 0.387 & -- / -- \\
 & CGSA\cite{cgsa2026} (density) $+$ count & 0.507 & 0.504 & 0.187 & 0.127 & +0.21 & 0.352 & 0.373 & +0.365 / +0.308 \\
 & MIC\cite{mic2023} (native) $+$ count & 0.219 & 0.219 & 0.348 & 0.451 & +0.20 & 0.283 & 0.107 & $-$0.364 / $-$0.291 \\
 & TITAN\cite{titan2025} (native) $+$ count & 0.249 & 0.249 & 0.335 & 0.455 & +0.32 & 0.308 & 0.208 & $-$0.271 / $-$0.181 \\
 & DDT\cite{ddt2025} (native) $+$ count & 0.176 & 0.176 & 0.370 & 0.352 & +0.39 & 0.305 & 0.259 & $-$0.257 / $-$0.088 \\
\midrule
Fluo-N2DL-HeLa & \NAME{}-U (ours) & 0.723 & 0.702 & 0.148 & 0.117 & +0.12 & 0.469 & 0.470 & -- \\
 & MIC\cite{mic2023} (density) $+$ source count & 0.731 & 0.733 & 0.115 & 0.179 & $-$0.04 & 0.428 & 0.483 & $-$0.044 / +0.003 \\
 & TITAN\cite{titan2025} (density) $+$ source count & 0.746 & 0.726 & 0.140 & 0.109 & +0.15 & 0.462 & 0.486 & +0.032 / +0.059 \\
 & DDT\cite{ddt2025} (density) $+$ source count & \textbf{0.762} & \textbf{0.742} & 0.130 & 0.109 & +0.13 & \textbf{0.491} & \textbf{0.510} & +0.003 / +0.023 \\
 & WSCo\cite{wsco2024} (density) $+$ source count & 0.278 & 0.269 & 0.194 & 0.099 & +0.23 & 0.225 & 0.195 & $-$0.206 / $-$0.101 \\
 & AT\cite{li2022cross} source-free (density) $+$ source count & 0.653 & 0.656 & 0.089 & 0.168 & $-$0.03 & 0.406 & 0.391 & $-$0.020 / $-$0.041 \\
 & AT\cite{li2022cross} joint (density) $+$ source count & 0.731 & 0.709 & 0.123 & 0.099 & +0.13 & 0.445 & 0.467 & -- / -- \\
 & CGSA\cite{cgsa2026} (density) $+$ source count & \multicolumn{8}{l}{collapsed: mAP$_{50}\le0.05$} \\
 & AT\cite{li2022cross} joint (native) $+$ source count & 0.661 & 0.653 & 0.138 & 0.125 & +0.05 & 0.488 & 0.496 & -- / -- \\
 & CGSA\cite{cgsa2026} (native) $+$ source count & 0.450 & 0.445 & 0.220 & 0.169 & +0.19 & 0.379 & 0.379 & -- / -- \\
\bottomrule
\end{tabular}
}
\caption{\textbf{In the density configuration, the count loss raises mAP$_{50}$ scores for every method but WSCo on CFC22 and lowers it for every healthy method on AnimalTrack, and on Fluo-N2DL-HeLa the source's count raises it for TITAN and DDT only.}
Every method of \cref{tab:samebb} is retrained with the count loss of \cref{sec:trace} added to its own objective and read as in \cref{tab:samebb}.
The last column is the change from the same method without the count.
Cells marked -- have no row without the count.
On AnimalTrack, TITAN (density) is compared with its student head.
Bold is the best of the other methods in each column, and the \NAME{} row repeats \cref{tab:samebb}.}
\label{tab:count-ports}
\end{table*}

\end{document}